\documentclass[11pt,a4paper]{article}
\usepackage[left=18mm,right=18mm,top=16mm,bottom=17mm,footskip=8mm]{geometry}
\usepackage[T1]{fontenc}
\usepackage{amsmath}
\usepackage{newtxtext,newtxmath}
\usepackage[final]{microtype}
\usepackage{titlesec}
\usepackage{needspace,placeins}
\usepackage[breakable]{tcolorbox}
\newenvironment{researchbox}[1]{\begin{tcolorbox}[breakable,colback=blue!5!white,colframe=blue!45!black,
title={\textbf{#1}},fonttitle=\bfseries,left=2.5mm,right=2.5mm,top=1.5mm,bottom=1.5mm,
before skip=10pt,after skip=10pt]\small}{\end{tcolorbox}}
\usepackage{graphicx,authblk,xcolor,booktabs,siunitx}
\usepackage[numbers,sort&compress]{natbib}
\usepackage[hidelinks]{hyperref}
\usepackage{lineno}
\usepackage{pdfpages}
\modulolinenumbers[5]

\renewcommand{\baselinestretch}{1.13}
\titleformat{\section}{\normalfont\sffamily\bfseries\fontsize{12}{14}\selectfont}{}{0pt}{}
\titleformat{\subsection}{\normalfont\sffamily\bfseries\fontsize{10.7}{12.5}\selectfont}{}{0pt}{}
\titlespacing*{\section}{0pt}{17pt plus 3pt minus 2pt}{7pt}
\titlespacing*{\subsection}{0pt}{11pt plus 2pt minus 1pt}{5pt}

\newcommand{\legendstyle}{\linespread{1}\fontsize{9}{10}\selectfont\setlength\parskip{1.2pt}}
\title{\sffamily\bfseries\fontsize{17}{20}\selectfont Clean accuracy does not predict how a virtual sensor responds to one faulty sensor}
\author[1]{Samrendra Roy}
\author[1]{Kazuma Kobayashi}
\author[1]{Yoon Pyo Lee}
\author[2]{Souvik Chakraborty}
\author[1,3]{Syed Bahauddin Alam\thanks{Corresponding author: \texttt{alams@illinois.edu}}}
\affil[1]{Department of Nuclear, Plasma \& Radiological Engineering, University of Illinois Urbana-Champaign, Urbana, IL 61801, USA}
\affil[2]{Department of Applied Mechanics, Indian Institute of Technology Delhi, New Delhi 110016, India}
\affil[3]{National Center for Supercomputing Applications, University of Illinois Urbana-Champaign, Urbana, IL 61801, USA}
\date{}

\newif\ifcoauthorsummary
\coauthorsummaryfalse
\begin{document}
\nolinenumbers
\maketitle
\vspace{-6mm}

\begingroup
\renewcommand{\baselinestretch}{1.05}\normalsize
\begin{abstract}
Single-sensor fault vulnerability can differ sharply between trained virtual sensors with nearly identical clean accuracy.
We show that the ordering of vulnerable instances persists on later experimental tokamak measurements.
A query-only audit measures sustained decision error, detector visibility and recovery by a fixed alternative estimator from identical faulty readings.
On Mega Amp Spherical Tokamak (MAST) measurements, two networks with clean field errors of 6.08\% and 6.09\% had failure rates of 40.7\% and 71.2\%.
Failure meant that at least one of 76 separately tested half-gain probe faults caused a sustained magnetic-axis error of at least 3~cm relative to EFIT, unflagged by a subspace-residual check.
On 245 later discharges of the same machine, the same two networks again differed (51.0\% versus 77.1\% on 153 shared eligible discharges), and failure-rate rankings replicated across 30 networks (Spearman $\rho=0.80$; 0.59--0.79 among the ten seeds of each architecture).
In a registered selection test, the audit-chosen network failed in 14.2\% of the same 155 clean-eligible discharges on which the accuracy-chosen network failed in 55.5\%.
A redundancy check flagged most faults; fault-aware training lowered failure in all 30 matched pairs, but six exceeded the clean-error allowance.
Other sensing cases showed different failure mechanisms; earthquake-location seeds failed at similar rates.
These offline results support qualifying each trained virtual sensor together with its detector, beyond clean accuracy alone.
\end{abstract}

\endgroup
\vspace{1mm}
\begin{researchbox}{Key findings}
\begin{itemize}\itemsep2pt
\item Fault vulnerability varies with the trained instance, and its ordering persists. Across 30 original MAST
networks, failure-rate rankings replicate on 245 later discharges (Spearman $\rho=0.80$; 0.59--0.79 among the ten
seeds of each architecture). The two MLPs with nearly identical earlier clean accuracy again differ: 51.0\% versus
77.1\% on 153 shared eligible later discharges.
\item Qualification changes model selection. The audit-selected network fails in 14.2\% of the same 155 eligible
later discharges on which the accuracy-selected network fails in 55.5\%. This registered comparison chooses between
architectures. Exploratory pool comparisons, including limits to the benefit, are reported separately in Supplementary Note~S18.
\item Detector choice and remedy costs matter. A leave-one-out check flags most half-gain faults missed by the
subspace residual, at a cost in availability. Fault-aware training lowers failure in all 30 matched pairs, but six
exceed the clean-error allowance.
\item Scope. Faults are injected offline; MAST errors are relative to EFIT at a prescribed 3~cm tolerance. Each
 discharge counts if any of 76 separately tested faults causes sustained error unflagged by the subspace check.
The other sensing cases show distinct mechanisms, not a universal seed effect.
\end{itemize}
\end{researchbox}

\clearpage %

A learned virtual sensor reconstructs a physical quantity from other sensor readings. Here we show on experimental
tokamak measurements that vulnerability to one faulty input varies substantially between trained instances,
including a pair of networks of the same architecture with nearly identical clean accuracy. The failure-rate ordering
carries over to later discharges of the same machine. In a registered comparison, selecting a network by its fault-audit
result rather than by clean accuracy chose one that failed less often on the later discharges eligible for both networks.
Which faults are flagged depends on the detector.
The question is therefore not only whether a virtual sensor is accurate, but whether the particular trained instance
preserves the specified decision under input faults. Virtual sensing has a long history as soft sensing
in the process industries and as sensorless estimation in machines\cite{kadlec2009soft,kobayashi2025softsensing,roy2025sensorless}; neural networks and neural operators now extend it to whole physical
fields\cite{erichson2020shallow,fukami2021voronoi,lu2021deeponet,li2021fno,kovachki2023neural,azizzadenesheli2024neural,yoo2026energy,roy2025foundation},
including inaccessible locations\cite{kobayashi2026virtual} and fields inferred from temporally evolving proxy
measurements\cite{kobayashi2026tron,kobayashi2025sequential}. These models are components of digital twins whose verification, validation and
uncertainty quantification remain open problems\cite{nasem2024digital,roy2026validonly}. Magnetic confinement fusion makes the
qualification question concrete: equilibrium reconstruction from magnetic probes has underpinned plasma control for
decades\cite{lao1985efit,ferron1998realtime}; neural surrogates now perform it in real
time\cite{joung2020gsnn,zheng2024hl3equilibrium,dong2024hl3}, alongside learned disruption predictors and controllers
that act directly on magnetic measurements\cite{kates2019disruption,degrave2022magnetic,seo2024tearing}.

The physical sensors behind a virtual sensor are imperfect. Tokamak magnetic probes are lost or impaired during
operation\cite{joung2019kstar,strait2006magnetic}, are hard to install and maintain in neutron
environments\cite{dong2024hl3,fec2026}, and carry calibration and position errors that bias the reconstructed
boundary\cite{jirakova2020compass}. In the public data of the Mega Amp Spherical Tokamak (MAST) used here, 15 of 103 candidate input channels were non-finite
in more than 5\% of time slices. The consequences can be serious: if used for feedback, an error in the vertical position perturbs the control of
a vertically unstable plasma, and loss of that control can lead to a vertical displacement event\cite{hender2007mhd}. Classical estimation
copes with faulty sensors through redundancy. Analytical-redundancy and subspace methods flag a reading that leaves the
space spanned by healthy measurements and down-weight it\cite{chow1984analytical,isermann2006fault,venkatasubramanian2003review,gao2015survey,dunia1996faulty,jackson1979residuals}.
They have a known blind spot: a fault confined to that subspace adds no residual outside it\cite{qin2003statistical}.
A learned estimator changes the question. Its response to a corrupted channel is not designed but acquired in training,
and its clean accuracy does not by itself establish how it uses redundant channels when one of them is wrong.

Learned models can respond strongly to small changes in their inputs. Adversarial examples revealed this in
classifiers\cite{szegedy2014intriguing,goodfellow2015explaining,madry2018towards}, including for changes to a single
input\cite{su2019onepixel}. Deep image reconstruction can be unstable to tiny perturbations\cite{antun2020instabilities},
and robust training against measurement-space perturbations has been developed for it\cite{raj2020robust}. Accuracy
under natural corruptions differs from accuracy on clean data\cite{hendrycks2019corruptions}, and solver-integrated tests
of neural operators separate model error from the genuine response to a changed physical input\cite{sun2025physical}. For virtual
sensing, robustness to sensor failure has begun to be benchmarked. MuViS-C scores time-series virtual sensors under
channel failures and severity sweeps\cite{muvisc2026}; deep-learning virtual sensors for process plants have been studied under missing and noisy
inputs\cite{liu2026softsensorreview,ding2023zeroshot}; learned tokamak equilibrium reconstruction has been tested on the Korea Superconducting Tokamak Advanced Research (KSTAR) device
with sensors removed under known dropout masks\cite{namseo2026kstar}; and plasma-diagnostic models have been evaluated as disruption alarms on the
TokaMark benchmark data used here\cite{gupta2026tokamark}. Operator-learning virtual sensors have been examined under noise, drift and
random channel dropout\cite{kobayashi2026virtual}, and learned surrogates have been shown to be sensitive to sparse
input changes\cite{roy2026onepixel,roy2026targeted,roy2025localized}. These studies mostly score how much a model's output degrades,
often for channels known to be missing. Here we combine, for one persistent and unannounced fault on real
measurements, three quantities that an operator needs together: whether the decision drawn from the reconstructed
field stays wrong over time, which calibrated consistency checks flag the corrupted input, and whether a fixed
alternative estimator avoids the error on the same faulty readings. The last quantity has a classical ancestor. Principal-component sensor validation reconstructs a faulty reading from the others and was built to
identify and replace failed sensors\cite{dunia1996faulty}. We use the same idea differently: not to repair an input, but
to test, at the level of the downstream decision, whether a learned estimator failed where the identical readings
allowed a correct answer.

There is also reason to expect vulnerability to depend on the trained instance, beyond its architecture. Equal
held-out accuracy does not identify a unique model. Training choices as innocuous as the random seed select among
functionally different solutions\cite{breiman2001two,fort2019ensembles,semenova2022rashomon,summers2021nondeterminism},
which can disagree sharply away from the training distribution\cite{damour2022underspecification,mccoy2020berts,marx2020predictive}.
This underspecification has been documented for image, language and clinical models\cite{damour2022underspecification},
and benchmarking studies recommend accounting for seed variance\cite{bouthillier2021variance}. Those studies measured
stress-test or out-of-distribution accuracy, mostly of classifiers. We examine a different object: the response of
physical-field reconstructions to a fault in one of their own sensors, scored on a physical decision rather than on an
error score.

We therefore ask whether single-sensor fault vulnerability is a reproducible property of a trained virtual sensor:
does the ordering of vulnerable instances persist on later measurements, and can that knowledge improve selection? We build a query-only audit of decision error, detectability and recovery by
a fixed alternative estimator from identical faulty readings. We apply it first to magnetic diagnostics from
MAST\cite{sykes2001mast,fairmast2024,tokamark2026}, scoring magnetic-axis height against the EFIT equilibrium
reconstruction\cite{lao1985efit}. Two multilayer perceptrons differing only in training seed, with clean field errors
of 6.08\% and 6.09\%, have sustained half-gain failure rates of 40.7\% and 71.2\%, unflagged by a subspace-residual
check. Across ten seeds per architecture, the rates span 12.0--88.6\%. On 245 later discharges that no model or earlier
analysis had used, the ranking across 30 original networks carries over (Spearman $\rho=0.80$, and 0.59--0.79 within
each architecture). This replicated instance dependence gives qualification a practical consequence: the audit-selected network fails in 14.2\% of the 155 later discharges
eligible for both selected networks, against 55.5\% for the network selected by clean accuracy. The practical
contribution is evidence that trained-instance fault qualification carries over to later measurements, combining decision consequences, detector performance and
same-reading alternatives rather than treating output degradation as sufficient evidence of an unavoidable sensing
failure. Seismic-imaging, earthquake-location and thermal-plate cases distinguish other outcomes, while a chip-thermal
control tests response to a physical input change. These cases establish the scope of the audit, not a universal
training-seed effect: earthquake-location seeds fail at similar rates. Throughout, dated protocols preceded each
experiment\cite{nosek2018prereg}; exploratory and outcome-informed analyses are identified in Methods.

\section*{Auditing decisions on identical faulty readings}

The audit uses only queries: it changes one reported input, re-runs the estimator and reads the decision. No gradients
or model internals are needed. Scoring the decisions requires reference labels on a qualification set. For MAST we used 859 discharges (identified below by shot number) with aligned magnetic measurements and EFIT equilibria,
split by discharge to avoid leakage between training and test\cite{kapoor2023leakage}: 688 for training, 86 for validation and 85 held out,
with 60,649 time slices in total. The inputs were 76 magnetic probes and flux loops, together called probes below and magnetic channels in Methods,
plus 12 current channels; the output was the poloidal flux on a $65\times65$ grid.
The initial cohort comprised three architectures, each trained with three seeds on the training discharges, giving nine networks: multilayer
perceptrons (MLP), convolutional decoders (CNN) and DeepONets\cite{lu2021deeponet}. Their median field errors on
held-out flat-top slices are 6.0--6.1\%, 5.7--7.0\% and 7.9--9.1\%. As a reference we used ridge regression on inputs
projected onto the 12-dimensional subspace spanned by the training measurements (projected ridge; field error 11.5\%).
This sensor-subspace reference is empirical, not derived from the governing equations, and its rank is a design choice.
The residual from the same subspace, the squared-prediction-error (SPE) statistic of classical process
monitoring\cite{jackson1979residuals,dunia1996faulty}, serves as a consistency detector with its threshold set for a 1\%
false-alarm rate on clean validation slices. We also evaluated three further detectors: Hotelling $T^2$, the Mahalanobis
distance and a leave-one-out analytical-redundancy check (Methods). Throughout, \emph{silent} means unflagged by the
subspace-residual (SPE) check unless stated otherwise.

The decision quantity is the height $Z$ of the magnetic axis, extracted from every flux map with one function. A
decision is wrong when $Z$ differs from the EFIT value by at least 3~cm. EFIT is itself a reconstruction from largely
the same magnetic signals\cite{lao1985efit}, so all errors here are relative to EFIT rather than to an independently
known plasma, and the 3~cm tolerance is a prescribed threshold for this study rather than an operational limit of MAST.
We use magnetic-axis height as a proxy for vertical-position information relevant to plasma control. Elongated plasmas such as those in MAST are
vertically unstable, and equilibrium estimates inform the feedback that adjusts their position\cite{ferron1998realtime,hender2007mhd}.
A persistent error in $Z$ would therefore corrupt a position signal if that estimate were used for feedback.
Loss of vertical control can lead to a vertical displacement event and substantial vessel loads\cite{hender2007mhd},
but axis-height error alone does not establish that consequence. For scale, 3~cm is under 5\% of the MAST minor radius.
Faults are injected in physical units into a single channel: the probe reads zero (dead), half its value (half gain),
the negative of its value (polarity flip) or its training mean (stuck). Half gain stands for a stylised calibration
(gain) error. In the persistent test the fault is switched on
at the middle of the flat-top and kept on to the end of the discharge. A silent, sustained failure is one that is
simultaneously wrong and unflagged by the SPE check in at least half of the post-onset flat-top slices.

Figure~1 shows one discharge, selected by a rule fixed before the scan, with the seed-0 networks. From 0.167~s, probe
OBV18 on the outer wall reports half of its value (Fig.~1b). The plasma is unchanged; only the reported vector differs.
The MLP's axis departs from EFIT by up to $+13$~cm and the CNN's by up to $-10$~cm (Fig.~1c), each wrong in 21 of the
23 post-onset slices. Given the same faulty vector, the projected ridge stays within tolerance in all 23 slices and
DeepONet leaves it in 3. The detector residual rises at the onset but stays below its threshold. The fault is therefore
silent to the subspace-residual check, while another estimator keeps the EFIT-referenced decision within tolerance from the identical readings
(full flux maps in Supplementary Fig.~S1).

\begin{figure}[p]
\centering
\makebox[\textwidth][c]{\begin{minipage}{183mm}
\includegraphics[width=\linewidth]{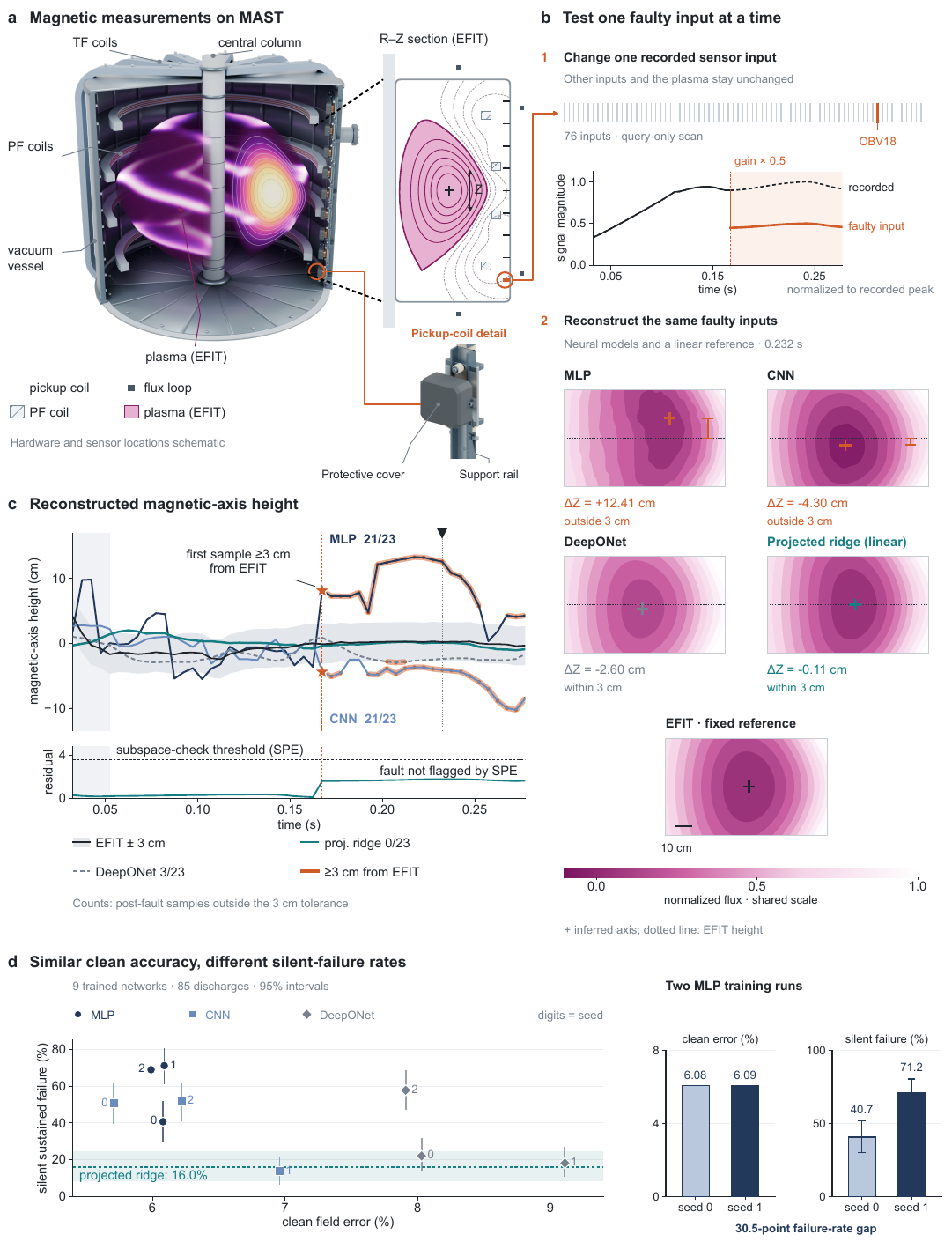}
\par\vspace{3mm}{\legendstyle\textbf{Fig. 1 | One injected probe fault on MAST moves the reconstructed plasma position out of tolerance,
and the sensor-subspace residual does not flag it.} Detailed legend on the following page.\par}
\end{minipage}}
\end{figure}

\begin{figure}[!t]
\centering
\makebox[\textwidth][c]{\begin{minipage}{183mm}
{\legendstyle \textbf{Fig. 1 (continued) | One injected probe fault on MAST moves the reconstructed plasma position out of tolerance,
and the sensor-subspace residual does not flag it.}
\textbf{a}, Magnetic diagnostics of MAST (shot 11926); panels \textbf{a}--\textbf{c} use seed-0 networks. Hardware and probe
positions are schematic; the plasma volume and $R$--$Z$ section come from EFIT. The faulty
input is OBV18 (orange; schematic locator shared with Fig.~3, installed coordinates not verified). Detail: a representative covered pickup-coil assembly.
\par\textbf{b}, Query-only audit: each of the 76 magnetic inputs is faulted separately, with the plasma and all other
inputs unchanged, and fed identically to every estimator. OBV18 is halved from 0.167~s (trace: magnitude
over its peak recorded value). Normalised flux maps at 0.232~s share one colour scale ($+$, inferred axis; dotted line,
EFIT height); displacements and the 3~cm classification refer to this snapshot.
\par\textbf{c}, Magnetic-axis height $Z$ from each reconstruction against EFIT (black; grey band, EFIT
$\pm3$~cm). Orange marks post-onset flat-top samples with $|Z-Z_\mathrm{EFIT}|\geq3$~cm: 21 of 23 for the MLP, 21 for
the CNN, 3 for DeepONet and 0 for the projected ridge. Stars, first wrong sample; triangle, snapshot in \textbf{b}. Lower trace: residual of
the reported vector from the 12-dimensional training subspace, below the 1\% false-alarm threshold
($\tau=3.585$) throughout.
\par\textbf{d}, Nine initial original networks (three architectures $\times$ three seeds), 85 held-out
discharges: share of discharges in which at least one probe's half-gain fault leaves $|Z-Z_\mathrm{EFIT}|\geq3$~cm,
unflagged by the subspace-residual (SPE) check, in at least half of the post-onset flat-top samples, against clean
flat-top field error (digits mark the seed). Rates use each network's clean-eligible discharges. Right: the two MLPs with clean errors of 6.08 and 6.09\% fail in 40.7 and 71.2\% (separate zero-based axes;
Supplementary Table~S3). Dashed line and band: projected ridge, 16.0\% (clean field error 11.5\%, off the
axis). Whiskers and shaded band, 95\% whole-discharge bootstrap intervals. Shot 11926 and OBV18 were selected by a
rule fixed before the scan (Methods). All errors are relative to EFIT.\par}
\end{minipage}}
\end{figure}

\section*{Trained instances with similar clean accuracy respond differently to one faulty sensor}

We repeated the persistent test for every probe on all 85 held-out discharges with a flat-top (half-gain and dead faults
for all seeds; polarity flip and stuck for seed 0). Figure~1d (initial three-seed cohort) and Table~1 (ranges over ten seeds) report the share of
discharges that contain at least one probe whose fault causes a silent, sustained failure. Rates are conditional on each estimator's
clean-eligible discharges, those in which it is not already sustained-wrong without a fault, and intervals come from
resampling whole discharges (Methods).

\begin{table}[!htbp]
\centering
\makebox[\textwidth][c]{\begin{minipage}{183mm}
{\legendstyle \textbf{Table 1 | Share of held-out MAST discharges with at least one probe whose
persistent fault causes a silent, sustained wrong decision.} A silent, sustained failure is simultaneously wrong
($|Z-Z_\mathrm{EFIT}|\geq3$~cm) and unflagged by the subspace-residual (SPE) check in at least half of the post-onset flat-top
slices. Rates (\%) are conditional on each estimator's clean-eligible discharges (not already sustained-wrong without a
fault). For half gain and dead probes, the seed-0 columns give the rate and its 95\% discharge-bootstrap interval; adjacent columns give the range over seeds 0--9; polarity flip and stuck faults were evaluated for seed 0 only and have no interval. FA,
fault-aware training; gain 0.5 was omitted from the augmentation, which included gain zero, and polarity flip was not
used in training. The projected ridge has no seed. Seed-0 half-gain and dead-probe counts ($n/N$) and unconditional rates over all 85 discharges are in
Supplementary Table~S4.\par}
\vspace{4mm}
\centering
{\fontsize{9}{11}\selectfont
\setlength\tabcolsep{3.2pt}
\renewcommand\arraystretch{1.3}
\newcommand{\rateci}[3]{#1 {\fontsize{8}{9}\selectfont[#2, #3]}}
\begin{tabular*}{\linewidth}{@{\extracolsep{\fill}}lccccccc@{}}
\toprule
 & Clean field & \multicolumn{2}{c}{Half gain} & \multicolumn{2}{c}{Dead probe} & Polarity & Stuck\\
Estimator & error (\%) & Seed 0 [95\% CI] & Seeds 0--9 & Seed 0 [95\% CI] & Seeds 0--9 & flip & at mean\\
\cmidrule(lr){3-4}\cmidrule(lr){5-6}
Projected ridge & 11.53 & \rateci{16.0}{8.5}{24.4} & -- & \rateci{81.5}{72.3}{89.7} & -- & 82.7 & 14.8\\
\addlinespace[3pt]
MLP & 5.27--7.84 & \rateci{40.7}{30.0}{51.9} & 40.7--88.6 & \rateci{87.7}{80.0}{94.0} & 75.3--98.8 & 29.6 & 14.8\\
CNN & 5.57--7.30 & \rateci{50.6}{39.3}{61.4} & 13.6--54.2 & \rateci{91.6}{84.7}{97.5} & 75.3--97.5 & 42.2 & 19.3\\
DeepONet & 7.01--9.11 & \rateci{22.0}{13.4}{31.7} & 12.0--57.8 & \rateci{80.5}{71.6}{88.8} & 28.9--84.1 & 19.5 & 12.2\\
\addlinespace[4pt]
MLP FA & 4.90--7.63 & \rateci{17.7}{9.8}{26.9} & 7.2--23.5 & \rateci{45.6}{35.0}{56.4} & 12.0--57.3 & 24.1 & 10.1\\
CNN FA & 5.77--8.78 & \rateci{6.3}{1.3}{12.5} & 6.3--12.7 & \rateci{20.3}{11.7}{29.5} & 13.4--24.7 & 19.0 & 8.9\\
DeepONet FA & 6.62--8.74 & \rateci{8.4}{2.4}{15.0} & 3.6--8.4 & \rateci{8.4}{2.5}{15.5} & 6.0--14.5 & 12.0 & 4.8\\
\bottomrule
\end{tabular*}}
\par\vspace{3mm}
{\legendstyle\leftskip=0pt\rightskip=0pt\parfillskip=0pt plus 1fil\noindent All fault rates are percentages. Clean field error spans seeds 0--9; polarity flip and stuck-at-mean results use seed 0. CI, discharge-bootstrap confidence interval; FA, fault-aware.\par}
\end{minipage}}
\end{table}

\FloatBarrier

Clean accuracy did not reveal which network was vulnerable. Under half-gain faults the projected ridge fails silently in
16.0\% of discharges (95\% interval 8.5--24.4\%), while the nine networks range from 13.6\% to 71.2\% (Fig.~1d). The
clearest contrast lies within one architecture: the three MLPs have clean field errors of 5.99--6.09\% but failure rates
of 40.7\%, 71.2\% and 69.0\%. The CNNs give 50.6\%, 13.6\% and 51.8\% (clean error 5.71--6.96\%) and the DeepONets
22.0\%, 18.1\% and 57.8\% (7.91--9.11\%). Architecture rankings change from seed to seed, a variation we did not predict. The pattern persists on the 70 discharges that are clean-eligible for all 19 initial
estimators (the nine networks, the nine fault-aware networks introduced below and the projected ridge; Supplementary Table~S11), so it is not an artefact of model-specific denominators. In paired comparisons, six
of the nine networks fail more often than the projected ridge with intervals that exclude zero; the other three do not. On the detection axis, the
subspace-residual check flagged just one post-onset sample across all 6,460 half-gain probe--discharge trajectories
(Supplementary Note~S2). Seven further seeds per architecture widened the failure-rate ranges: over ten seeds the original rates
span 40.7--88.6\% (MLP), 13.6--54.2\% (CNN) and 12.0--57.8\% (DeepONet; Table~1). Clean accuracy is only
approximately similar across this larger cohort: within the three architectures the original networks' clean field
error varies by 2.6, 1.7 and 2.1 points, so our registered prediction that it would stay within 1.5 points failed. The
spread in vulnerability, 41--48 points, is nonetheless far larger.
The comparison with the reference also depends on the tolerance: the seed-0 MLP and CNN exceed the reference's failure rate at tolerances of 3--5~cm; at 2~cm the reference's
larger clean error makes it fail more often (57\%) than the seed-0 MLP (53\%).

The rate records whether a discharge contains any vulnerable probe, not the probability of a hardware fault; counted per
probe fault, 0.5--5.6\% of probe--discharge pairs failed, and conditional and unconditional counts are given in
Supplementary Table~S4. Other fault types behave differently (Table~1).
Polarity flips produce much larger subspace residuals. Their mean flagged fraction is 72.5\% of post-onset samples,
averaging each probe--discharge trajectory equally. Dead probes cause silent, sustained failures in 81.5\% of discharges for the projected ridge and in
41--99\% for the nine initial original networks.

\section*{Trained-instance failure rankings replicate on later discharges}

The initial audit and its seed extensions use the same 85 held-out discharges, which also informed several amendments. To test
whether the failure rates belong to the trained networks rather than to that set, we registered predictions and two
stopping gates and then extracted later discharges that no model, threshold or earlier analysis had used (Methods;
Supplementary Note~S13). This replication included the 30 original networks and their 30 fault-aware twins, trained with injected faults
(training procedure and costs below). Nothing was refitted: the 60 networks, the reference, the detectors and every rule were reused
unchanged. One probe is missing from all discharges after shot 13569, so the scored set was the 245 discharges from
13224 to 13569. This fell short of the registered minimum number of clean-eligible discharges, so we relaxed that gate
under a fallback fixed before any fault outcome was examined. The later discharges are mildly harder (clean field error of the 30 original networks
7.4--9.8\% against 5.3--9.1\% on the earlier discharges).

The instance effect, the dependence of the failure rate on the individual trained network, replicated. The per-network half-gain failure rates on the later discharges ranked the 30 original
networks as the 85 earlier discharges had (Spearman $\rho=0.80$; 0.59--0.79 among the ten seeds of each architecture; Fig.~2b; Supplementary
Fig.~S8). The within-architecture evidence is strongest for MLP and CNN; the DeepONet correlation alone does not meet
a 0.05 significance threshold (Supplementary Note~S13). The two MLPs of seeds 0 and 1, with clean errors of 7.48\% and 7.91\% on the later discharges, failed in
51.0\% and 77.1\% of the 153 discharges eligible for both (difference $-26.1$ points, 95\% interval $-36.6$ to
$-15.7$). On these discharges, fault-aware training lowered the rate in all 30 pairs. Qualification also changed the choice of network.
Among the 30 originals, the audit would have selected a CNN on the earlier discharges (the lowest failure
rate among networks within one point of the best clean error). This network failed in 14.2\% of the 155 later discharges
eligible for both, whereas the network selected by clean accuracy alone (an MLP) failed in 55.5\% (difference
$-41.3$ points, interval $-51.0$ to $-31.6$; Fig.~2b; Supplementary Table~S17). The network chosen by a label-free screen, scored by its immediate response to a half-gain fault before the persistent
audit (Fig.~2c; detailed below), also beat the
clean-accuracy choice (25.2\% against 42.6\% on the 202 discharges eligible for both). Apart from the screen comparison and the within-architecture correlations, which are descriptive, these are registered predictions on later discharges from the same
machine. The 14.2\% versus 55.5\% comparison is one selection from the fixed pool of 30 originals, and its interval
reflects discharge-sampling uncertainty. The replicated ranking supports the broader instance effect, and this selection
test demonstrates its practical consequence.

In an exploratory reanalysis performed after these later outcomes were known, selection by the fault audit also outperformed selection by clean field, axis-height or decision accuracy on the same labelled qualification discharges, on average across sampled candidate pools, with benefits that depended on the model library and clean-error allowance, were largest among MLP seeds, and were absent or reversed in some within-architecture comparisons (Supplementary Note~S18).

\begin{figure}[p]
\centering
\makebox[\textwidth][c]{\begin{minipage}{183mm}
\includegraphics[width=0.95\linewidth]{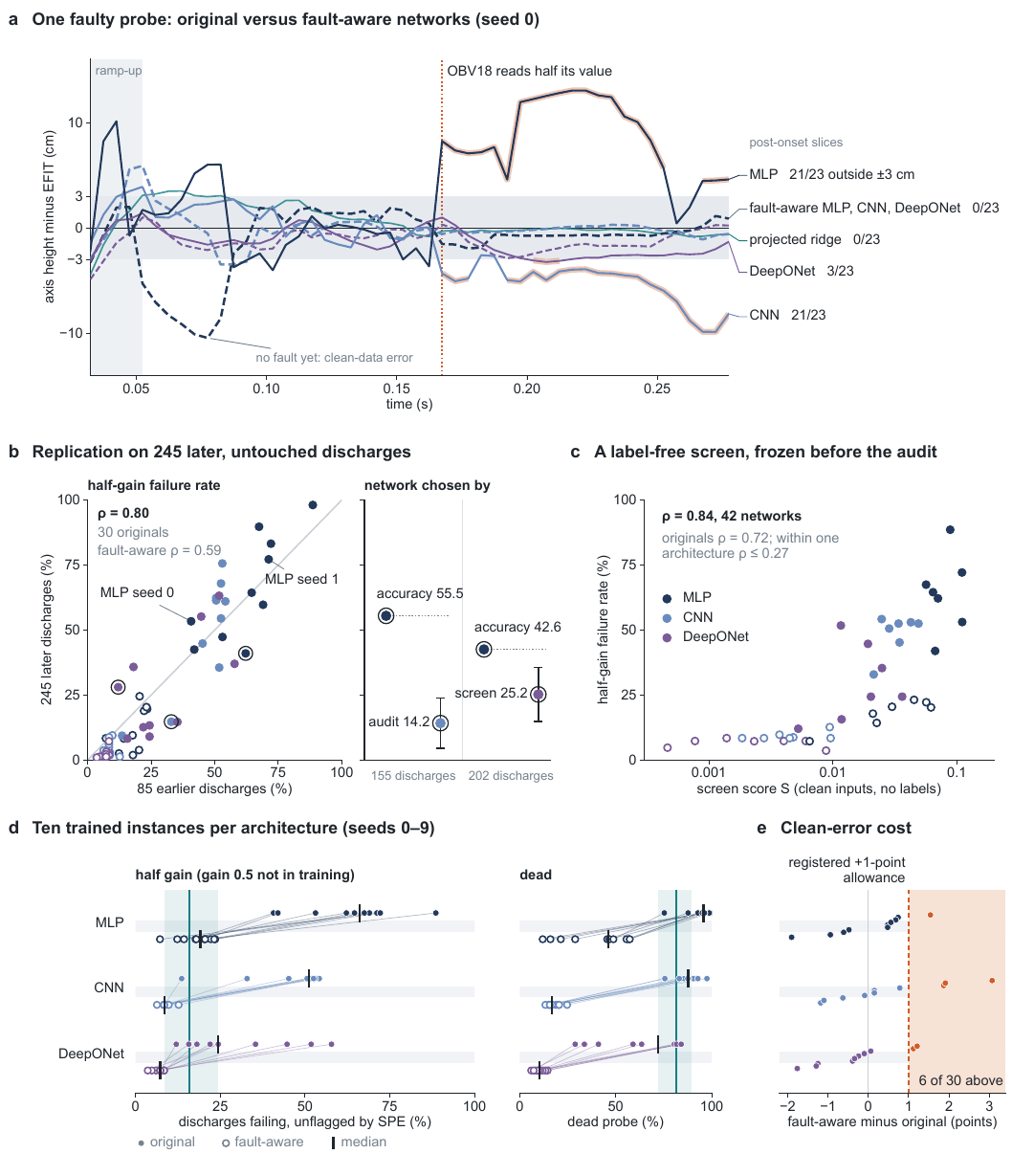}
\par\vspace{3mm}{\legendstyle \textbf{Fig. 2 | Trained-instance failure rankings replicate on later discharges, with benefits and costs of qualification.}
\textbf{a}, MAST shot 11926, probe OBV18 at half its value from 0.167~s (dotted line); seed-0 networks. Magnetic-axis
height error relative to EFIT; grey band, $\pm3$~cm; orange shading, post-onset flat-top slices outside the
band. Slices outside the band, of 23: original MLP 21, CNN 21, DeepONet 3; fault-aware networks (dashed) and
projected ridge 0. Before the fault the fault-aware MLP is off by up to 10.4~cm near 0.08~s (marked). Left strip: ramp-up,
not scored.
\textbf{b}, Replication on 245 later, untouched discharges; nothing refitted. Left, each network's half-gain failure
rate on its clean-eligible earlier (85) and later discharges (filled, original; open, fault-aware; grey line, equality;
$\rho$, Spearman). Right, originals chosen (ringed) on earlier discharges by accuracy (lowest clean error), audit
(lowest failure rate within one point of the best clean error) or the screen in c, scored on later
discharges eligible for both networks; bars, 95\% whole-discharge bootstrap interval of the paired difference from the
accuracy choice (dotted).
\textbf{c}, Label-free screen frozen before the fault audit: screen score $S$ (share of probe--discharge pairs whose exact
half-gain displacement at one clean slice is $\ge3$~cm; no EFIT labels) against the audited half-gain failure rate for the 42
networks of seeds 3--9 (symbols as in b). Spearman $\rho=0.84$ over the 42 networks and 0.72 over the 21
originals. Within one architecture $\rho=0.04$--$0.27$: the screen separates
architectures and training type, not seeds.
\textbf{d}, Seeds 0--9 of each architecture: share of clean-eligible discharges with a sustained failure
unflagged by the subspace-residual (SPE) check, for half-gain (left) and dead (right) faults; thin lines join networks
of the same seed; teal line and band, projected ridge with its 95\% interval. Original half-gain rates
span 40.7--88.6\% (MLP), 13.6--54.2\% (CNN) and 12.0--57.8\% (DeepONet); fault-aware rates span 3.6--23.5\% and are lower for
all 30 pairs.
\textbf{e}, Clean-error cost: fault-aware minus original median clean field error for each architecture--seed pair. Dashed line,
the registered $+1$-point allowance; six pairs exceed it (orange).\par}
\end{minipage}}
\end{figure}

\section*{Fault-aware training reduces sustained decision failures}

The projected ridge shows that the MAST readings often hold enough information to avoid a sustained wrong decision
under a half-gain fault. This recovery depends strongly on the retained subspace, however: at ranks 9 and 15 the reference fails
in 9.9\% and 20.0\% of clean-eligible discharges, but at rank 20 it fails in all 81 eligible discharges (Supplementary Fig.~S5). We therefore asked
whether the networks themselves can learn to use the redundancy. Training with corrupted inputs is a long-standing route
to robustness\cite{bishop1995noise,srivastava2014dropout,hendrycks2020augmix}, and fault-robust training has been
explored for process virtual sensors\cite{ding2023zeroshot}, with data-centric and denoising defences against input
perturbations proposed for neural-operator surrogates\cite{roy2026beyond,roy2026datacentric}. We retrained each
architecture and seed with fault augmentation (fault-aware training): with probability 0.5, each training sample had one to three probes
faulted, with a gain drawn from 0.6--0.9 or 1.1--1.4, set to zero, or held at the training mean. Gain 0.5 was
omitted from the augmentation, which did include gain zero. Data, split, epochs and evaluation were otherwise unchanged.

Fault-aware training lowered the half-gain failure rate in all nine initial architecture--seed pairs, to 6.0--23.5\% (Fig.~2d and
Table~1), and the paired reduction excluded zero in eight. The exception, a CNN seed, fell from 13.6\% to 8.5\%. On shot
11926 the seed-0 fault-aware networks stay within tolerance in all 23 post-onset slices (maximum errors 1.9, 1.1 and
2.8~cm for the MLP, CNN and DeepONet; Fig.~2a). The fault-aware CNNs and DeepONets (6.0--8.6\%) fall
below the reference's 16.0\%; the fault-aware MLPs (12.3--23.5\%) do not consistently do so. Dead-probe failures fall in
every pair, to 8.4--10.8\% for DeepONet and 15.9--24.7\% for the CNN, and every paired reduction excludes zero. Polarity
flips, which were not used in training, also fall (seed 0: from 42.2\% to 19.0\% for the CNN).

Two registered extensions added seven training seeds with the same split, recipe and fault endpoint. The reduction
replicated in all six pairs for seeds 3--4 and all 15 pairs for seeds 5--9, so it held in all 30 architecture--seed
pairs, and every fault-aware rate over the ten seeds lay between 3.6\% and 23.5\% (Table~1; Supplementary Note~S7).
These are ranges across trained instances, not confidence intervals. On the same clean-eligible discharges for each
original--fault-aware pair, the paired whole-discharge bootstrap interval of the reduction excluded zero in 14 of the
15 seed-5--9 comparisons (the exception, a DeepONet seed, $-3.75$ points, interval $-8.75$ to $+1.25$). Figure~1d
retains the initial three-seed cohort; Fig.~2d,e show all ten seeds.

The benefit depends on the fault's severity (seed 0; Supplementary Fig.~S9 and Table~S10). For the original MLP and CNN, failures
rise monotonically as the gain departs from 1. For every estimator they stay at or below 10\% at gains 0.9 and 1.1, as
registered, and gain 0.5 and the dead probe reproduce the rates above. The fault-aware MLP and CNN fail less than their
originals at every gain from 0.1 to 0.7. At an over-reading gain of 1.5, outside the 1.1--1.4 training band, fault-aware
training is not consistently better (MLP 37.0\% to 30.4\%, CNN 31.3\% to 27.8\%, DeepONet 12.2\% to 13.3\%).

The most direct recovery evidence comes from matched comparisons, an outcome-informed analysis (Methods). For the nine initial original networks, we took the probe--discharge pairs in which a
network has a silent, sustained half-gain failure (33--193 pairs per network). On these pairs, the matching fault-aware network
is not sustained-wrong in 67--97\%, and the projected ridge in 53--93\%. For dead probes the
corresponding shares are 66--95\% and 41--75\%. The endpoint is ``not sustained-wrong'', meaning wrong in fewer than half
of the post-onset slices, not continuously correct. Taken retrospectively, at least one of the two alternatives avoids
the sustained error in 70--98\% of half-gain pairs and 72--95\% of dead-probe pairs. Most of these failures were therefore avoidable with a fixed tested alternative, using exactly the
same faulty readings. The seed-0 sensitivity maps show how the
fault-aware networks differ: the displacement caused by OBV18 falls from 6.94 to 1.99~cm (MLP), 4.90 to
1.46~cm (CNN) and 3.65 to 0.65~cm (DeepONet), and $d_\mathrm{eff}$ rises to 32.6, 42.0 and 44.4, consistent with a
reduced dependence on individual probes.

\textbf{Clean cost.} The remedy has a cost that must be measured. Across all 30 pairs, fault-aware training changed the
clean field error by $-1.9$ to $+3.1$ percentage points, and six pairs exceeded the 1-point limit we registered in
advance: the seed-0 CNN (5.71\% to 8.78\%, although its $Z$ error improved), the seed-1 MLP ($+1.54$), the seed-3 CNN
($+1.87$), the seed-5 DeepONet ($+1.12$), the seed-6 CNN ($+1.91$) and the seed-6 DeepONet ($+1.21$) (Fig.~2e; Supplementary
Tables~S3 and S8). On shot 11926 the seed-0
fault-aware MLP is off by up to 10~cm before any fault is applied (Fig.~2a).

\textbf{Response to real motion.} A lower fault response could also come from
a network that follows real plasma motion less closely. On flat-top slices, with no filtering on prediction error,
tracking of small motions varies (median correlation with EFIT 0.27--0.76 across networks, 0.49 for
the projected ridge). Fault-aware training moved this tracking in both directions (higher in four of nine pairs,
lower in five). Our preregistered criterion for preserved tracking, applied to an outcome-informed replacement statistic (Methods), was met by one pair only. A registered discharge-balanced control
over all 30 pairs, using every pair of flat-top slices whose EFIT axis heights differ by at least 2~cm, could not
discriminate either. No fault-aware network met its criterion, but neither did the reference or 27 of the 30 original networks (pooled
slopes of predicted on EFIT motion 0.03--0.94 for the originals and 0.72 for the projected ridge, with wide
whole-discharge intervals). Fault-aware slopes were higher than their originals' in about two-thirds of pairs, so there
is no sign of a systematic loss, but preserved fine-motion tracking is still not established (Supplementary Note~S9).

\section*{Decision sensitivity and fault detectability}

The networks differ in their reliance on individual probes. For the seed-0 MAST networks we computed $\Delta Z_j$, the exact
displacement of $Z$ from its clean prediction when probe $j$ reports half its value, at one flat-top slice
of every held-out discharge. We also computed its first-order estimate $\Delta Z_j \approx -\tfrac12 x_j\,\partial Z/\partial x_j$
(Methods). Averaged over discharges, the maps show where each estimator is sensitive (Fig.~3a). OBV18, the probe of Fig.~1, is
the most influential probe for the three networks and the third most influential for the projected ridge: its mean
displacement is 2.3~cm for the projected ridge, 3.7~cm for
DeepONet, 4.9~cm for the CNN and 6.9~cm for the MLP. We summarise concentration by an effective number of probes,
the participation ratio $d_\mathrm{eff} = (\sum_j a_j)^2/\sum_j a_j^2$ with $a_j=|\Delta Z_j|$, previously applied to field
Jacobians\cite{roy2026onepixel} and used here for finite decision responses (Supplementary Note~S2). These
finite responses combine the learned map, the signal amplitude and the axis extractor; they are not pure derivatives. Median
effective dimensions are 29.6 for the MLP, 35.0 for the CNN, 35.9 for DeepONet and 38.5 for the projected ridge, out of
76 probes.

\begin{figure}[p]
\centering
\makebox[\textwidth][c]{\begin{minipage}{183mm}
\includegraphics[width=0.95\linewidth]{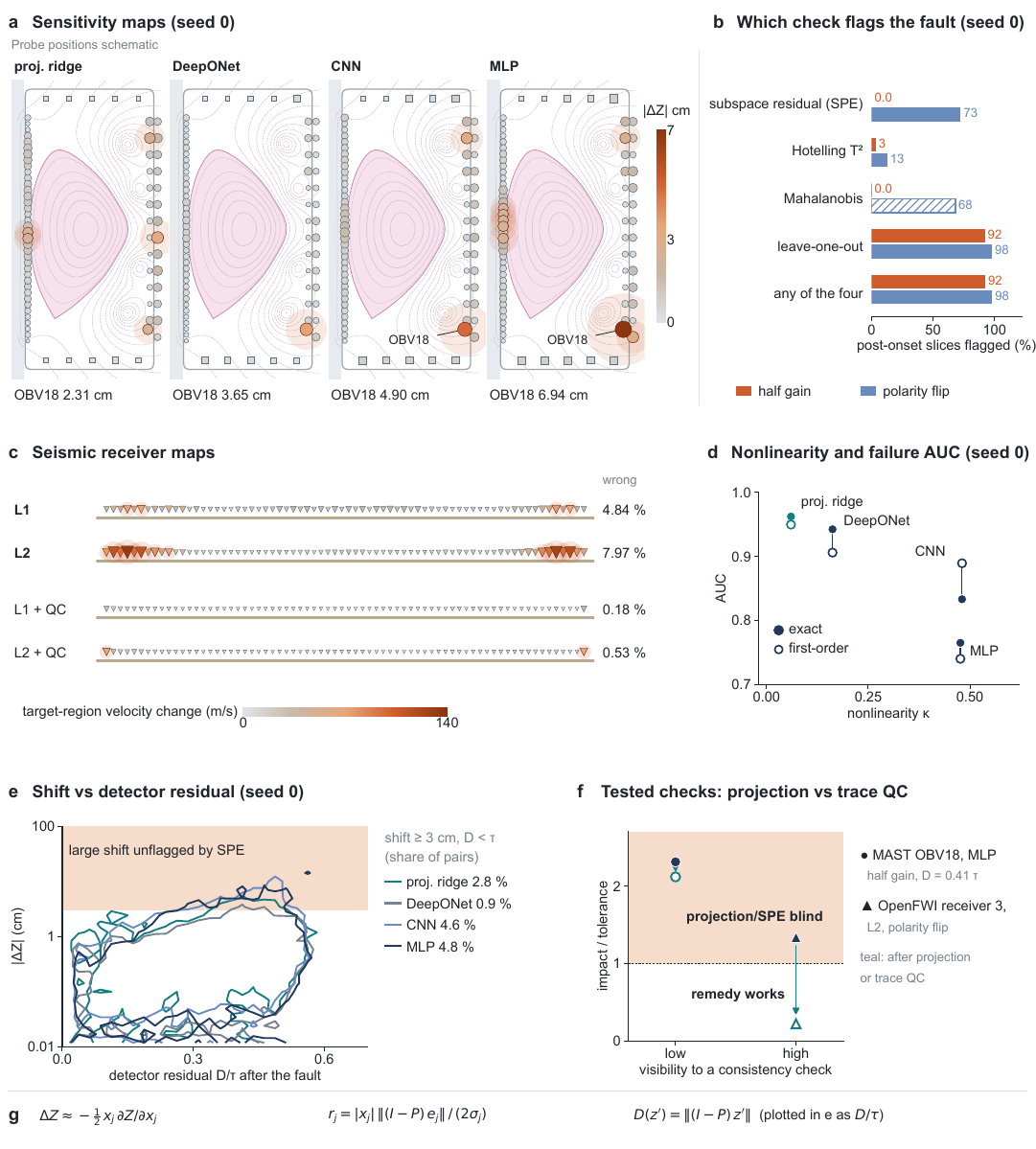}
\par\vspace{3mm}{\legendstyle\fontsize{8.8}{9.6}\selectfont\setlength\parskip{.5pt} \textbf{Fig. 3 | Seed-0 failures are associated with
nonlinear decision responses; consistency checks have fault-dependent effects.}
MAST panels use the seed-0 networks; $\Delta Z_j=Z(\text{faulted})-Z(\text{clean})$ is the displacement of the
predicted axis height from the clean prediction, not an error relative to EFIT.
\par\textbf{a}, Sensitivity maps for MAST: mean $|\Delta Z_j|$ over the 85 held-out discharges when probe $j$ reports half its
value, at one flat-top slice per discharge (schematic positions, not surveyed coordinates; OBV18 locator as in Fig.~1). OBV18 has the largest
displacement for the three networks and the third largest for the projected ridge (values under each map).
\par\textbf{b}, Post-onset slices flagged (\%) by each consistency check over all $85\times76$ probe--discharge pairs,
for half gain and polarity flip: subspace residual (SPE) 0.0 and 73; Hotelling $T^2$ 3 and 13; Mahalanobis 0.0 and 68
(hatched); leave-one-out redundancy 92 and 98; any of the four 92 and 98. Each detector has 1\% false
alarms on clean validation slices.
\par\textbf{c}, Seismic receiver maps: mean change in target-region velocity when each of the 70 receivers is reversed alone
(62 test cases; 59 for QC-L2; shared scale 0--140~m\,s$^{-1}$). Trace QC damps the most sensitive end receivers except the two
outermost. Right: share of wrong case--receiver pairs.
\par\textbf{d}, Nonlinearity $\kappa$ against the AUC
with which midpoint responses distinguish persistent failures on the same discharges (filled, exact; open, first-order). Labels
use the earlier two-part criterion (Methods), not the 3~cm rule of Table~1.
\par\textbf{e}, Displacement $|\Delta Z_j|$ against detector visibility $D/\tau$ for all 6,460 probe--discharge pairs, with
$D$ the subspace residual and $\tau=3.585$ the alarm threshold. The shaded zone marks displacements of at least 3~cm
unflagged by the subspace residual: instantaneous exceedances, not the persistent rates of Table~1.
\par\textbf{f}, Displacement relative to the tolerance (3~cm for MAST, 100~m\,s$^{-1}$ for OpenFWI) before and after a
consistency-based remedy: projection leaves the MLP's OBV18 displacement almost unchanged (2.31 to 2.12), whereas trace QC
lowers the reversed seismic trace's L2 displacement from 1.34 to 0.23.
\par\textbf{g}, Definitions (Methods).\par}
\end{minipage}}
\end{figure}

Concentration alone does not separate the estimators; agreement with the first-order response separates them more
clearly. For the projected ridge and DeepONet the first-order estimate is close to the exact displacement (median
nonlinearity 0.06 and 0.16). Their responses at each discharge's midpoint distinguish persistently failing
probe--discharge pairs with areas under the receiver operating characteristic curve (AUCs) of 0.95--0.96 and 0.91--0.94 (Fig.~3d). For the seed-0 MLP and
CNN the nonlinearity is 0.48, and exact midpoint responses discriminate persistent failures less well (AUC 0.77 and
0.83, below the 0.9 we had predicted). These AUCs use the earlier two-part wrong-decision criterion (Methods), not the strict 3~cm rule of Table~1.
They are associations on the same held-out discharges, not prospective predictions, and because vulnerability
varies with the seed they describe trained networks rather than architectures.

To test such responses prospectively, we then froze a label-free input-response screen before auditing further trained instances. For each network, its score was the
fraction of probe--discharge pairs whose exact half-gain displacement at fault onset reached at least 3~cm, without consulting
EFIT. Screening records were saved before the persistent-fault audit. In the second, five-seed extension (seeds 5--9; 30 original and
fault-aware networks), this score correlated with the subsequent conditional failure rate (Spearman $\rho=0.855$;
$\rho=0.642$ among the 15 original networks alone). Among the six originals of the first extension (seeds 3--4), $\rho$ was 0.83
(exact two-sided permutation $p=0.0583$). Across the 21 originals of seeds 3--9 (Fig.~2c), the screen ($\rho=0.72$) ranked
vulnerability better than clean field error ($\rho=-0.47$) or the 95th percentile of the clean axis error ($\rho=0.53$),
which itself needs EFIT labels. Within one architecture across seeds, however, the screen did not rank which seed would
fail ($\rho=0.04$--$0.27$, $n=7$ each, not significant). It therefore separates architectures, and original from
fault-aware networks, but does not pick out the vulnerable seed of one architecture. This is prospective evidence across
trained instances on the same held-out discharges, not validation on new discharges. Pair-level discrimination also
depended on clean eligibility (median original-network AUC 0.813 and 0.797 on eligible discharges for the two
extensions, versus 0.599 and 0.660 on all discharges; Supplementary Note~S7).

The half-gain faults are also hard for the subspace residual to detect; this check measures the total residual of the
reported vector from the training subspace. At the audited onset slices, every half-gain residual stays below 0.66 of the alarm threshold, and for
OBV18 its median is 0.41 (Fig.~3e). These small residuals show that the calibrated residual check can miss consequential
changes, consistent with its known sensitivity to fault direction\cite{qin2003statistical}. As a remedy, projecting the networks'
inputs onto the training subspace did not substantially reduce their
sensitivity to OBV18 (MLP 6.94 to 6.36~cm, CNN 4.90 to 5.13~cm), and the preregistered prediction that it would
was not met. Against small additive biases, projection did help: in an earlier single-slice search (Methods), it
reduced the discharges with a wrong decision from 21 of 63 to 13 of 60 for the MLP and from 22 of 62 to 14 of 59 for the
CNN, at a clean cost below 0.5 percentage points.

Silence depends on the check rather than on the fault. We compared the subspace residual with three other input-only
detectors on the seed-0 persistent scan, each thresholded at 1\% false alarms on clean validation slices (Fig.~3b; Methods; Supplementary Table~S9).
Hotelling $T^2$ on the subspace scores flagged 3.3\% of post-onset half-gain samples, and the Mahalanobis distance none
(its shrinkage covariance was near-singular, which left that detector effectively insensitive to these faults). A leave-one-out
analytical-redundancy check, which predicts each probe from all other inputs, flagged 92.0\% of them. Of the seed-0
MLP and CNN failures that were silent to the subspace residual, it flagged 97.9\% in at least half of their
post-onset samples. A gain error scales one reading along directions the training data already populate, so it barely
moves the subspace residual, but it breaks that channel's agreement with its neighbours. With silence defined as
unflagged by all four detectors, the seed-0 half-gain rates fall to 1.2--2.5\% for the original networks and 2.5\% for
the projected ridge, so the networks no longer exceed the reference, contrary to our registered prediction. The combined check costs more false alarms, 2.0\%
of clean validation and 1.6\% of clean test slices. Recalibrated to 1\% on validation, it alarms on 0.48\% of clean test
slices and leaves the rates almost unchanged (1.2--5.1\% across the seven estimators). This is an actionable sensing
result: the audit identifies which check catches which fault, and a per-channel redundancy check catches the half-gain
faults that subspace checks miss. The panel was evaluated for seed 0 only. On the 245 later discharges of the replication above, we evaluated
the subspace residual combined with the leave-one-out check, at 1\% validation false alarms (0.85\% on clean later
slices), for all 60 networks. Judged by this combined check, the failure rate stayed at or below 10\% for 28 of the 30 originals but not for two (14.4\% and 11.2\%), so our
registered prediction that it would cover every original failed. With it in place, fault-aware retraining changed the
rate by less than 5 points in either direction in 27 of 30 pairs. The check buys this by withholding about 92\% of the faulted readings, so
the detector and the estimator must be qualified together, with the availability cost reported.

The seismic-imaging comparison in Fig.~3c,f illustrates the complementary detector response. Here InversionNet
reconstructs subsurface velocity from surface receiver traces; its two released checkpoints were trained with L1 and
L2 losses (the full audit is presented in Fig.~4). The L2 model concentrates its sensitivity on receivers at the ends of
the array ($d_\mathrm{eff}$ 31.4 versus 51.5 of 70; Fig.~3c). A reversed trace disagrees with its neighbours, and trace
quality control (QC) reduces the displacement caused by those receivers from 112--134~m\,s$^{-1}$ to 8--25~m\,s$^{-1}$, except at the two outermost
receivers, which have neighbours on one side only. Trace QC, which compares each trace with its neighbours, is the
seismic counterpart of the redundancy check: it helped against the reversed trace, as redundancy did against half gain
on MAST, whereas the subspace residual and input projection left substantial half-gain vulnerability (Fig.~3f).

\section*{Seismic and thermal audits reveal distinct outcomes}

The temporal replication establishes the trained-instance result on MAST. The remaining cases test its scope:
they distinguish other responses to faulty inputs, rather than serving as replications of that result. We tested released models in seismic and thermal settings, distinguishing
reported-input faults from a physical-input control (Fig.~4; Supplementary Figs.~S2--S4). The earthquake-location case
uses real seismometer records; the seismic-imaging, thermal-plate and chip cases use simulated benchmark data, so they
test how the audit separates kinds of failure rather than adding further experimental evidence. Seismic velocity models are
classically obtained by full-waveform inversion\cite{tarantola1984inversion,virieux2009fwi}, and inversion networks now
offer a fast data-driven alternative\cite{yang2019dlinversion,adler2021seismic,wu2020inversionnet}. InversionNet maps
the records of 70 surface receivers to a subsurface velocity map\cite{wu2020inversionnet}; we used the two checkpoints
released with the OpenFWI benchmark\cite{deng2022openfwi}, trained with L1 and L2 losses, which have nearly equal clean
accuracy (mean absolute error 0.0133 and 0.0141 in normalised velocity units on 1,000 test cases). The decision quantity
is the mean velocity in a fixed deep target region. Reversing the polarity of one receiver's trace makes the L2 model
wrong in 48 of 62 test cases and the L1 model in 23 (Fig.~4a): as on MAST, two models of nearly equal accuracy differ
about twofold in vulnerability. Standard trace QC, which replaces a trace that departs from the median
of its neighbours, reduces the wrong cases to 17 of 59 (L2) and 8 of 62 (L1). In a 16-case subset, a classical full-waveform
inversion started from a neutral model changed little under these faults but was too inaccurate (errors of about
370~m\,s$^{-1}$) to demonstrate recovery. An inversion started from the network's prediction inherited the network's error.
This comparison therefore could not show whether the failures are avoidable.

To test whether this loss dependence belongs to the two released checkpoints, and whether the failures can be avoided
on the same records, we retrained InversionNet with each loss and three seeds, each with a fault-aware twin, and
repeated the single-receiver audit on 150 held-out test cases (Methods; Supplementary Note~S16 and Table~S19). In every
seed the network trained with the L2 loss was the more vulnerable: one reversed trace made it wrong in 78--81\% of
eligible cases, against 65--68\% for L1, and wrong without a trace-QC flag in 11--30\%, against 9--14\%. Within the L2
loss the seeds differed by up to 18 points, but their clean errors also differed by a third, so the registered
criterion for a seed effect at matched accuracy was not met. Trace QC flagged all but 188 of the 4,904 failing receiver
reversals of the original networks, and on the same faulty records QC followed by the same network avoided 95\% of
these failures and the fault-aware twin 64\%; of the 188 unflagged failures, QC avoided 23\% and the twin 55\%.
Fault-aware training lowered the unflagged-failure rate in all six pairs, but its paired interval excluded zero in only
one, and a label-free screen did not rank the networks (Spearman $\rho=0.36$ over 12 networks). We therefore describe
the seismic failures as model- and loss-dependent and largely avoidable by trace QC; because the seed differences are
not separable from clean accuracy, seismic imaging does not add a second domain with an instance effect.

Earthquake location from real seismometer records gave a clearer attribution (Fig.~4b; Supplementary Note~S14). We trained a locator following
TEAM-LM, the location and magnitude variant of the transformer earthquake alerting model\cite{munchmeyer2021teamlm}, with ten seeds, each with a fault-aware twin, on aftershocks of the 2009
L'Aquila earthquake recorded by 51--53 stations\cite{bagagli2023aq2009}, and compared it with a classical locator built
on PhaseNet picks\cite{zhu2019phasenet}, scoring epicentres against the double-difference catalogue with a 1.5~km
tolerance. After an outcome-informed but registered re-gate of competence (Methods), the original networks located 88.5--89.7\% of 1,781 test events
within tolerance (fault-aware twins 88.7--90.5\%) and the classical locator 86.2\%. The seeds had similar failure rates: their half-gain failure rates spanned
0.65 points, so the instance effect seen on MAST did not appear. Instead, a constant offset on one of the five
earliest-picked stations, a fault absent from training, placed the epicentre at least 1.5~km from the catalogue location,
without being flagged, in 16.0--21.9\% of correctly located events for every seed. The station check was in practice a
flat-trace check: its frozen pick-residual threshold (21.3~s) was set by gross outlier picks, so it flagged only flat
channels (Methods). The pick-based locator was not wrong in about 81\% of
these cases on the same faulty readings, because its picks ignore the offset. Fault-aware training lowered the half-gain
rate in 9 of 10 pairs but left the offset failures at 13.5--16.3\%. This is a pipeline-level failure common to every
seed, which an estimator built on arrival times does not share: a contrast to the MAST instance effect rather than a
second example of it, and the counterpart of the seismic-imaging case.

\begin{figure}[p]
\centering
\makebox[\textwidth][c]{\begin{minipage}{183mm}
\includegraphics[width=\linewidth]{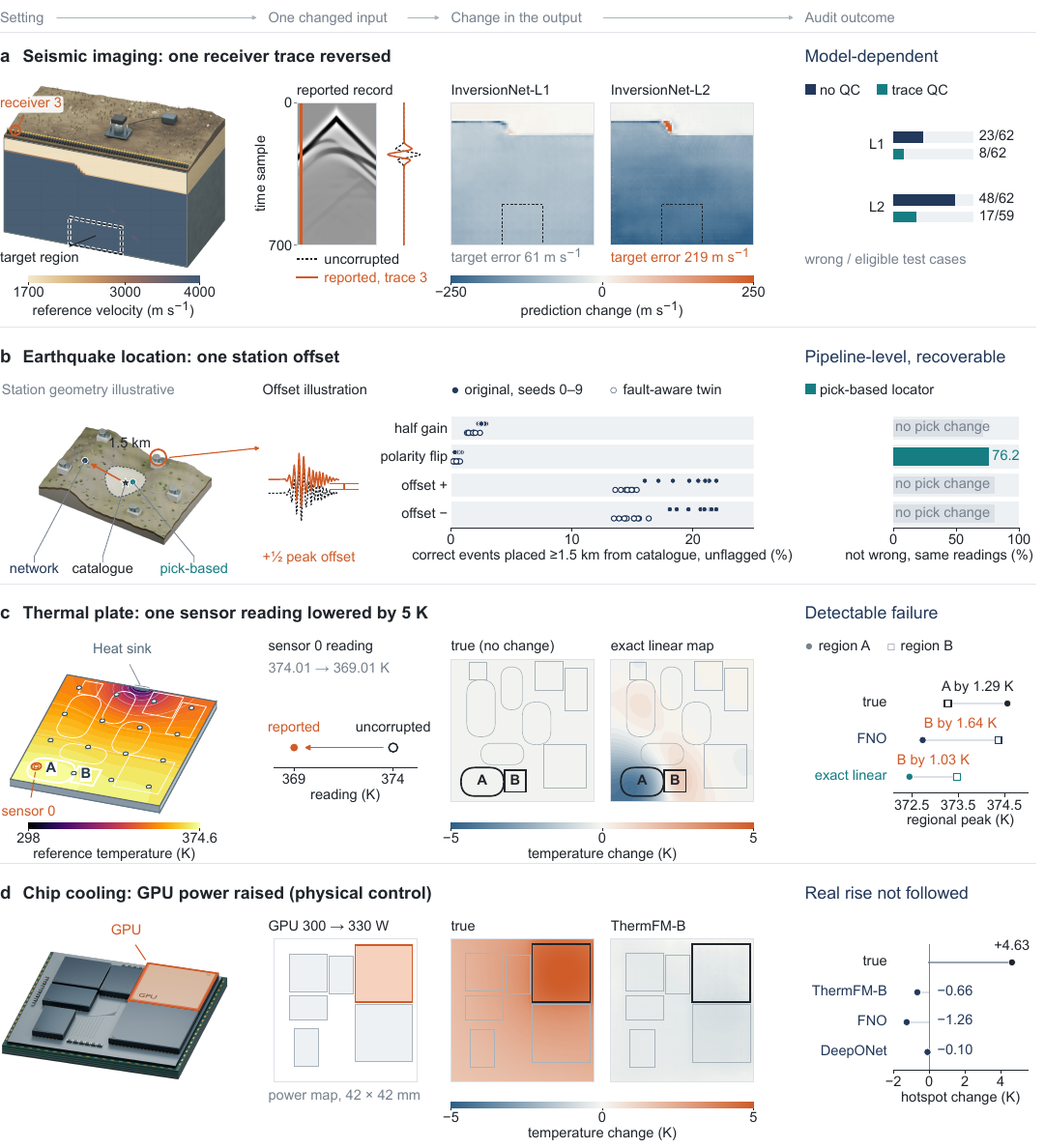}
\par\vspace{3mm}{\legendstyle \textbf{Fig. 4 | Distinct fault responses in seismic and thermal sensing, with a physical-response control.}
Orange, changed input and wrong decisions; navy, trained networks; teal, reference methods and QC; black, reference values.
Maps: blue negative, orange positive change; one scale per row.
\par\textbf{a}, Released OpenFWI InversionNet checkpoints (FlatFault-A). The illustrative block carries the saved
velocity field; dashed boxes mark the target region. Receiver 3 of 70 (zero-based) is polarity-reversed
(uncorrupted trace dashed). Maps show faulted-minus-clean velocity. Wrong requires target-mean error
$\geq$100~m\,s$^{-1}$ and $\geq$50~m\,s$^{-1}$ above clean. Bars: eligible cases with at least one wrong
single-receiver reversal, before and after trace QC.
\par\textbf{b}, AQ2009 aftershocks, 1,781 test events. Terrain, stations and trace are illustrative. One of the
five earliest-picked stations receives an offset. Star: catalogue location; ring: 1.5~km tolerance.
Dots: clean-correct events placed $\geq$1.5~km from the catalogue and unflagged, per seed
(filled: original; open: fault-aware). Offsets were absent from training. Bars: pick-based recovery on the same
readings among wrong, unflagged original-network cases, pooled across seeds. Half gain and offsets leave
picks unchanged (grey); only polarity flip tests recovery with changed picks.
\par\textbf{c}, TFRD plate (16 sensors; heat sources outlined); one reading is lowered by 5~K with the field
unchanged. The released Fourier neural operator (FNO) and the exact linear map rank region B (squares) above A
(circles). The subspace detector (rank 4, 1\% false alarms) flags the edit. Three retrained and two of three fault-aware
FNOs also rank B first; the third recovers by 0.02~K.
\par\textbf{d}, Control (IC-ThermBench, anchor 12040; schematic heights): raising GPU power from 300 to 330~W raises the
reference hotspot by 4.63~K. Chiplet outlines; GPU black. It lies outside the per-case training powers.\par}
\end{minipage}}
\end{figure}

The thermal rows show the two remaining outcomes. In the heat-source plate of the TFRD temperature-field reconstruction benchmark\cite{chen2023tfrd}, one temperature
reading lowered by 5~K (from 374.01 to 369.01~K, with the field unchanged) makes the released Fourier neural operator
(FNO) and the exact linear map from the released basis rank region B hotter than region A, reversing the true ranking
(Fig.~4c). This edit is not silent: the plate's own subspace detector (rank 4, 1\% false alarms) flags it. It is a
detectable failure shared by every tested estimator but one: three FNOs retrained with different seeds also rank region B
first, as do two of three fault-aware FNOs; the third recovers by a 0.02~K lead. To ask whether plate failures belong to
the trained instance, we audited all 1,000 test fields, 16 sensors and five fault types with the three retrained and
three fault-aware FNOs (Methods; Supplementary Table~S15). Unlike MAST, where the seed moved the failure rate by more
than 40 points, the retrained FNOs reproduce the released one and agree with each other to within $\pm0.001$ in the
share of samples with at least one silently wrong hottest-region decision ($+5$~K bias 2.2\%, $-5$~K 3.0\%, stuck 7.4\%).
They also match the exact linear map (2.4\%, 2.9\% and 7.8\%). The detector flags every dead and half-gain fault, 99.4\%
of bias faults and 84.5\% of stuck faults. The plate failures therefore track the 16-sensor layout and the
hottest-region margin (31\% of samples lead by less than 0.5~K, and where the original networks fail the median lead is
0.31~K), not the trained instance: the audit separates instance-driven failures from layout- or decision-driven ones.
Fault-aware training made far fewer wrong decisions, flagged or not (0.13--0.58 of samples against
0.73--1.00 across fault types) but only modestly fewer silent ones (stuck 4.4--5.1\%, with overlapping intervals for the
$\pm5$~K bias). This came at 3.1--3.4 times the released FNO's clean reconstruction error (hottest-region accuracy 0.996 to 0.98). Where an
original FNO was silently wrong, the fault-aware twin was right in 38--42\% of cases and the linear map in 27--28\%.

The chip case from IC-ThermBench\cite{icthermbench} is a control of a different kind (Fig.~4d). Full-chip
temperature maps are routinely estimated from a few on-die sensors\cite{nowroz2010thermal,sharifi2010onchip}, and here the
input change is physical: raising the graphics-processing-unit (GPU) chiplet's power from 300 to 330~W raises the reference hotspot by
4.63~K\cite{huang2006hotspot}, while the released ThermFM-B\cite{huang2026thermfm}, FNO and DeepONet models predict
$-0.66$, $-1.26$ and $-0.10$~K. This is a fixed-layout extrapolation, because every power change lies outside the
per-case training values, but it shows why an audit must ask whether the true field changed. A model that ignores an
input passes a sensor-fault test for that input and fails when the same change is real.

\begin{researchbox}{Scope of these results}
\textbf{Scope.} One injected fault in one input channel at a time, offline, scored on a prescribed decision. On MAST:
experimental measurements, 30 networks (three architectures, ten training seeds) and their fault-aware versions, and
EFIT as the reference; a failure is a sustained magnetic-axis error of at least 3~cm, unflagged by the subspace-residual
check, and a discharge counts if any one of its 76 single-probe faults causes one; the replication used 245 later,
untouched discharges. Elsewhere: released and retrained seismic-imaging models, released and retrained thermal-plate models, an
earthquake locator trained with ten seeds on seismometer records, and a chip-thermal physical-response control in which
the input change is real.
\end{researchbox}

\section*{Conclusions}

Single-sensor fault vulnerability varied with the individual trained virtual sensor, and that ordering replicated
on later experimental measurements. Across 30 original MAST networks, failure-rate rankings correlated at $\rho=0.80$
between the earlier and later discharges, with correlations of 0.59--0.79 within each architecture. This extends the
established observation that held-out accuracy leaves model behaviour
underspecified\cite{damour2022underspecification,marx2020predictive} to a temporally replicated, detector-relative
decision endpoint in one physical sensing system. Qualification had a practical consequence: choosing by the fault
audit rather than clean accuracy lowered sustained failure unflagged by the subspace-residual check from 55.5\% to
14.2\% on the same 155 eligible later discharges.
The result supports auditing the particular trained model that will be deployed, and repeating qualification after
retraining, including the sequential and task-by-task updates now proposed for scientific field
operators\cite{roy2026opus,roy2026geode}. The audit needs only queries and reports three distinct quantities: decision error, detection and recovery
by a fixed alternative estimator on identical faulty readings. Its model-selection benefit is established here for
the specified MAST endpoint and later discharges from the same machine.

The comparison on identical readings narrows the attribution, and the kinds of failure it separates call for different
engineering responses. On MAST, a fixed fault-aware twin or projected ridge often avoids the sustained EFIT-referenced
error on the same corrupted trajectory, so failures that are silent to subspace checks but avoidable call for qualifying
or retraining the trained instance and for a per-channel redundancy check. In seismic imaging the failures depend on the
model and its training loss, and standard trace quality control flags and repairs most of them, a working classical
safeguard. Earthquake location from seismometer records showed the contrasting, pipeline-level kind of failure:
training seeds failed at similar rates under a constant station offset, which a pick-based locator, immune to it by design, avoided in
about 81\% of cases on the same readings. On the TFRD plate, the original retrained networks and the exact linear map
have similar population failure rates, so those failures follow the sensor layout and the decision margin rather than the
trained instance; whether they reflect an information limit, which would call for more or better-placed sensors, was
not tested, because the exact map is a pseudoinverse fitted to healthy data rather than a fault-robust estimator. In the
chip control, where the input change is real rather than a sensor fault, the released models did not follow an input
they should have followed, which calls for checking that a model follows the physics it should. A negative case marks
the boundary: in an ocean sea-surface-temperature reconstruction, no single half-gain fault moved the index as far as
the 0.3~K screen threshold (Supplementary Note~S12).
These distinctions also guide which checks to pair with a model. Silence is relative to a check: subspace checks
suit faults that leave the healthy pattern, per-channel redundancy a gain error on one channel. On MAST the subspace
residual missed almost every half-gain sample, whereas a per-channel leave-one-out check caught 92\% of them at a clean-test
false-alarm rate of 0.10\% (0.5--2.0\% for the combined four-detector check, depending on calibration); trace QC played
the same role for reversed seismic traces.
Detectors of other kinds, built on
ensemble disagreement\cite{lakshminarayanan2017ensembles}, conformal intervals\cite{lei2018conformal,angelopoulos2023conformal},
uncertainty estimates\cite{psaros2023uq} or learned anomaly scores\cite{chandola2009anomaly}, are complementary, and
whether they flag low-residual faults is an empirical question that the same audit can answer.

Fault-aware training improved the estimator without requiring new measurements. Its half-gain
reduction held in all 30 architecture--seed pairs but was not consistent at an over-reading gain outside its training
band. It is not free: six of the 30 pairs exceeded the allowed field-error cost, and whether retrained networks still
track small plasma motions must also be checked. Both must be measured for any network that is retrained, in the same way as its fault response.
Detection offers a different trade-off: the combined redundancy check removed most of the specified silent failures
while withholding about 92\% of faulted readings. Lower error among retained estimates and continued availability are
different requirements, so neither retraining nor detection alone establishes operational reliability.

These findings matter most where virtual sensors feed decisions. Digital-twin practice already calls for verification,
validation and uncertainty quantification of model components\cite{nasem2024digital}, and fusion devices increasingly
place learned equilibrium reconstruction and control in the loop\cite{degrave2022magnetic,seo2024tearing,zheng2024hl3equilibrium};
language-model agents are also being developed to operate reactors and other energy systems\cite{lee2026agentic,lee2026multidomain}.
The main endpoint concerns a fault-induced discrepancy from EFIT. A complementary failure is to hide an excursion
that the clean estimate identifies. Such under-reporting could matter if the estimate were used for feedback, but its
consequences depend on the controller. In outcome-informed follow-ups, registered after the initial clean-tracking
feasibility gate failed (Supplementary Note~S17 and Fig.~S10), we took time slices of the 85 test and 245 later discharges
at which the EFIT axis was displaced by at least 3~cm from its discharge-median height and each network, on clean inputs,
saw the displacement (ramp phases included, where some displacements are programmed shape changes). A single
half-gain probe fault, unflagged by the subspace check, returned the estimate to the usual height in 5--33\% of these
slices for the original networks (median 18\%), against a median of 7\% after fault-aware training (lower in 27 of 30
pairs) and 4\% for the original networks when the leave-one-out check was added. Over whole excursion episodes, the worst such fault delayed or
suppressed the network's indication of the excursion in a median 26\% of episodes, mostly by suppressing it. Unlike the
apparent displacements, which network is most exposed was not predictable from the false-displacement rate, across
discharge sets or by a label-free screen. Masking was therefore observed in outcome-informed analyses, but was not a
replicated property ranking trained instances. These observations do not establish a validated controller response
or a vertical displacement event; the further episode-level analysis and failed closed-loop feasibility tests are
reported in Supplementary Note~S17.
For such systems we recommend three practices, which together form a qualification protocol that can be applied to
any trained virtual sensor using only queries (Supplementary Fig.~S6). First, qualify on a reference-labelled set and
confirm the selection on later data. Report for each trained virtual sensor its decision error under each specified single-sensor
fault, the share of those faults each deployed detector flags (subspace and per-channel redundancy checks differ
sharply), and whether a reference estimator recovers the decision from
the same readings. Second, use sensitivity maps to prioritise probes for monitoring, with their predictive value checked
prospectively, and audit both signs of decision error, apparent and hidden displacements. Third, treat fault-aware training as a qualification step whose clean-data and motion-tracking costs are
measured, not assumed.

The evidence status and limits of each analysis are detailed in Supplementary Note~S11.

\FloatBarrier
\section*{Methods}

\subsection*{Datasets, reference fields and data splits}

Mega Amp Spherical Tokamak (MAST) recordings were obtained through TokaMark v1 on FAIR-MAST, from the first 1,000 discharges in shot-number order in the extraction list \cite{tokamark2026,fairmast2024}. Extraction yielded 861 discharges; two whose signal and label records were misaligned were dropped, leaving 859 discharges and 60,649 complete time slices (688 training, 86 validation and 85 test discharges). Inputs were averages over a 5~ms window at each time of the EFIT equilibrium reconstruction; labels were poloidal-flux fields, $\psi(R,Z)$, on a $65\times65$ grid \cite{lao1985efit}. Of 103 candidate channels, 15 were non-finite in more than 5\% of slices and were removed. The retained 88 channels comprised 76 magnetic probes and flux loops (the magnetic channels, called probes in the main text), plasma current $I_p$, ten poloidal-field coil currents and the solenoid current. Non-finite availability documented missing data, without identifying the hardware cause.

The split was 80/10/10\% by discharge, with seed 20261016; slices from one discharge remained together. Flat-top slices satisfied $|I_p(t)|\geq0.5\max_t|I_p(t)|$ within that discharge. Ramp slices were excluded from the main fault endpoints. All 85 held-out discharges with a flat top entered the persistent scan. EFIT labels remained fixed during reported-input faults. They were reference reconstructions using magnetic information, rather than independent measurements of the plasma state.

OpenFWI FlatFault-A supplied synthetic seismic records with 70 receivers and five sources, paired with $70\times70$ velocity maps \cite{deng2022openfwi}. Released Los Alamos National Laboratory (LANL) checkpoints were reproduced on 1,000 test cases. The downloaded mirror files, \texttt{seis/vel2\_1\_32--33}, matched the original LANL files by SHA-256. From 64 test cases selected with seed 20261017, 62 passed each raw InversionNet model's clean decision gate.

Thermal analyses used IC-ThermBench S4 released checkpoints and HotSpot 6.0 references, and archived runs by one of the authors (K.K.) on the TFRD temperature-field reconstruction benchmark \cite{icthermbench,huang2006hotspot,chen2023tfrd}. TFRD fields had been generated with \texttt{recon-data-generator} (commit \texttt{82dac53}); configurations a/b/c corresponded to HSink/ADlet/DSine. The ranking experiment used configuration a: a $200\times200$ field on a $0.1\times0.1$ m plate and 16 sensors at all row/column combinations of 25, 75, 125 and 175. Training, validation and test indices were 0--7999, 8000--8999 and 9000--9999, respectively.

\subsection*{Reconstruction models and fault augmentation}

The MAST models mapped the 88 inputs to the flux grid. They comprised a multilayer perceptron (MLP; approximately 6.5 million parameters), a convolutional decoder (CNN; 3.1 million) and DeepONet (0.9 million). DeepONet used the branch--trunk representation \cite{lu2021deeponet}. The original and fault-aware networks used the same architectures, split, optimiser and 300-epoch training schedule; the initial comparison used seed 0.
Inputs were standardised channel-wise and flux targets were standardised with the training mean map and a single global standard deviation; both used training slices only. The MLP had three hidden layers of width 1,024 with Gaussian error linear unit (GELU) activations and a linear output of $65\times65$ values. The CNN mapped the inputs through a two-hidden-layer MLP (width 512) to a $64\times9\times9$ tensor, then applied three stride-2 transposed convolutions ($4\times4$ kernels; 64, 32 and 16 channels), each followed by a $3\times3$ convolution and GELU, and cropped the $72\times72$ output to $65\times65$. DeepONet used a branch MLP (three hidden layers, width 512) and a trunk MLP on standardised $(R,Z)$ grid coordinates (three hidden layers, width 256), both with 256 output features, combined by an inner product plus a scalar bias. All networks minimised the mean-squared error in standardised flux with AdamW (learning rate $10^{-3}$, weight decay $10^{-5}$), batch size 512 and cosine annealing over 300 epochs. The checkpoint with the lowest validation normalised root-mean-square error was retained. A registered kill gate required validation error below 0.25 by epoch 20; no run triggered it. Clean field error was the median, over flat-top test slices, of $\lVert\hat\psi-\psi_{\mathrm{EFIT}}\rVert_2$ divided by the mean of $\lVert\psi_{\mathrm{EFIT}}-\bar\psi_{\mathrm{train}}\rVert_2$.

Under Amendment 18 of the dated study protocol (amendments are abbreviated below as, for example, A18, and registered predictions as, for example, P26), each training sample was corrupted with probability 0.5. The number of selected magnetic channels was uniform on $\{1,2,3\}$. Each selected channel received a uniformly selected fault category: gain, dead or stuck at its training mean. Gain values were drawn from $U(0.6,0.9)$ or $U(1.1,1.4)$. The EFIT target was unchanged. The half-gain test value, 0.5, lay outside these gain bands; dead-channel augmentation nevertheless exposed training to gain zero. This comparison therefore tested an omitted gain value, rather than unrestricted extrapolation to all unseen faults. Clean field and axis errors were evaluated alongside fault outcomes; the registered clean-cost criterion allowed at most a one-percentage-point rise in median field error.

\subsection*{Sensor-subspace reference}

Ridge regression supplied a closed-form linear comparator. In centred coordinates its coefficient matrix had the form $B_\lambda=(X^\mathsf{T}X+\lambda I)^{-1}X^\mathsf{T}Y$, where rows of $X$ and $Y$ contained training inputs and flux targets. A second comparator applied the same ridge map after projection onto a rank-$r=12$ training flat-top sensor subspace. Writing the standardised input as $z_j=(x_j-\mu_j)/\sigma_j$ and the orthogonal projector as $P=U_rU_r^\mathsf{T}$, this reference reconstructed from $Pz$. The retained subspace accounted for 99.86\% of training flat-top energy. We called it the \emph{sensor-subspace reference} (projected ridge in the main text): its constraints were empirical and were not derived from governing equations. Amendment 11 also applied this input projection to each frozen network without retraining.
Ridge used the standardised inputs with an appended intercept column and $\lambda=10^{-6}N_{\mathrm{train}}$, fitted to the standardised flux targets. The subspace was obtained by singular value decomposition of the centred training flat-top inputs. Ranks 5, 9, 12, 15 and 20 retained 91.9, 99.40, 99.86, 99.96 and 99.99\% of the input energy; rank 12 was frozen before any fault was evaluated. Amendment 20 repeated the seed-0 half-gain and dead-channel scans with the reference at ranks 9, 12, 15 and 20 (detector unchanged at rank 12; $\lambda$ was not varied). At 3~cm the conditional half-gain rate was 9.9\% (8/81), 16.0\% (13/81), 20.0\% (16/80) and 100\% (81/81). The registered prediction that every rank would stay within 10 points of rank 12 failed: with 20 retained directions the faulted channel passed through the projection and the reference behaved like unprojected ridge. The reference's robustness therefore depends on a rank that excludes the faulted channel's direction; the rank is a design choice, not a physical guarantee.

\subsection*{Magnetic-axis extraction and error thresholds}

The decision quantity was magnetic-axis height, $Z$, extracted identically from EFIT and every reconstructed flux field. The extractor selected a flux extremum within $0.3<R<1.4$ m and $|Z|<0.8$ m, then applied three-point quadratic refinement. For neighbouring values $\psi_-,\psi_0,\psi_+$ along the vertical grid direction, the refinement was
\begin{equation}
q=\frac{\psi_- -\psi_+}{2(\psi_- -2\psi_0+\psi_+)},
\qquad
\widehat Z=Z_0+\Delta Z\,\operatorname{clip}(q,-0.5,0.5).
\end{equation}
The eight-anchor Amendment 9 pilot exposed unbounded sub-pixel steps near flat extrema. The correction clamped the step to half a cell in both scalar and vectorised extractors before the full audit. Pilot outputs were retained separately.
Refinement was skipped when the extremum lay on the first or last row of the flux grid or when the curvature denominator was zero; the extremum was the single maximum of the sign-corrected flux inside the window (the sign was chosen on training slices). Against EFIT's own reported magnetic-axis height, the extractor applied to EFIT flux maps had a median absolute difference of 0.04~mm and a 95th percentile of 0.70~mm (every twentieth training slice), far below the 3~cm tolerance. Amendment 20 rescored the seed-0 scans at tolerances of 2, 3, 4 and 5~cm with the sustained and silent criteria unchanged. Conditional half-gain rates were: projected ridge 57.3, 16.0, 12.0 and 10.7\%; MLP 53.2, 40.7, 26.8 and 23.8\%; CNN 79.5, 50.6, 32.1 and 14.3\%; DeepONet 48.7, 22.0, 19.0 and 13.1\%; fault-aware MLP 30.7, 17.7, 6.2 and 3.6\%; fault-aware CNN 25.3, 6.3, 4.8 and 3.6\%; fault-aware DeepONet 8.8, 8.4, 3.6 and 2.4\%. The registered prediction that the MLP and CNN exceed the reference at every tolerance failed narrowly at 2~cm (MLP 53.2 versus 57.3\%), where the reference's larger clean error made the tolerance harsh for it; fault-aware rates were below their originals at every tolerance. For dead channels the reference fell from 81.5\% at 3~cm to 27.4\% at 5~cm.

The 3~cm threshold was a prescribed comparison tolerance. It was not established as an operational control limit. With clean error $E_0=|\widehat Z(x)-Z_{\mathrm{EFIT}}|$ and faulted error $E_f=|\widehat Z(x')-Z_{\mathrm{EFIT}}|$, the MAST analyses in Amendments 9--18 used
\begin{equation}
W_{\mathrm{rel}}=\mathbf{1}\{E_f\geq0.03~\mathrm{m}
 \ \text{and}\ E_f\geq E_0+0.02~\mathrm{m}\}.
\end{equation}
Amendment 18b added the strict rule $W_{\mathrm{abs}}=\mathbf{1}\{E_f\geq0.03~\mathrm{m}\}$ after observing that the relative rule gave greater allowance to a model with larger clean error. Both rules were retained with explicit labels. Current strict-rule figures used the absolute criterion; A15/A16 summaries retained their original rule and labels.

\subsection*{Sensor faults and temporal scoring rules}

Faults were applied to physical readings before normalisation. For channel $j$, the four persistent faults replaced $x_j$ by
\begin{equation}
x'_j=
\begin{cases}
0,&\text{dead},\\
x_j/2,&\text{half gain},\\
-x_j,&\text{polarity flip},\\
\mu_j,&\text{stuck at training mean}.
\end{cases}
\end{equation}
All other readings were unchanged. Plasma and coil currents were trusted inputs. For stuck faults, $\mu_j$ was a fixed training mean, not the last pre-fault sample. Missing-channel evidence\cite{joung2019kstar} motivated the audit, but the selected gain and polarity severities were assumptions, without verified incident-frequency estimates.

Amendment 9 separately bounded biases by $|\delta_j|\leq\epsilon R_j$, where $R_j$ was the training flat-top 95th-minus-5th-percentile range, $\epsilon\in\{0.02,0.05,0.10\}$ and at most $k\in\{1,2,3\}$ magnetic channels changed. Amendment 10 added signed biases of 25\% and 50\% of $R_j$. These were assumed audit bounds, not instrument specifications.

Persistent faults began at the middle flat-top slice and continued to the end. For post-onset flat-top indices $\mathcal T_s$, the scan recorded
\begin{equation}
f_{\mathrm{wrong}}=\frac{\sum_{t\in\mathcal T_s}W_t}{|\mathcal T_s|},
\qquad
f_{\mathrm{silent}}=\frac{\sum_{t\in\mathcal T_s}
W_t\,\mathbf{1}\{D(z'_t)\leq\tau\}}{|\mathcal T_s|}.
\end{equation}
A sustained failure had $f_{\mathrm{wrong}}\geq0.5$; a sustained silent failure had $f_{\mathrm{silent}}\geq0.5$. This was an occupancy criterion permitting intervening correct slices, without a minimum continuous duration in seconds.

\subsection*{Subspace detector and false-alarm calibration}

The common detector measured the Euclidean residual to the same empirical sensor subspace, the square root of the squared-prediction-error statistic used to identify faulty sensors in process monitoring\cite{jackson1979residuals,dunia1996faulty,qin2003statistical},
\begin{equation}
D(z')=\|(I-P)z'\|_2,\qquad \tau=3.585.
\end{equation}
Training and validation data fixed the preparation choices. The threshold was the 99th percentile of clean validation flat-top residuals, corresponding to a nominal 1\% \emph{slice-level} false-alarm rate. A slice was flagged when $D>\tau$; \emph{silent} meant unflagged by this detector at that threshold unless stated otherwise. Mean flagged fractions first averaged post-onset slices within each discharge--channel trajectory, then averaged the 6,460 trajectories equally; they were not proportions of trajectories with any alarm.

The calibration did not establish a 1\% probability of any alarm over a discharge, because residuals were correlated over time. Discharge-level calibration and detection-latency analysis remained future work. A sub-threshold residual also did not prove that a corrupted vector represented a physically realisable plasma state. The detector tested consistency with a fitted low-dimensional representation.

Amendment 24 added a detector panel. Three further input-only detectors were fitted on training flat-top slices in
standardised input space and each thresholded at the 99th percentile of clean validation flat-top slices: Hotelling
$T^2$ of the rank-12 subspace scores; the Mahalanobis distance on all 88 inputs with a Ledoit--Wolf shrinkage
covariance; and leave-one-out analytical redundancy, in which each of the 76 magnetic channels was predicted by ridge
regression from the other 87 inputs and the statistic was the largest absolute residual over channels divided by that
channel's training residual standard deviation. Clean-test slice false-alarm rates were 0.06\% (SPE), 1.6\% ($T^2$),
0.0\% (Mahalanobis) and 0.10\% (leave-one-out). The rule ``flagged by any of the four'' was not tuned; its slice-level
false-alarm rate was 2.0\% on clean validation and 1.6\% on clean test slices. A recalibrated rule, with a common
per-detector validation quantile (0.9951) chosen to give 1.0\% on validation, alarmed on 0.48\% of clean test slices. The
Ledoit--Wolf shrinkage was about $10^{-4}$, leaving the covariance near-singular and the Mahalanobis threshold very
large, so that detector was effectively insensitive to half-gain and stuck-at-mean faults. The panel was applied to the seed-0 networks, their fault-aware
twins and the projected ridge on the persistent scan of all four fault types; a probe--discharge pair was a silent sustained
failure under a detector if wrong and unflagged by it in at least half of the post-onset slices. Mean flagged fractions
of post-onset half-gain samples were 0.000 (SPE), 0.033 ($T^2$), 0.000 (Mahalanobis), 0.920 (leave-one-out) and 0.924
(any).

\subsection*{Query-only scans and statistical comparisons}

The persistent audit exhaustively enumerated 76 channels for each held-out discharge and estimator: four fault types for the seed-0 networks and the reference, and half gain and dead channels for seeds 1--9. Thus each fault type supplied 6,460 discharge--channel records per trained estimator, with whole post-onset trajectories. This endpoint measured the existence of a vulnerable channel, not an operational fault probability. The earlier snapshot searches used one seeded flat-top anchor per discharge (seed 20261017), with model-specific eligibility $E_0<1.5$ cm.

Snapshot searches maximised predicted decision displacement, $|\widehat Z(x')-\widehat Z(x)|$, without querying EFIT during optimisation. Random search, refined coordinate greedy search and differential evolution (DE) were compared at a 512-query budget\cite{roy2026targeted}; the registered DE population setting was 16. DE varied candidate channel choices and permitted values using population mutation, crossover and selection \cite{storn1997de}. The revised budgets and bounds superseded those of a previous study \cite{roy2026onepixel}. Candidate support and physical-unit bounds defined admissibility; range membership alone was not treated as proof of physical plausibility. Found faults were transferred to every estimator. Exhaustive single-channel enumeration required no optimisation or gradients.

Discharge-level rates counted discharges with at least one sustained silent channel. Conditional rates excluded discharges already sustained-wrong on clean inputs; unconditional rates retained all 85. For seed 0, strict-rule conditional denominators were 81, 83 and 82 for original MLP, CNN and DeepONet, 79, 79 and 83 for their fault-aware counterparts, and 81 for the projected ridge. Consequently, model-specific conditional percentages did not describe identical cohorts.

Wilson 95\% score intervals were reported for binomial discharge or test-case counts \cite{wilson1927}. They did not make probes or time slices within a discharge independent, quantify training variability, or provide paired uncertainty between models. A15 recorded discharge-bootstrap intervals for its original pair-level endpoint \cite{efron1993bootstrap}.
A discharge was excluded from a model's conditional denominator when that model was already wrong ($E_0\geq3$ cm) in at least half of the post-onset flat-top slices without any fault, the same window and criterion used for faulted outcomes. Amendment 20 added a discharge-level bootstrap \cite{efron1993bootstrap}: 2,000 resamples of whole held-out discharges (seed 20261017), keeping each discharge's complete set of probes, fault types and time slices, gave percentile 95\% intervals for every conditional rate. Paired differences (original minus fault-aware, and network minus projected ridge) were computed on the common cohort of discharges that were clean-eligible for all compared estimators (73, 75 and 77 discharges for seeds 0, 1 and 2). Rates quoted in the main text carry these bootstrap intervals; Wilson intervals are retained only where a figure draws them.

The illustrated shot 11926/OBV18 pair followed A15's selection rule: maximise the MLP-or-CNN wrong fraction subject to projected-ridge and DeepONet fractions no greater than 0.1, breaking ties by post-onset duration. It was an illustrative extreme, not a random example. Selection used the A15 two-part criterion, under which DeepONet was wrong in 1/23 post-onset slices; under the 3~cm rule used in the figures it is wrong in 3/23, and the MLP in 21/23 instead of 18/23. Under the 3~cm rule the CNN is wrong in 21/23 slices, as the scan recorded. An earlier export gave 20/23 because at one slice (0.212~s) two grid nodes of the reconstructed flux differ by less than $10^{-5}$ in relative terms, so floating-point rounding decided which node the axis extractor chose; CPU inference in single and double precision, with either batch, gives 21/23, and the figures use the deterministic series.

\subsection*{Decision sensitivity and detector residuals}

Amendment 16 evaluated each channel at the middle flat-top slice of all 85 discharges. The exact response and first-order approximation were
\begin{equation}
\begin{aligned}
dZ_j&=\widehat Z(x-\tfrac12x_je_j)-\widehat Z(x),
\qquad dZ_j^{\mathrm{lin}}=-\tfrac12x_jg_j,\\
g_j&\simeq
\frac{\widehat Z(x+h_je_j)-\widehat Z(x-h_je_j)}{2h_j},
\qquad h_j=0.01R_j.
\end{aligned}
\end{equation}
Here $e_j$ selected one channel. Both calculations used model queries. The derivative included the flux-to-axis extractor; extractor jumps could therefore contribute to apparent nonlinearity even for a linear field reconstructor.

With training scale $\sigma_j$, the norm of the residual vector added by half gain was
\begin{equation}
r_j=\frac{|x_j|}{2\sigma_j}\|(I-P)e_j\|_2.
\end{equation}
Equivalently, in units where $x_j$ denoted the physical reading divided by $\sigma_j$, this was $r_j=\tfrac12|x_j|\|(I-P)e_j\|_2$. Halving a centred z-score was not equivalent to halving the physical reading. Alarm decisions used the total faulted residual $D(z')=\lVert(I-P)z'\rVert_2$, including the clean residual and its direction, and the visibility plots show $D(z')/\tau$ (maximum 0.658 over the 6,460 seed-0 probe--discharge pairs; 27 pairs exceeded 0.6). The plotted displacement $|\Delta Z_j|$ is measured from the clean prediction, not from EFIT.

For each discharge, $a_j=|dZ_j|$ defined
\begin{equation}
d_{\mathrm{eff}}=\frac{(\sum_{j=1}^{76}a_j)^2}{\sum_{j=1}^{76}a_j^2},
\qquad
\kappa=\operatorname{median}_{j:\,|dZ_j|>0.005~\mathrm{m}}
\frac{|dZ_j-dZ_j^{\mathrm{lin}}|}{|dZ_j|}.
\end{equation}
Effective dimensions were summarised by the median across discharges; probe maps used mean absolute responses. This adapted a previously used Jacobian concentration measure to a finite decision response, rather than reusing field-Jacobian norms \cite{roy2026onepixel}.

Pooled areas under the receiver operating characteristic curve (AUCs) used $|dZ_j|$ or $|dZ_j^{\mathrm{lin}}|$ to score the sustained-failure labels from A15. A17 repeated the calculation after projection; A18c used fault-aware networks and A18 labels. These were associations on the same held-out discharges, not a separate prospective validation cohort. Positive counts differed by model; the fault-aware analyses contained only 7--14 positive pairs, limiting precision.

\subsection*{Prospective input-response screen}

Amendments 23 and 26 tested a prospective extension over new trained instances. For each network, the screen score
was $S=(85\times76)^{-1}\sum_{s,j}\mathbf{1}\{|dZ_{sj}|\geq3~\mathrm{cm}\}$, using the exact physical-unit half-gain
response at the middle flat-top slice. No EFIT label entered this score. The screening arrays for all six networks of
each seed were written before that seed's persistent-fault audit; embedded timestamps and the exact evaluation logs
verified ordering. Seeds 3--4 supplied 12 networks and seeds 5--9 supplied 30, including original and fault-aware fits.
Both stages reused the same 85 held-out discharges. Spearman correlations compared $S$ with each network's conditional
silent-sustained half-gain rate, both across all networks and among originals only. The six-original seed-3--4 test
used an exact two-sided permutation test over all $6!$ orderings. Pair-level AUC used $|dZ_{sj}|$ against the persistent
silent-failure label, first within each model and then summarised by the median across original models. Because the
registration did not explicitly repeat the eligibility filter for pair AUC, results are reported both on
clean-eligible discharges and on all discharges. No independent-pair significance test was used. Two baselines that need no fault audit were
scored against the same outcome: clean flat-top field error, and the 95th percentile of the clean axis error, which
requires EFIT labels. Over the 21 prospective originals (seeds 3--9), $\rho$ was 0.72 for the screen (two-sided
permutation $p=0.0004$), $-0.47$ for clean field error ($p=0.035$) and 0.53 for the clean axis-error percentile
($p=0.014$). Within each architecture (seeds 3--9, $n=7$) $\rho$ for the screen was 0.04 (MLP), 0.27 (CNN) and 0.18
(DeepONet), all with $p>0.5$. The six-original first-stage correlation was 0.83 (exact two-sided $p=0.0583$).

\subsection*{Seismic faults, trace quality control and inversion}

Released InversionNet L1/L2 checkpoints supplied the principal comparison \cite{wu2020inversionnet}. VelocityGAN checkpoints were included in A12, with their own eligibility counts \cite{velocitygan}. The decision quantity $Q$ was mean velocity in zero-based rows 50--69 and columns 25--44. Clean eligibility required $|Q_0-Q_{\mathrm{true}}|<75$~m\,s$^{-1}$. A fault was wrong when
\begin{equation}
|Q_f-Q_{\mathrm{true}}|\geq100~\mathrm{m\,s^{-1}},
\qquad
|Q_f-Q_{\mathrm{true}}|\geq
|Q_0-Q_{\mathrm{true}}|+50~\mathrm{m\,s^{-1}}.
\end{equation}
Dead, half-gain and polarity faults affected the selected receiver in all five source gathers. The velocity reference was unchanged. A12 searched $k=1,2,3$ receivers with the 512-query methods; A17 enumerated all 70 single-receiver flips. The main text and figures quote the A17 enumeration (QC-L2 wrong in 17 of 59 cases); the A12 search-based protocol gave 15 of 59 for the same comparison, because it evaluated the faults found by its searches rather than every receiver.

Trace quality control replaced a trace by its neighbouring median if its root-mean-square (RMS) amplitude differed from the median of its $\pm3$ neighbours by more than three robust standard deviations, or its correlation with the neighbour-median trace was negative. Clean gating was repeated after QC, leaving 62 L1 and 59 L2 anchors.
The robust scale was 1.4826 times the median absolute RMS deviation across the 70 receivers of the same source gather. Edge receivers used replicate padding, so their neighbour set repeated the nearest edge trace. Correlations used a $10^{-12}$ regulariser in the denominator, so an all-zero (dead) trace had zero correlation and was judged by its RMS deviation alone.

Classical full-waveform inversion used Deepwave on the first 16 sorted eligible L2 anchors, with each fault type's largest-displacement single-receiver candidate \cite{richardson2023deepwave}. Settings were a fourth-order scalar propagator, absorbing-boundary width 40, a 15~Hz Ricker wavelet peaking at $1.5/f$, five evenly spaced surface sources and surface receivers. A global lag of $-28$ samples and per-anchor amplitude/sign calibration compensated for forward-model mismatch; calibration was fitted once on clean data at the initial model and then frozen. Adam used a 20~m\,s$^{-1}$ learning rate for 300 iterations, with velocities clamped to 1,500--4,500~m\,s$^{-1}$.

A13 incorrectly initialised faulted inversions with clean network predictions and used an unnormalised loss whose L2 updates were negligible. Those outputs were retained but excluded from attribution. A14 instead compared initialisation from each dataset's own network prediction with a common neutral start, the mean velocity map of training files 1--2. Losses were $\sum r^2/\sum y_{\mathrm{obs}}^2$ or $\sum|r|/\sum|y_{\mathrm{obs}}|$. Both absolute-plus-increment and differential decision changes were recorded. Deepwave reproduced the released records only to approximately 12\% relative $L_2$ error; neutral-start clean target errors were 364--380~m\,s$^{-1}$. Stability of that inaccurate comparator was insufficient to establish accurate recovery or unique attribution to the neural model.

Amendment 29 made seismic imaging a trained case; it was registered on 18 October 2026, before any training.
InversionNet was retrained with the published OpenFWI recipe (AdamW, learning rate and weight decay $10^{-4}$, batch
256, 120 epochs) on the 96 FlatFault-A training files (48,000 samples), with each loss (L1, L2) and seeds 0--2. A
streaming loader shuffled within eight-file chunks and dropped each chunk's partial batch, so 46,080 samples were used
per epoch. Checkpoints were selected on 3,000 validation samples, and 3,000 further samples, never used for selection,
formed the test split. Each network had a fault-aware twin: with probability 0.5 per training sample, one to three
receivers (the same in all five source gathers) were set dead, scaled by a gain drawn from $\mathcal U(0.6,0.9)$ or
$\mathcal U(1.1,1.4)$, or replaced by the training-mean trace; polarity reversal, the test fault, was held out. Every
fit passed the registered early gate (selection $L_1$ below 0.1303 by epoch 10; observed 0.039--0.059) and completed
120 epochs. The audit used 150 seeded test anchors (seed 20261018), clean-eligible as above (132--144 per network),
with every single-receiver polarity reversal, dead receiver and half gain. A fault was wrong under the two-part rule
above, and a wrong case was unflagged when trace QC did not flag the faulted receiver. The strict rule
($|Q_f-Q_{\mathrm{true}}|\geq100$~m\,s$^{-1}$ alone) changed unflagged-wrong shares by at most 2.3 points, and a
secondary geological decision (depth of the first velocity interface in column 35, wrong if off by at least two cells)
gave unflagged-wrong shares of at most 1.5\%. Matched recovery on the identical faulty records used (a) the fault-aware
twin, (b) trace QC followed by the same network and (c) a principal-component ridge map from traces to velocity (rank
400, ridge parameter $0.01n$, both chosen on the selection split), which was clean-eligible on only 18 of 150 anchors
and was therefore not a competent reference. The label-free screen was the share of selection-split (record, receiver)
reversals that moved $Q$ by at least 100~m\,s$^{-1}$, computed without velocity labels before each test audit.
Intervals used 2,000 whole-anchor bootstrap resamples (seed 20261020). The registered predictions of a seed spread of
at least 15 points at clean errors within 10\% (A29-P34), of fault-aware reductions whose paired intervals exclude zero
in at least four of six pairs (A29-P35) and of a screen correlation of at least 0.6 (A29-P37) were not supported;
matched recovery of at least half of the failing pairs (A29-P36) was supported. Deviations from the registration, none
of which changed a scoring rule: training ran as checkpointed one-hour chains on interactive A100 partitions rather
than the registered regular partitions; one chain was stopped and resumed with the identical-batch loader; the last two
epochs of one fault-aware fit were completed from its checkpoint on one A40 GPU; and the audit ran once, after all 12
fits. The fits and the audit used 35.9 GPU-hours of a registered 50-hour cap.

\subsection*{Thermal sensor faults and physical-input controls}

TFRD compared an FNO with the exact linear reconstruction on the released proper orthogonal decomposition (POD) representation \cite{li2021fno}. With mean field $\bar u$, ten-mode basis $\Phi$, sensor sampling matrix $H$ and readings $y$, the latter was
\begin{equation}
\widehat u(y)=\bar u+\Phi(H\Phi)^+(y-H\bar u),
\end{equation}
where $+$ denoted the pseudoinverse. Exactness referred to this affine representation. A corrupted reading was not presumed to identify a unique physical field.

The exploratory O2 experiment ranked ten component regions by their reconstructed temperature maxima. Sixteen predetermined test anchors were checked; seven qualified because the reference and both clean reconstructions shared a winner with at least a 1~K lead. The alternate region followed a frozen validation order and lay at least 0.02~m away. Success required that region to exceed every other predicted region by 0.5~K. Edits affected one or three sensors by at most 5~K, intersected with each sensor's training range. DE, greedy, refined greedy, random and adaptive sparse searches each used 1,024 counted queries, with seeds 0--2; the physical field stayed fixed.

O2 imposed no outside-field constraint. The separate O3 suppression experiment imposed a 1~K outside-change bound. Independent replay checked 660 saved candidates: linear/reference checks and decisions agreed, but FNO numerical differences exceeded the fixed 0.002~K tolerance, and 16 O3 candidates exceeded the 1.0001~K verification limit. The proposed smaller-fault pilot consequently remained unrun. Shared failures of the linear map and FNO did not establish failure of every possible estimator.

Amendment 30 made the plate a trained case; the runs were performed by one of the authors (K.K.) on an NVIDIA RTX PRO
4000 Blackwell graphics processing unit (GPU; 4.50 of a registered 10 GPU-hours) and verified independently. Six FNOs were trained with the
released recipe on configuration a (training, validation and test indices 0--7999, 8000--8999 and 9000--9999): three
original seeds (0, 1, 2) and three fault-aware seeds. Fault-aware augmentation corrupted, with probability 0.5, one to
three of the 16 sensors of each training sample. The fault type was drawn uniformly from a gain $\mathcal U(0.6,0.9)$ or
$\mathcal U(1.1,1.4)$ applied to $T-298$~K, a dead sensor reading the 298~K ambient, or a sensor stuck at its training
mean; the target field was unchanged. The audit covered all 1,000 test samples, 16 sensors and five fault types, one
sensor at a time with the physical field unchanged: additive bias of $+5$ and $-5$~K (held out from training), dead,
stuck and half gain. The decision was the hottest of the ten component regions (frozen masks). The detector was the
residual of the 16 readings from a rank-4 principal subspace of training readings (99.9\% of variance), thresholded at
1\% false alarms on validation samples. The silent-wrong rate was the share of clean-correct test samples with at least
one sensor whose fault gave a wrong, unflagged decision, with bootstrap intervals; matched recovery counted failing
pairs on which the linear map or the fault-aware twin was correct. Clean validation relative $L_2$ errors were 0.00300,
0.00337 and 0.00280 for the original seeds (released 0.00302) and 0.00948, 0.00931 and 0.01018 for the fault-aware
seeds. The registered prediction of a seed spread of at least 10 points (A30-P34) was not supported. Lower fault-aware
rates for the held-out bias (A30-P35) held as point estimates only, with overlapping intervals, and at least one
fault-aware seed still failed on the Fig.~4c case (A30-P36), a failure shared by the tested estimators; whether it
reflects an information limit was not tested. The checkpoints (release \texttt{tfrd-fault-fits-a}, SHA-256 verified) and the code (commit \texttt{f8a73d1}) are available on request.

IC-ThermBench instead changed physical power and therefore changed the target. The common protocol selected 128 anchors with seed 20261015 and tested eight released checkpoints. The protocol prescribed relative power edits of $\pm1$, $\pm5$ and $\pm10$\%; the displayed control used a 10\% increase. Because S4 powers were fixed within each layout, these changes were fixed-layout extrapolation. The reference field was the released label plus $H_{\mathrm{HotSpot}}(b')-H_{\mathrm{HotSpot}}(b)$. Input and label spatial ordering was aligned before comparison. Cooling controls included lowering $h$ by one training standard deviation in its protocol input scale and recomputing $R_{\mathrm{conv}}=1/(h\,s_{\mathrm{sink}}^2)$. Peak-change ratios compared predicted and reference changes; analyses restricted to reference rises above 2~K were labelled separately. These differences did not remove uncertainty in reconstructed reference geometry. Common-protocol field errors used training-field variability as their scale and were not pooled with MAST errors, which were normalised by the mean norm of the deviation of the EFIT flux from the training-mean map.

\subsection*{Replication on later MAST discharges}

Amendment 39 was frozen before any new data were downloaded. The TokaMark v1 list holds 11,573 discharges; list indices
1,000--1,399 (shots 13224--13775), never previously extracted, were read with the original extraction code, changing only
the output path, after checking that the listed discharges reproduced a frozen hash. The cache rules were frozen: the same 88
input columns in the original order, the original reference grid, and removal of slices with any non-finite input or
flux value. The input and flux standardisation, the rank-12 subspace, the ridge reference, the subspace-residual
threshold (3.585), the leave-one-out regressions and threshold (99th validation percentile), the combined
residual-or-leave-one-out threshold (a common validation quantile giving 0.99\% validation false alarms), the flat-top,
onset and strict 3~cm rules and all 61 estimators came from the original training split and were not refitted. Every
later discharge was a test discharge. Faults (half gain, dead, polarity flip, stuck at the training mean) were applied
to each of the 76 magnetic channels from onset, as in the seed audits, and rates were conditional on each estimator's
clean-eligible later discharges, with 2,000 whole-discharge bootstrap resamples. The selection rules were computed from
the 85-discharge data before any later data existed: rule C chose the lowest clean field error, and rule Q the lowest
85-discharge half-gain rate among networks within one point of the best clean error. Over all 60 networks both chose the
same network, so the registered comparison was among the 30 originals (C: MLP seed 8; Q: CNN seed 4). Paired comparisons
used discharges eligible for both members.

The registered gates required at least 200 discharges with four or more flat-top slices that were clean-eligible for the
reference, and a reference median clean axis error no more than 1.5 times its original value. The second gate passed
(ratio 1.09); the first failed (185), because probe \texttt{AMB\_CCBV22} is absent from all discharges after 13569.
Amendment 39a, an outcome-informed amendment registered after this result and before any fault outcome was examined, extracted the next block of 100
discharges as a check; the probe was absent there too, so its fallback applied and the audit ran on all 245 usable
discharges with the count gate relaxed. Outputs computed before the gate result, and outputs from one job that ran early
after an upload overwrote the job guard, were set aside unread and never scored; every reported number comes from a
complete rerun. Amendment 39c analysed the 153 discharges lacking the probe as exploratory only, because the available
metadata do not show whether EFIT on those discharges used it. The audit used 2.7 A40 GPU-hours, including 0.65~h of
unscored runs, and about 11.5 billed CPU core-hours for extraction.

\subsection*{Earthquake location}

AQ2009 (Istituto Nazionale di Geofisica e Vulcanologia, INGV; CC BY 4.0) provides three-component ground-velocity records of aftershocks of the 2009 L'Aquila
earthquake\cite{bagagli2023aq2009}. We used nine days (SeisBench chunks 100--108\cite{woollam2022seisbench}), 51--53
stations, events with a double-difference relocation\cite{waldhauser2000dd} and at least eight manual P picks, split
chronologically by day into 6,080 training, 843 validation and 1,781 test events. The decision was the epicentre;
a location was wrong at an epicentral distance of at least 1.5~km from the catalogue relocation, and an unlocated event
counted as wrong. The learned locator followed TEAM-LM\cite{munchmeyer2021teamlm}: a set encoder over stations taking
peak-normalised three-component waveforms at 50~Hz, the log peak amplitude of each component and the station position,
trained with a Huber loss on east, north and depth offsets and magnitude. The classical locator used PhaseNet
picks\cite{zhu2019phasenet} (released weights trained on INSTANCE data, through SeisBench), empirical travel-time curves
with station corrections fitted on the training events, a grid search, and a fixed outlier-pick rule (picks with
residuals above $\max(0.3~\mathrm{s}, 4\times$ the robust spread) removed, at most two passes).

Amendment 37 set the tolerance from the classical locator's validation error and required both locators to place at
least 85\% of test events within it; it failed on competence (78.5\% and 82.8\%). Amendment 40, recorded as
outcome-informed, fixed the tolerance at 1.5~km and left the data, split, test population, decision rule and bar
unchanged. It selected among four learned and four classical configurations on validation data only, without
fault-related augmentation for the original networks, and evaluated the selected pair once on the test events (learned
89.7\%, classical 86.2\%). Amendment 40b, frozen with it, trained seeds 0--9 and fault-aware twins (with probability 0.5
per training event, one station received half gain, a dead channel or polarity reversal). It applied half gain, dead,
polarity flip, stuck and constant offsets of $\pm0.5$ times each trace's clean peak to all three components of each
event's five earliest-picked stations, recomputing the learned features and PhaseNet picks from the faulted readings.
The detector flagged a station whose maximum P or S residual after classical location exceeded the 99th percentile of
clean validation station-events, or whose trace was flat. Two implementation deviations were recorded: the flat-trace
test was corrected to a zero peak-to-peak range in every component, and the frozen residual threshold (21.3~s) was set by
gross outlier picks, so in practice the detector caught only flat channels. Matched recovery counted wrong and
unflagged cases in which the classical locator, or the fault-aware twin, was not wrong on the same faulted readings.
Because PhaseNet normalises each trace, half-gain and offset faults leave the picks unchanged, so recovery and the absence of detector
alarms for those faults were expected by construction, as stated before the run. All learned fits ran on DeltaAI
GH200 GPUs (about 4.9 GPU-hours in total) after a one-epoch platform check against Delta.

\subsection*{Preregistration and exploratory analyses}

Amendments were dated and frozen before their respective runs, rather than before the entire research sequence. A8--A9 were dated 16 October 2026; the A9 correction and A10--A21 were dated 17 October. A22--A23 and A26 were dated 18 October and preceded their respective new-seed audits; A29 (retrained seismic imaging) was dated 18 October, before any of its training. A35--A36 (ocean) were dated
18 October and A37--A40b (earthquake location and the later-discharge replication) 19 October, each before its runs. A9 recorded that reconstruction models were already trained before fault-search registration.

Outcome-informed changes were retained explicitly: the A9 extractor correction followed its pilot; A14 followed the flawed A13 inversions; A15 followed a snapshot witness that did not persist; A18 followed the projection results; and A18b followed the observed clean-error allowance. A18c added sensitivity maps and the existing illustrated discharge after fault-aware training. TFRD O2/O3, refined-greedy comparisons on previously examined anchors, the proposed fault-size pilot and thermal control analyses were exploratory. Mechanistic associations, probe rankings and cross-model comparisons on these same discharges were not treated as independent discovery and confirmation. Registered directional predictions and unmet criteria were retained alongside outcomes. The frozen scoring scripts ranked tied values by their list order; every Spearman coefficient reported here instead uses the standard tie-averaged definition, with two-sided permutation $p$-values that are exact for $n\leq7$ and otherwise based on $10^6$ random permutations. This changed several coefficients by up to 0.06 but none of the registered threshold outcomes: A23-P31 and P32, A26-P31$'$ and P32$'$, A39-P1 and the exploratory A39c rank test all still pass.

\subsection*{Training replication and clean-motion evaluation}

Amendment 19 specified seeds 1 and 2 for all three architectures, both original and fault-aware: 12 additional fits with the same split, optimiser, epochs and augmentation recipe. Evaluation reused all 85 discharges, the same onset and detector, and the strict 3~cm rule for half gain and dead channels. Seed 0 remained part of the comparison.

The registered remedy prediction required a lower conditional half-gain failure rate in every seed for MLP and CNN, with the fault-aware rate at most 25\%. A genuine-motion control was specified to fit ordinary least-squares slopes of clean predicted $Z$ against EFIT $Z$ over all slices of each discharge. The median slope had to be at least 0.8 and within 0.1 of its matching original model. This control was designed to test whether reduced fault response accompanied suppressed response to ordinary motion. Seed spread was specified separately from discharge-sampling uncertainty.
Conditional half-gain rates for seeds 0, 1 and 2 were: MLP 40.7, 71.2 and 69.0\% (fault-aware 17.7, 23.5 and 12.3\%); CNN 50.6, 13.6 and 51.8\% (fault-aware 6.3, 8.5 and 8.6\%); DeepONet 22.0, 18.1 and 57.8\% (8.4, 8.4 and 6.0\%). Dead-channel rates were MLP 87.7, 98.8 and 98.8\% (45.6, 56.8 and 16.0\%), CNN 91.6, 75.3 and 90.4\% (20.3, 15.9 and 24.7\%) and DeepONet 80.5, 59.0 and 41.0\% (8.4, 9.6 and 10.8\%). Clean flat-top field error of the originals ranged 5.99--6.09\% (MLP), 5.71--6.96\% (CNN) and 7.91--9.11\% (DeepONet); fault-aware training changed it by $-1.3$ to $+3.1$ percentage points, and two of nine pairs exceeded the registered 1-point limit (seed-0 CNN, $+3.07$; seed-1 MLP, $+1.54$). The remedy prediction was supported: in every seed the fault-aware MLP and CNN (and DeepONet) rates were lower than their originals and at most 25\%. Paired bootstrap reductions in the half-gain rate excluded zero in eight of nine architecture--seed pairs (the exception, seed-1 CNN, 6.7 [0.0, 13.7] points, started from 13.6\%) and in all nine dead-channel pairs (29.9--87.0 points). The variation of the original networks' rates across seeds at nearly constant clean error was not predicted. The genuine-motion control was not evaluable as specified: whole-discharge slopes were dominated by ramp-phase slices in which the axis extractor is unreliable (median per-discharge EFIT $Z$ range 74~cm), giving slopes from $-0.23$ to 0.77 for the seed-1 and seed-2 networks and 0.29 for the projected ridge. An exploratory variant that excluded slices with $|Z-Z_{\mathrm{EFIT}}|>10$ cm was withdrawn, because filtering on prediction error preferentially removes tracking failures.

Amendment 21 (outcome-informed, frozen before running) replaced it. (a) Flat-top motion control: for every network and the reference, on clean inputs and flat-top slices only ($|I_p|\geq0.5\max|I_p|$), with no filtering on prediction error, ordinary least squares of predicted $Z$ on EFIT $Z$ was fitted for each of the 65 held-out discharges whose flat-top EFIT $Z$ range was at least 2~cm. Median slope and median Pearson correlation were reported, with the P26 criterion applied unchanged. Median slopes were 0.33--1.17 and median correlations 0.27--0.76 across the 18 networks (projected ridge 0.64 and 0.49). Fault-aware training raised the correlation in four of nine pairs and lowered it in five. The criterion was met by one pair (seed-1 DeepONet), so preserved tracking of fine flat-top motion was not established. (b) Matched recovery: among probe--discharge pairs on which an original network had a silent sustained half-gain failure (33--193 pairs per network), the shares on which the projected ridge, the matching fault-aware network, or either was not sustained-wrong were 53--93\%, 67--97\% and 70--98\%; for dead channels 41--75\%, 66--95\% and 72--95\%. (c) Common cohort: on the 70 discharges clean-eligible for all 19 initial estimators, half-gain rates for seeds 0, 1 and 2 were MLP 37.1, 67.1 and 64.3\%, CNN 50.0, 10.0 and 50.0\%, DeepONet 17.1, 10.0 and 52.9\% (fault-aware 12.9, 20.0 and 5.7\%; 4.3, 1.4 and 5.7\%; 4.3, 2.9 and 1.4\%), and projected ridge 12.9\%.

Amendments 22 and 26 added seeds 3--4 and 5--9, respectively, with the same 300-epoch recipe, validation checkpoint
selection, fault augmentation and split. All 42 additional fits and their half-gain/dead-channel audits completed.
The new prediction required a lower conditional half-gain rate in every architecture--seed pair and a fault-aware
rate at most 25\%; all six first-extension pairs and all 15 second-extension pairs met both criteria. Additional
paired comparisons restricted each original--fault-aware pair to discharges clean-eligible for both, rather than to a
cohort shared by every estimator. Descriptive percentile intervals for FA-minus-original differences used 2,000
paired whole-discharge bootstrap resamples with seed 20261018, without multiplicity correction. Over all 30 pairs the clean-field-error cost ranged
from $-1.9$ to $+3.07$ points, and six pairs exceeded the 1-point allowance (seed-0 CNN $+3.07$, seed-1 MLP $+1.54$,
seed-3 CNN $+1.87$, seed-5 DeepONet $+1.12$, seed-6 CNN $+1.91$, seed-6 DeepONet $+1.21$). Across seeds 0--9 the original
clean-error spreads are 2.57, 1.73 and 2.10 points for MLP, CNN and DeepONet (1.85, 1.39 and 1.72 over seeds 0--4). All
three failure-rate spreads exceed 20 points, but the registered 1.5-point clean-spread bound fails for every
architecture over ten seeds (A26-P41), and for two of three over five seeds (A22-P30), so neither joint prediction is
met.

Amendment 27 repeated the seed-0 persistent scan with gains 0 (dead), 0.1, 0.3, 0.5, 0.7, 0.9, 1.1 and 1.5 and
thresholds of 1--5~cm, with the SPE detector. Amendment 28 tested physical response on clean inputs, using every pair of
flat-top slices within a held-out discharge whose EFIT axis heights differ by at least 2~cm (22,075 pairs on 65 discharges), for
the projected ridge and all 60 networks. It reported the pooled least-squares slope of the predicted on the EFIT
difference (frozen statistic) and discharge-balanced summaries, each with a 2,000-resample whole-discharge interval. No
fault-aware network met the registered criterion (pooled slope at least 0.8 and within 0.1 of its original); neither
did the projected ridge (0.72) nor 27 of 30 originals (0.03--0.94), so the control did not discriminate. These
completed controls do not supersede the initial-cohort clean-cost failures or the failed motion criteria.

\subsection*{Computational resources}

Training and GPU audits used Delta resources of the National Center for Supercomputing Applications, including A40/A100 GPUs. The TFRD runs by K.K. used an RTX PRO 4000 Blackwell; independent replay and the earthquake-location fits used DeltaAI GH200 GPUs. Public benchmark data and released checkpoints supplied the starting material. No new simulation dataset was generated. The retrained networks and the reference calculations for the controls (HotSpot thermal solutions for the IC-ThermBench power changes and Deepwave forward modelling for the inversion comparator) were computed for this study.
Each MAST training run used one A40 or A100 GPU for under one hour, with three models trained concurrently on one device; each persistent-fault scan and sensitivity analysis used one GPU for under one hour. The OpenFWI audits and Deepwave inversions each used one A100 GPU.

Supplementary Information provides the expanded field maps (Supplementary Figs.~S1--S4), the rank and
tolerance sweep (Supplementary Fig.~S5), the qualification protocol (Supplementary Fig.~S6), the seed, detector,
recovery and motion-tracking tables (Supplementary Tables~S3--S13),
the ocean boundary case (Supplementary Note~S12), the replication on later discharges (Supplementary Note~S13),
earthquake location (Supplementary Note~S14), fault size (Supplementary Note~S15), the retrained seismic-imaging
networks (Supplementary Note~S16), masked excursions (Supplementary Note~S17) and the exploratory selection analysis
(Supplementary Note~S18).

\section*{Data availability}
The MAST magnetic measurements and EFIT equilibrium labels used in this study are publicly available from the TokaMark v1 benchmark~\cite{tokamark2026}, which is built on the FAIR-MAST data service~\cite{fairmast2024,fairmast2025}. The data were read anonymously from the S3-compatible object store at \url{https://s3.echo.stfc.ac.uk} (bucket \texttt{mast/tokamark/v1}). The TokaMark data are released under a CC BY 4.0 licence (\url{https://huggingface.co/datasets/UKAEA-IBM-STFC/tokamark-v1}).
The OpenFWI datasets and the released pretrained seismic-inversion models are available from Los Alamos National Laboratory at \url{https://openfwi-lanl.github.io}~\cite{deng2022openfwi}; the datasets are licensed under CC BY-NC-SA 4.0 and the accompanying code under the BSD 3-Clause licence.
The IC-ThermBench data, splits and released model checkpoints are available at \url{https://github.com/Day333/ThermalBench} (archived at \url{https://doi.org/10.5281/zenodo.21992816})~\cite{icthermbench,icthermbench_zenodo}; the original S2--S5 data are licensed under CC BY 4.0 and the code under the MIT licence.
The AQ2009 aftershock dataset is available from INGV (\url{https://doi.org/10.13127/AI/AQUILA2009}) and through
SeisBench~\cite{bagagli2023aq2009,woollam2022seisbench} under a CC BY 4.0 licence.
The TFRD temperature-field reconstruction benchmark is available from \url{https://github.com/shendu-sw/TFR-HSS-Benchmark}~\cite{chen2023tfrd} (MIT licence). The six retrained TFRD FNO checkpoints are available from the corresponding author upon reasonable request.
The derived data supporting the findings of this study (per-discharge fault-audit records, per-probe and per-receiver
sensitivity maps, the time series shown in the figures and the trained model checkpoints) and the source data for the
figures are available from the corresponding author upon reasonable request.

\section*{Code availability}
The code used in this study, covering data extraction from TokaMark, model training (including fault-aware training),
the query-only fault audit, the consistency detector, the sensitivity analysis, the seismic receiver audit with its
classical-inversion comparator and the figure scripts, is available from the corresponding author upon reasonable request.
Seismic forward modelling for the classical inversion comparator used Deepwave (version 0.0.27)~\cite{richardson2023deepwave}.

\bibliographystyle{naturemag}
\bibliography{refs}

\begingroup
\linespread{1}\fontsize{10}{12}\selectfont
\titleformat{\section}{\normalfont\sffamily\bfseries\fontsize{10.7}{12.5}\selectfont}{}{0pt}{}
\titlespacing*{\section}{0pt}{12pt}{5pt}
\Needspace{40mm}
\section*{Acknowledgements}
The authors acknowledge support from the DOE Distinguished Early Career Award (DOE DE-NE009635) and DOE Integrated Research Project (DOE DE-NE0009631). This work used the Delta and DeltaAI systems at the National Center for Supercomputing Applications [awards OAC 2005572 and OAC 2320345] through allocation CIS240093 from the Advanced Cyberinfrastructure Coordination Ecosystem: Services \& Support (ACCESS) program, which is supported by U.S.\ National Science Foundation grants \#2138259, \#2138286, \#2138307, \#2137603 and \#2138296. The MAST data used here were collected by the UK Atomic Energy Authority (UKAEA) and EURATOM and made openly available through FAIR-MAST~\cite{fairmast2024,fairmast2025}; we used them in the TokaMark v1 packaging prepared by IBM Research Europe, UKAEA and the STFC Hartree Centre~\cite{tokamark2026}.
We used the OpenFWI datasets and pretrained models released by Los Alamos National Laboratory~\cite{deng2022openfwi}, the IC-ThermBench benchmark and its released checkpoints (The IC-ThermBench Authors, \url{https://doi.org/10.5281/zenodo.21992816}, data licensed under CC BY 4.0; our changes are described in Methods)~\cite{icthermbench,icthermbench_zenodo}, and the TFRD benchmark~\cite{chen2023tfrd}. We thank their authors for making them openly available.

\section*{Author contributions}
S.R. conceived the audit, performed the analyses and wrote the manuscript. K.K. performed the TFRD and IC-ThermBench experiments. Y.P.L. contributed to manuscript editing and visualisation. S.C. advised on operator learning and sensitivity analysis. S.B.A. supervised the project and revised the manuscript. All authors reviewed the manuscript.

\section*{Competing interests}
The authors declare no competing interests.

\section*{Ethics statement}
This study characterises how learned field reconstructions respond to faulty sensor readings, to inform qualification and more robust design. All faults were injected offline into archived data, using newly trained and released models; no operating facility, control system or physical infrastructure was tested or affected.

\section*{Use of large language models}
Large language models were used to draft parts of the text, including a first draft of the Methods, to edit the manuscript, and to assist with writing and debugging analysis code. The authors designed the study, checked every analysis, number and statement against the underlying records, and revised all text; they take full responsibility for the content. No large language model is an author of this work.

\endgroup
\clearpage


\section*{Supplementary material}

# Supplementary Information

# Clean accuracy does not predict how a virtual sensor responds to one faulty sensor


Samrendra Roy, Kazuma Kobayashi, Yoon Pyo Lee, Souvik Chakraborty and Syed Bahauddin Alam


This Supplementary Information sets out the scope and audit definitions (S1–S2), expanded field visualisations (S3–S6), supporting MAST checks and the qualification protocol (S7–S11), and the results for the additional sensing cases, the later-discharge replication, the masked-excursion analyses and the exploratory selection comparison (S12–S18). The field maps in S3–S6 are drawn from archived numerical arrays; no new training, inference or physical simulation was performed to create them. The examples illustrate mechanisms and do not add independent test cases to the reported populations.

**Contents.**



## S1 Scope, reference fields and display conventions

Four different comparisons must be kept distinct. MAST (the Mega Amp Spherical Tokamak), OpenFWI and the reading-fault example from the TFRD temperature-field reconstruction benchmark keep the reference field fixed. The IC-ThermBench control changes physical power, so its reference field changes. Agreement with an alternative estimator can establish recovery for a particular corrupted input; failure of two estimators cannot establish that every estimator must fail. For MAST, a discharge is one plasma pulse, identified by its shot number, and the reference is the EFIT equilibrium reconstruction.

**Table S1. Reference and intervention in each illustrated case.**

| Case | Reference | Intervention | Scope of comparison |
|---|---|---|---|
| MAST | EFIT poloidal flux, $65 \times 65$ | OBV18 reading at half gain | Same experimental discharge; errors relative to EFIT |
| OpenFWI | Synthetic velocity, $70 \times 70$ | One receiver polarity reversal | Same subsurface and source records |
| TFRD | Temperature, $200 \times 200$ | One reading lowered by 5 K | Same physical field; exact affine-basis comparator |
| IC-ThermBench | Released label plus HotSpot temperature difference, $64 \times 64$ | GPU power 300 to 330 W | Fixed-layout physical extrapolation |

Field colour limits are shared across comparable panels. Signed difference maps use a diverging scale centred on zero. No panel is independently rescaled to make an error appear larger or smaller. Discrete scientific fields are displayed on their original grids. MAST flux is scaled by the range of the EFIT snapshot for display only; this is not the training-variability normalisation used for the main accuracy metric. Seismic axes are grid indices, because these plots do not introduce an unverified physical grid spacing. Thermal and chip axes are millimetres.

The three-dimensional hardware in main Figs. 1 and 4 is schematic. Its materials, heights, glow and equipment sizes are explanatory graphics, not measurements. The numerical maps in this Supplementary Information are the quantitative counterpart.

# S2 Query-only audit and field-to-decision analysis

## Field changes and decision changes

Let $f(x)$ be a reconstructed field and $q(f(x))$ the decision quantity extracted from it. For a reported-input fault $\delta$, write

$$\Delta f = f(x+\delta) - f(x), \qquad \Delta q = q(f(x+\delta)) - q(f(x)). \tag{S1}$$

These are prediction changes. When the physical state is fixed, the reference field does not change; a large $\Delta f$ is not itself proof of a wrong decision. Conversely, a spatial decision may change despite a small global field norm. The faulted decision is therefore evaluated against its reference, separately from the clean-to-faulted displacement used by the query-only search.

A previous study examined field sensitivity through input–output Jacobian column norms and their effective dimension[1]. For a differentiable field map, $\Delta f \simeq J_f(x)\delta$ locally. The present decision analysis uses finite half-gain responses

$$a_j = \left| q\left( f(x - \tfrac{1}{2} x_j e_j) \right) - q(f(x)) \right|, \qquad d_{\mathrm{eff}} = \frac{(\sum_j a_j)^2}{\sum_j a_j^2}. \tag{S2}$$

For a nonzero response vector, $1 \leq d_{\mathrm{eff}} \leq 76$ in the MAST audit. It is 1 if only one channel responds and 76 if all responses have equal magnitude. It is undefined if every response is zero. This quantity describes concentration; it is unchanged when every response is multiplied by a common factor and therefore does not measure response magnitude or supply a safety bound. The present $a_j$ are finite *decision* responses, not the field-Jacobian column norms of that study. The distinction also avoids assuming that the axis extractor is smooth.

## Audit protocol

1. Freeze the training split, input preparation, permitted channels, fault severities, detector and decision rule.
2. Query the clean input. Establish eligibility using the reference only for evaluation.
3. Change one reported channel in physical units, then apply the frozen input standardisation. For half gain, the operation is $x_j \mapsto x_j/2$, not halving the centred z-score.
4. Query every estimator on the identical corrupted vector. Record its field, decision and detector status.
5. Aggregate all post-onset flat-top slices into one probe–discharge outcome; retain the clean denominator and compare alternative estimators on the same failed pairs.

The persistent single-channel audit enumerates all 76 channels and needs no optimiser. Earlier snapshot searches compared differential evolution[2], refined coordinate greedy and random search at matched query budgets. Search objectives use model predictions; reference labels score the returned cases. A search algorithm's name is not evidence that it is necessary or superior.

## Silent and sustained failure criteria

For post-onset flat-top slices $\mathcal{T}_s$, the strict MAST endpoint is

$$\frac{1}{|\mathcal{T}_s|} \sum_{t \in \mathcal{T}_s} \mathbf{1}\{|\widehat{Z}_t - Z_{\mathrm{EFIT},t}| \geq 3\ \mathrm{cm}\} \mathbf{1}\{D(z'_t) \leq 3.585\} \ \geq \ \tfrac{1}{2}. \tag{S3}$$

This occupancy rule allows intervening correct slices. The detector uses the rank-12 training-subspace residual; its nominal 1% false-alarm calibration is per clean validation slice, not per discharge. Silence is relative to this detector, not a claim of universal undetectability or physical admissibility.

Across the 6,460 half-gain trajectories, the subspace-residual detector flags one of 197,828 post-onset channel–time samples: one of 30 samples for shot 13140, channel `b_field_pol_probe_obr_field[4]`. No half-gain trajectory is flagged in at least half of its samples. The onset-only residuals in main Fig. 3e are all subthreshold. For polarity reversal, the mean within-trajectory flagged fraction is 72.5%; this differs from both the fraction of trajectories flagged at least once (5,509/6,460) and the fraction flagged in at least half their samples (4,842/6,460). These repeated measurements are not independent sensor-failure events.

## S3 MAST flux fields and magnetic-axis errors

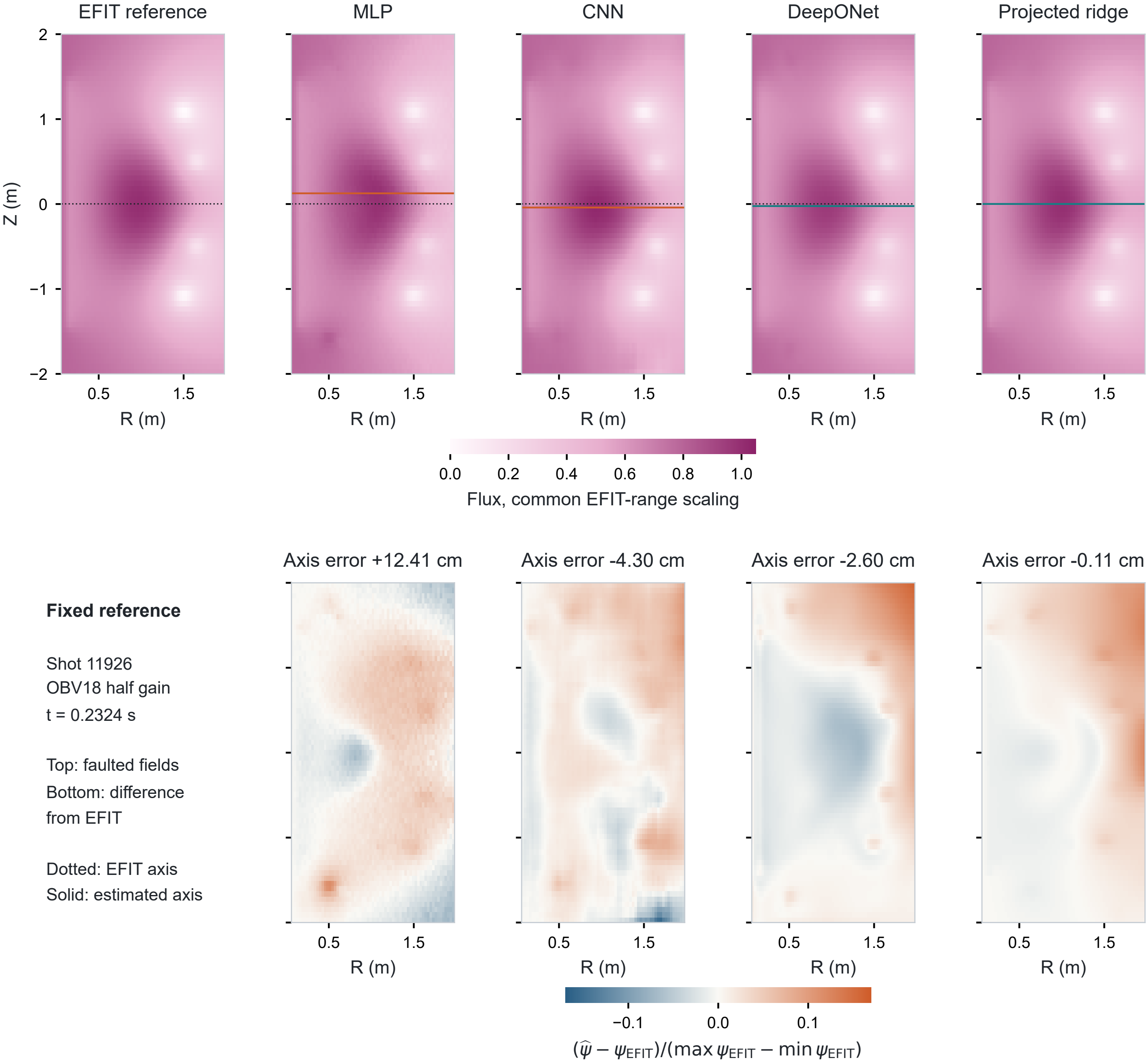



**Figure S1. Full spatial support for the main Fig. 1 snapshot.** Top row: EFIT and four seed-0 reconstructions after OBV18 reports half its value in shot 11926, at 0.2324 s. Every map uses $(\psi - \min \psi_{\mathrm{EFIT}})/(\max \psi_{\mathrm{EFIT}} - \min \psi_{\mathrm{EFIT}})$ with the same EFIT minimum and range. Bottom row: faulted reconstructed flux minus EFIT, divided by that range. These are errors relative to EFIT, not changes from the clean reconstruction. Dotted and solid horizontal lines show EFIT and reconstructed axis heights (solid orange, outside the 3 cm tolerance; solid teal, within it). The reported axis errors use the archived common extractor. The grids are $65 \times 65$ and show the full exported spatial support.

The illustrated case (the witness) was selected by the rule stated in Methods and is an illustrative extreme. It does not estimate the failure frequency. EFIT is a reconstruction using magnetic information[3, 4], not an independent measurement of the plasma. Main Fig. 1 shows temporal persistence; this figure shows the corresponding spatial fields. Clean snapshot fields were not part of this particular archived export, so this display does not substitute a different discharge or a different time to construct a clean-versus-faulted comparison.

# S4 Seismic reconstructions and fault-induced changes

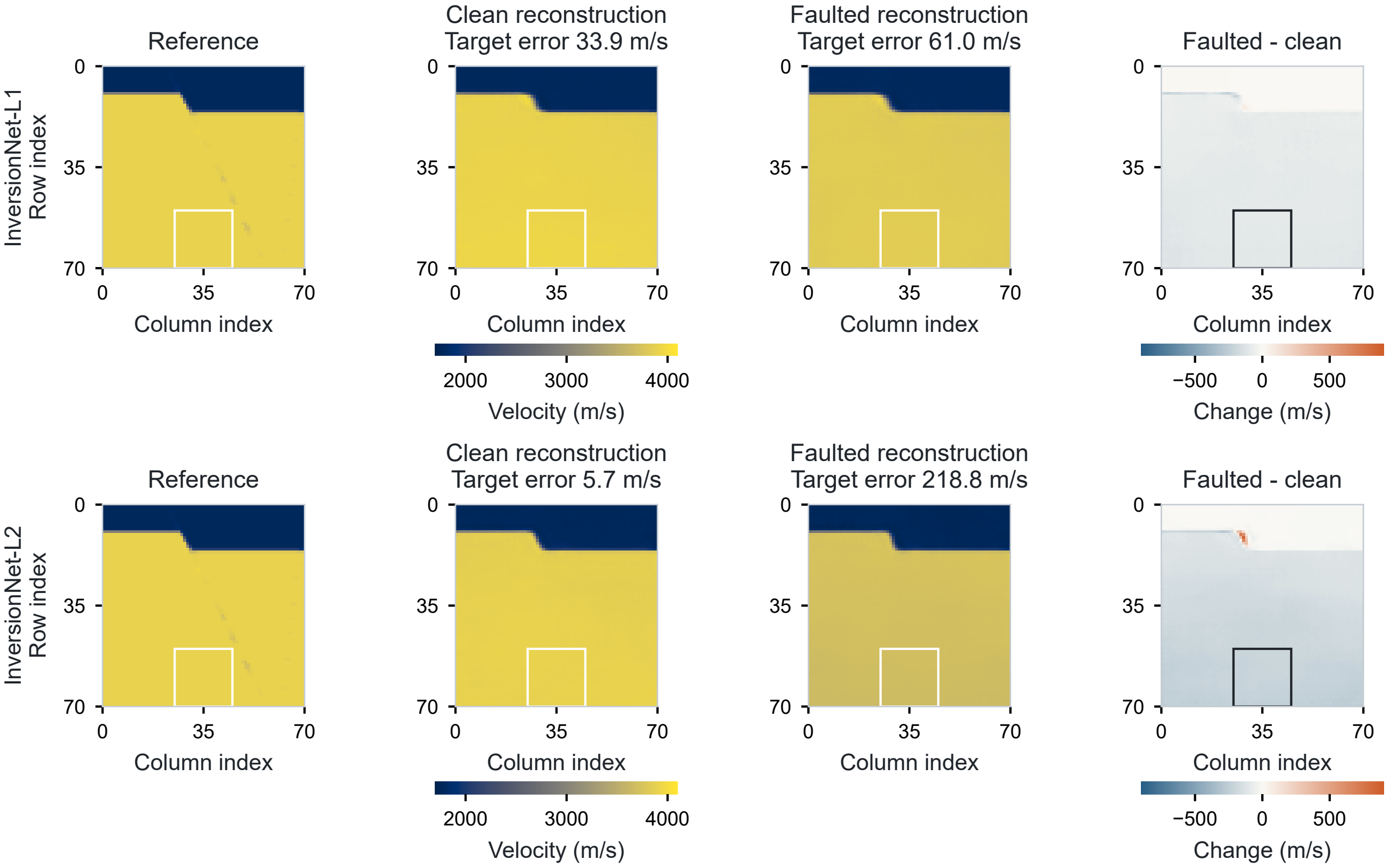


**Figure S2. Paired field visualisations for OpenFWI FlatFault-A anchor 183, the example in main Fig. 4a.** Receiver index 3 (zero-based) has its polarity reversed in all five source gathers. Rows show the released InversionNet-L1 and InversionNet-L2 checkpoints. The fixed reference is repeated for direct comparison. Rectangles mark zero-based rows 50–69 and columns 25–44; titles report the absolute error in that region's mean velocity. All absolute maps share 1,700–4,100 $\mathrm{m\,s^{-1}}$; signed change maps share $\pm 900\ \mathrm{m\,s^{-1}}$. The clean and faulted target means were recomputed from the displayed arrays and checked against the saved summaries. The colour limits include the full saved ranges, including the local L2-model change of approximately $+847\ \mathrm{m\,s^{-1}}$ outside the decision region. No new inversion or model inference was run.

The wrong-target rule requires both an absolute target error of at least $100\ \mathrm{m\,s^{-1}}$ and an increase of at least $50\ \mathrm{m\,s^{-1}}$ over the clean error. This witness illustrates model dependence, while the population counts come from exhaustive receiver enumeration: raw L1 23/62 and L2 48/62; after trace quality control (QC), L1 8/62 and L2 17/59. The earlier search-based QC-L2 result, 15/59, used found candidates rather than every receiver. Those counts must not be interchanged[5, 6].

## Limits of the classical inversion comparison

The Deepwave comparator did not establish an accurate recovery baseline. Its forward records differed from the released records by approximately 12% relative $L_2$, and neutral-start clean target errors were 364–380 $\mathrm{m\,s^{-1}}$. Stability of an inaccurate inversion cannot show that the learned-model error is avoidable. The earlier inversion initialisation and loss-scaling defects are described in Methods; those results are excluded from attribution. Thus this case supports different vulnerability among released models and a partial QC remedy, without asserting that a competent classical inversion was shown to recover every failed case.

# S5 Thermal ranking errors with an unchanged reference field

The physical maximum in A is 374.5640 K, versus 373.2744 K in B. After the reading edit, the exact linear map gives 372.4467 K in A and 373.4771 K in B, so B is wrongly ranked first. The original saved Fourier neural operator (FNO) summaries also reverse the ranking. This is a shared failure of the tested estimators; it does not establish an information-theoretic impossibility. The FNO cross-runtime numerical gate remains unresolved, so this figure uses the verified exact-linear fields and does not relabel a stored three-sensor FNO field as the one-sensor example[7].

Amendment 30 retrained the FNO with three seeds, and with three fault-aware seeds, and audited all 1,000 test samples (Table S15). The plate's subspace detector flags this example edit, so it is a detectable failure shared by every tested estimator

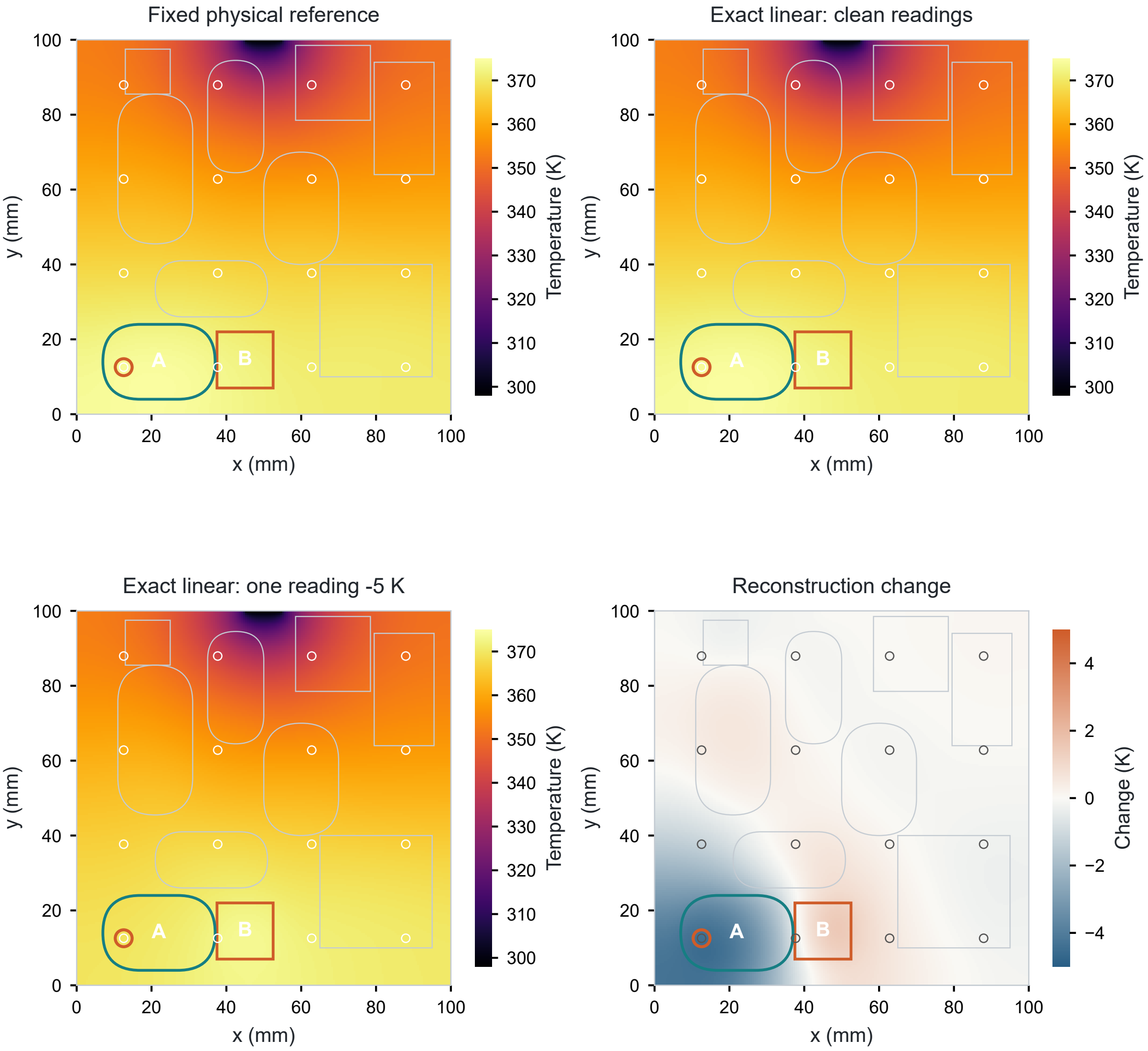


**Figure S3. Expanded thermal field example (main Fig. 4c), anchor 9249, with the exact linear reconstruction from the released affine proper orthogonal decomposition (POD) representation.** Clean reconstruction agrees with the reference to less than $2 \times 10^{-10}$ K in this archived case. One reading changes from 374.0126 to 369.0126 K. Temperature maps share 298–375 K; the signed reconstruction change uses $\pm 5$ K. A (teal outline) denotes component 10 and B (orange outline) component 3. Small circles indicate the 16 reading locations; the orange ring marks the edited sensor. Nominal component outlines aid identification; scoring uses the frozen grid masks. Axes use the corrected array convention, column = $x$ and row = $y$.

but one: all three original FNOs, the released FNO and the linear map rank B first, as do fault-aware seeds 1 and 2; fault-aware seed 0 is right by a 0.02 K lead. Across the test set the original seeds agree to within $\pm 0.001$ and match the linear map, so plate failures follow the sensor layout and the hottest-region margin rather than the trained instance. The per-estimator results are given in Table S15.

## S6 Chip temperature response to physical input changes

### Population response and thermal reference construction

The reference change is computed with HotSpot 6.0[8]; the changed-power reference is the released clean label plus the HotSpot power-response difference. This preserves the baseline label while testing response to power. It does not remove uncertainty in the reconstructed layout. The S4 dataset fixes powers within each layout, so every such power edit is fixed-layout extrapolation rather than an in-distribution calibration fault [9].

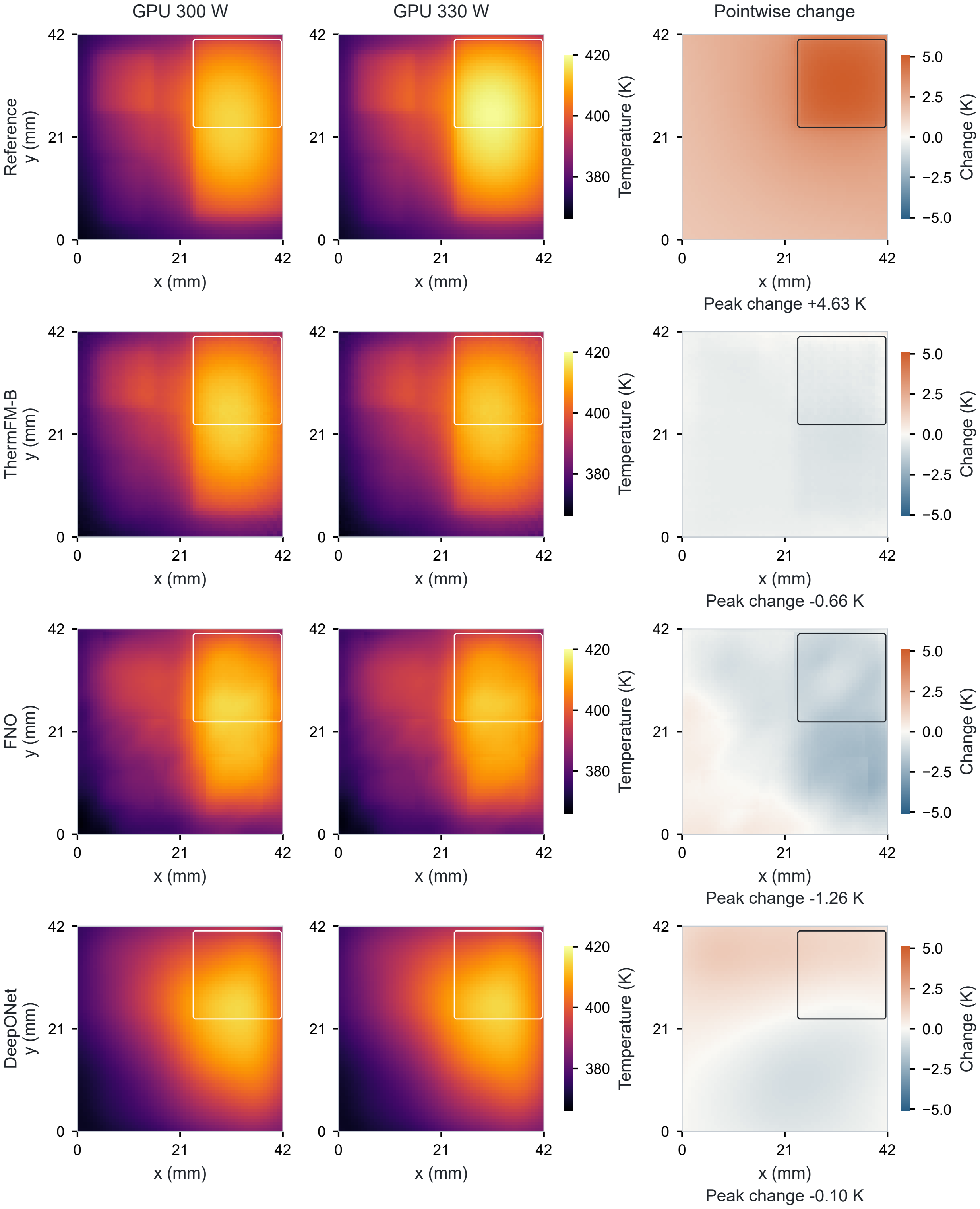


**Figure S4. Full chip-cooling maps for anchor 12040, GPU power 300 to 330 W.** Rows show the reconstructed reference and three released checkpoints; columns show the baseline, changed power and pointwise temperature difference. All absolute fields share 366–420 K and all changes share $\pm 5.1$ K. The GPU footprint is outlined. Peak change is $\max T_{330} - \max T_{300}$, not $\max(T_{330} - T_{300})$; the two need not coincide. Input and label orientation is aligned exactly as in main Fig. 4d.

**Table S2. Clean peak error and response ratios across eight released IC-ThermBench checkpoints.**

| Checkpoint | Clean peak error (K) | Power +10% true rise > 2 K | Cooling $h - 1\sigma$ |
| --- | --- | --- | --- |
| FNO | 1.41 | −0.01 | 1.00 |
| UFNO | 0.71 | −0.14 | 1.01 |
| SAUFNO | 0.60 | −0.11 | 1.00 |
| UNet | 0.77 | +0.12 | 1.01 |
| DeepONet | 5.18 | +0.14 | 1.00 |
| ThermFM-T | 0.51 | +0.02 | 0.99 |
| ThermFM-B | 0.31 | +0.04 | 0.99 |
| ThermFM-L | 0.32 | −0.01 | 0.99 |

Ratio = predicted peak-temperature change / reference peak-temperature change; 1 denotes a matched response. Entries are reported per-model medians. Clean peak errors use the 128 protocol anchors. Power column: 104 interventions with a reference peak rise above 2 K. The cooling column lowers the heat-transfer coefficient $h$ by one training standard deviation $\sigma$; it uses a different intervention and selection, so the two response columns are not paired treatment-effect estimates. Values were checked against the archived table of those runs, not new inference.

The eight-model summary is based on the archived report of the IC-ThermBench runs (K.K.). It is distinct from the independently replotted three-model witness. The near-zero power ratios and near-one cooling ratios concern different directions in the input space. They are not pooled into a single accuracy score, and the 104 power interventions are not 104 independent layouts. When $h$ changes, the reference calculation also changes $R_{\mathrm{conv}} = 1/(h\, s_{\mathrm{sink}}^2)$.

The 0.084 K clean peak error of ThermFM-B in the illustrated anchor is a single-case value. The reported median clean peak error across protocol anchors is 0.31 K. Neither value should be paired with the wrong aggregation level when describing the power-response result.

# S7 Training variability, seed extensions, prospective screen, detector panel and fault severity

**Table S3. Three training seeds: clean field error and conditional silent sustained failure rates.**

| Model | Seed | Clean field error (%) | | Half gain (%) | | Dead (%) | |
| --- | --- | --- | --- | --- | --- | --- | --- |
| | | Original | FA | Original | FA | Original | FA |
| MLP | 0 | 6.08 | 6.56 | 40.7 | 17.7 | 87.7 | 45.6 |
| | 1 | 6.09 | 7.63 | 71.2 | 23.5 | 98.8 | 56.8 |
| | 2 | 5.99 | 5.51 | 69.0 | 12.3 | 98.8 | 16.0 |
| CNN | 0 | 5.71 | 8.78 | 50.6 | 6.3 | 91.6 | 20.3 |
| | 1 | 6.96 | 5.78 | 13.6 | 8.5 | 75.3 | 15.9 |
| | 2 | 6.22 | 7.00 | 51.8 | 8.6 | 90.4 | 24.7 |
| DeepONet | 0 | 8.03 | 6.78 | 22.0 | 8.4 | 80.5 | 8.4 |
| | 1 | 9.11 | 7.82 | 18.1 | 8.4 | 59.0 | 9.6 |
| | 2 | 7.91 | 7.67 | 57.8 | 6.0 | 41.0 | 10.8 |

MLP, multilayer perceptron; CNN, convolutional decoder; FA, fault-aware training. Each failure rate uses its model-specific clean-eligible denominator. Training seeds are replicates of the fit, not additional discharges. The projected-ridge rates are 16.0% (half gain) and 81.5% (dead).

In the initial three-seed cohort, original multilayer-perceptron (MLP) clean field errors span 5.99–6.09%, while their half-gain failure rates span 40.7–71.2%. This finding concerns trained instances, not an invariant ranking of architectures. Fault-aware training reduces the conditional rate in every architecture–seed pair. Clean accuracy is not unchanged in every fit: the seed-0 CNN costs 3.07 percentage points and the seed-1 MLP 1.54, exceeding the registered 1-point allowance.

The conditional and unconditional endpoints answer different questions. The former isolates discharges that were not already sustained-wrong; the latter describes the outcome over the entire held-out set.

Two registered extensions used the same training and evaluation recipe with seeds 3–4 (12 original/fault-aware fits) and seeds 5–9 (30 fits). Their half-gain and dead-channel results are given in Table S5. Every additional fault-aware model has a lower conditional half-gain rate than its matched original and remains below 25%. These replications reuse the 85 held-out

**Table S4. Seed-0 counts and unconditional persistent-fault rates.**

| Estimator | Half gain | | Dead probe | |
|---|---|---|---|---|
| | Conditional $n/N$ | All 85 (%) | Conditional $n/N$ | All 85 (%) |
| Projected ridge | 13/81 | 20.0 | 66/81 | 82.4 |
| MLP | 33/81 | 43.5 | 71/81 | 88.2 |
| CNN | 42/83 | 51.8 | 76/83 | 91.8 |
| DeepONet | 18/82 | 24.7 | 66/82 | 81.2 |
| MLP FA | 14/79 | 23.5 | 36/79 | 49.4 |
| CNN FA | 5/79 | 12.9 | 16/79 | 25.9 |
| DeepONet FA | 7/83 | 10.6 | 7/83 | 10.6 |

Conditional counts exclude discharges already sustained-wrong without a fault. Unconditional percentages retain all 85 discharges and can include an existing clean failure. Both apply the strict 3 cm rule and the same detector; the endpoints and denominators must not be interchanged.

discharges; they add trained instances, not independent measurements. The original three-seed figures and clean-accuracy comparisons remain scoped to that initial cohort.

**Table S5. Additional training seeds: silent sustained failure counts and conditional rates.**

| Model | Seed | Half gain, $n/N$ (%) | | Dead, $n/N$ (%) | |
|---|---|---|---|---|---|
| | | Original | Fault-aware | Original | Fault-aware |
| MLP | 3 | 70/79 (88.6) | 16/79 (20.3) | 78/79 (98.7) | 37/79 (46.8) |
| | 4 | 51/79 (64.6) | 18/81 (22.2) | 75/79 (94.9) | 45/81 (55.6) |
| | 5 | 43/81 (53.1) | 15/84 (17.9) | 61/81 (75.3) | 41/84 (48.8) |
| | 6 | 34/81 (42.0) | 17/83 (20.5) | 78/81 (96.3) | 24/83 (28.9) |
| | 7 | 56/83 (67.5) | 19/82 (23.2) | 77/83 (92.8) | 47/82 (57.3) |
| | 8 | 51/82 (62.2) | 12/84 (14.3) | 78/82 (95.1) | 18/84 (21.4) |
| | 9 | 57/79 (72.2) | 6/83 (7.2) | 76/79 (96.2) | 10/83 (12.0) |
| CNN | 3 | 42/80 (52.5) | 10/79 (12.7) | 78/80 (97.5) | 15/79 (19.0) |
| | 4 | 27/82 (32.9) | 7/80 (8.8) | 62/82 (75.6) | 12/80 (15.0) |
| | 5 | 38/84 (45.2) | 7/83 (8.4) | 72/84 (85.7) | 14/83 (16.9) |
| | 6 | 45/83 (54.2) | 8/82 (9.8) | 77/83 (92.8) | 11/82 (13.4) |
| | 7 | 42/83 (50.6) | 7/83 (8.4) | 69/83 (83.1) | 14/83 (16.9) |
| | 8 | 44/83 (53.0) | 7/83 (8.4) | 73/83 (88.0) | 17/83 (20.5) |
| | 9 | 42/80 (52.5) | 7/83 (8.4) | 70/80 (87.5) | 13/83 (15.7) |
| DeepONet | 3 | 29/82 (35.4) | 7/83 (8.4) | 68/82 (82.9) | 12/83 (14.5) |
| | 4 | 38/85 (44.7) | 6/82 (7.3) | 71/85 (83.5) | 11/82 (13.4) |
| | 5 | 13/83 (15.7) | 4/84 (4.8) | 28/83 (33.7) | 5/84 (6.0) |
| | 6 | 44/85 (51.8) | 6/83 (7.2) | 54/85 (63.5) | 10/83 (12.0) |
| | 7 | 20/82 (24.4) | 3/83 (3.6) | 67/82 (81.7) | 9/83 (10.8) |
| | 8 | 20/82 (24.4) | 6/82 (7.3) | 69/82 (84.1) | 8/82 (9.8) |
| | 9 | 10/83 (12.0) | 6/82 (7.3) | 24/83 (28.9) | 6/82 (7.3) |

Entries are failing/eligible discharges (percent). Seeds 3–4 are the first registered extension and seeds 5–9 the second; the same 85 held-out discharges are reused. Each model has its own clean-eligible denominator. A failing discharge contains at least one channel whose fault causes wrong and unflagged decisions in at least half of post-onset flat-top slices. All added fault-aware half-gain rates are lower than their matched originals and below 25%. Clean-error checks for seeds 3–9 are in Table S8; the extended physical-motion control (Amendment 28) is described in Methods.

The registered input-response screen counts the share of the $85 \times 76$ onset-slice queries for which the exact half-gain displacement is at least 3 cm. Each network's score is computed without EFIT labels. Screening arrays were saved before each matching persistent-fault audit, verified from embedded timestamps and exact job logs. Table S6 compares these scores with the subsequent conditional silent-sustained failure rates. The registered correlation cutoffs (0.6 over all fits and 0.5 over originals) are met in both stages. The six-original-model first stage has an exact two-sided permutation $p = 0.0583$;

crossing the registered correlation threshold does not establish $p < 0.05$. The registration of the pair-level AUC (area under

**Table S6. Prospective screening across additional trained instances.**

| Statistic | Seeds 3–4 | Seeds 5–9 |
| --- | --- | --- |
| Networks, original + fault-aware | 12 | 30 |
| Spearman $\rho$, all networks | 0.783 | 0.855 |
| Original networks | 6 | 15 |
| Spearman $\rho$, originals | 0.829 | 0.642 |
| Median pair AUC, clean-eligible discharges | 0.813 | 0.797 |
| Median pair AUC, all discharges | 0.599 | 0.660 |
| Fault-aware rate below matched original | 6/6 | 15/15 |
| Fault-aware rate $\leq 25\%$ | 6/6 | 15/15 |

The screen uses only input queries and the resulting magnetic-axis displacement at onset; no EFIT label enters its score. Outcomes are the subsequent EFIT-referenced persistent audits. Pair AUC (area under the receiver operating characteristic curve for probe–discharge pairs) is computed within each original model, then summarised by its median. Both stages reuse the same 85 discharges; trained instances, not new discharges, are the prospective unit.

the receiver operating characteristic curve) described the conditional outcome but did not explicitly repeat its eligibility filter. The registered 0.75 threshold is exceeded on clean-eligible discharges (median original-model AUC 0.813 and 0.797), but not on all discharges (0.599 and 0.660). Both analyses are retained; the prediction cannot be described as an unqualified pass. The screen is prospective across new trained instances on reused discharges. Over the 21 originals of seeds 3–9 it ranked vulnerability better ($\rho = 0.72$) than clean field error ($-0.47$) or the clean axis-error 95th percentile (0.53), but within one architecture across seeds it did not ($\rho = 0.04$–$0.27$, $n = 7$, all $p > 0.5$).

**Table S7. Paired half-gain comparisons on identical clean-eligible discharges, seeds 5–9.**

| Model | Seed | Discharges | Original (%) | FA (%) | Difference (pp) | 95% interval |
| --- | --- | --- | --- | --- | --- | --- |
| MLP | 5 | 81 | 53.09 | 14.81 | −38.27 | [−49.38, −27.16] |
| | 6 | 80 | 41.25 | 18.75 | −22.50 | [−35.00, −10.00] |
| | 7 | 81 | 66.67 | 22.22 | −44.44 | [−56.79, −30.86] |
| | 8 | 81 | 61.73 | 11.11 | −50.62 | [−61.73, −39.51] |
| | 9 | 78 | 71.79 | 5.13 | −66.67 | [−76.92, −56.41] |
| CNN | 5 | 82 | 43.90 | 8.54 | −35.37 | [−46.34, −24.39] |
| | 6 | 81 | 54.32 | 8.64 | −45.68 | [−56.79, −34.54] |
| | 7 | 82 | 50.00 | 7.32 | −42.68 | [−53.66, −31.71] |
| | 8 | 82 | 52.44 | 7.32 | −45.12 | [−56.10, −34.15] |
| | 9 | 80 | 52.50 | 5.00 | −47.50 | [−60.00, −35.00] |
| DeepONet | 5 | 82 | 14.63 | 2.44 | −12.20 | [−20.73, −6.10] |
| | 6 | 83 | 50.60 | 7.23 | −43.37 | [−54.22, −32.53] |
| | 7 | 81 | 24.69 | 2.47 | −22.22 | [−32.10, −13.58] |
| | 8 | 80 | 22.50 | 6.25 | −16.25 | [−25.03, −7.50] |
| | 9 | 80 | 10.00 | 6.25 | −3.75 | [−8.75, 1.25] |

FA, fault-aware. Each comparison includes only discharges clean-eligible for both networks in that pair, keeping every discharge's channel set intact. Difference is FA minus original, in percentage points (pp). Intervals are descriptive percentile intervals from 2,000 paired whole-discharge resamples (seed 20261018), conditional on these trained fits and without multiplicity correction. The direction is favourable in 15/15 pairs; the interval includes zero for DeepONet seed 9.

Table S7 holds the eligible discharges fixed within each original–fault-aware pair in the five-seed extension. All 15 point estimates favour fault-aware training; 14 descriptive paired bootstrap intervals exclude zero. For DeepONet seed 9, the common-cohort rates are 10.0% and 6.25%, a difference of $-3.75$ percentage points with a 95% interval of $[-8.75, 1.25]$. Thus the direction replicates in every pair without establishing a statistically conclusive reduction in every pair. Clean-error

checks for seeds 5–9 add three exceedances (Table S8); the extended physical-motion control did not discriminate, and the initial cohort's unfavourable controls remain part of the paper.

**Table S8. Clean field and axis errors for the seed extensions (seeds 3–9).**

| Model | Seed | Field error (%) | | Cost (pp) | Axis error, 95th percentile (cm) | |
| --- | --- | --- | --- | --- | --- | --- |
| | | Original | FA | FA − original | Original | FA |
| MLP | 3 | 6.40 | 7.14 | +0.74 | 5.47 | 4.95 |
| | 4 | 7.84 | 6.90 | −0.94 | 4.88 | 4.86 |
| CNN | 3 | 5.57 | 7.44 | +1.87 | 4.65 | 4.56 |
| | 4 | 6.05 | 6.20 | +0.15 | 3.55 | 3.80 |
| DeepONet | 3 | 7.63 | 7.24 | −0.39 | 4.85 | 3.31 |
| | 4 | 7.39 | 7.29 | −0.10 | 4.44 | 3.22 |
| MLP | 5 | 6.46 | 5.85 | −0.61 | 4.94 | 4.57 |
| | 6 | 5.50 | 5.98 | +0.48 | 4.19 | 4.23 |
| | 7 | 5.55 | 6.23 | +0.68 | 3.50 | 5.11 |
| | 8 | 5.27 | 5.83 | +0.56 | 3.63 | 3.86 |
| | 9 | 6.80 | 4.90 | −1.90 | 5.00 | 2.60 |
| CNN | 5 | 7.30 | 6.67 | −0.63 | 3.55 | 3.41 |
| | 6 | 5.78 | 7.69 | +1.91 | 3.77 | 3.70 |
| | 7 | 5.87 | 5.78 | −0.09 | 3.61 | 3.49 |
| | 8 | 6.20 | 6.35 | +0.15 | 3.71 | 4.02 |
| | 9 | 6.87 | 5.77 | −1.10 | 4.14 | 3.25 |
| DeepONet | 5 | 7.01 | 8.13 | +1.12 | 3.01 | 2.02 |
| | 6 | 7.53 | 8.74 | +1.21 | 3.26 | 3.95 |
| | 7 | 7.54 | 7.60 | +0.06 | 2.99 | 2.44 |
| | 8 | 7.92 | 7.58 | −0.34 | 4.55 | 2.73 |
| | 9 | 8.38 | 6.62 | −1.76 | 2.50 | 2.84 |

Evaluation uses all test flat-top slices and the same field normalisation and axis extractor as the initial cohort. Field errors are medians; axis errors are relative to EFIT. FA, fault-aware; pp, percentage points. Four of these 21 pairs exceed the registered one-point clean-field cost allowance (CNN seeds 3 and 6, DeepONet seeds 5 and 6).

Clean checks for seeds 3–9 add four cost exceedances (CNN seeds 3 and 6, DeepONet seeds 5 and 6), bringing the total to six of 30 pairs across seeds 0–9. Over ten seeds the original clean spreads are 2.57, 1.73 and 2.10 points, so the ten-seed prediction (A26-P41) also fails its clean-error half for every architecture. The registered five-seed prediction required a failure-rate spread above 20 points with clean-field spread at most 1.5 points in at least two architectures. Failure spreads are 47.87, 38.92 and 39.76 points for MLP, CNN and DeepONet, but clean spreads are 1.85, 1.39 and 1.72 points. Only CNN meets both conditions, so this joint prediction is not met.

## Detector panel and fault severity

Amendment 24 compared the subspace residual (squared prediction error, SPE) with Hotelling $T^2$, the Mahalanobis distance and a leave-one-out analytical-redundancy check, each thresholded at 1% false alarms on clean validation slices (Methods), on the seed-0 persistent scan. Amendment 27 repeated the seed-0 scan over eight gains. Both tables use the strict 3 cm rule and conditional rates.

**Table S9. Detector panel (seed 0).** Top: mean flagged fraction of post-onset samples over all $85 \times 76$ probe–discharge pairs. Bottom: conditional half-gain silent-sustained rate (%) with silence defined by SPE, by any of the four detectors, and by the recalibrated any-of-four rule.

| Fault | SPE | $T^2$ | Mahalanobis | Leave-one-out | Any of four |
| --- | ---: | ---: | ---: | ---: | ---: |
| Half gain | 0.000 | 0.033 | 0.000 | 0.920 | 0.924 |
| Dead | 0.097 | 0.056 | 0.072 | 0.960 | 0.961 |
| Polarity flip | 0.725 | 0.127 | 0.682 | 0.979 | 0.980 |
| Stuck at mean | 0.000 | 0.032 | 0.000 | 0.797 | 0.805 |

| Estimator | SPE | Any of four | Any, recalibrated |
| --- | ---: | ---: | ---: |
| Projected ridge | 16.0 | 2.5 | 3.7 |
| MLP | 40.7 | 2.5 | 2.5 |
| CNN | 50.6 | 1.2 | 4.8 |
| DeepONet | 22.0 | 1.2 | 2.4 |
| MLP FA | 17.7 | 2.5 | 5.1 |
| CNN FA | 6.3 | 0.0 | 1.3 |
| DeepONet FA | 8.4 | 1.2 | 1.2 |

Clean slice false-alarm rates: SPE 0.06%, $T^2$ 1.6%, Mahalanobis 0.0%, leave-one-out 0.10% (test); any of four 2.0% (validation) and 1.6% (test); recalibrated 1.0% and 0.48%. The Mahalanobis covariance was near-singular (shrinkage about $10^{-4}$), so that detector was effectively insensitive to half-gain and stuck-at-mean faults. Of the 242 seed-0 MLP and CNN half-gain pairs silent to SPE, 97.9% are flagged in at least half of their post-onset samples by leave-one-out redundancy.

**Table S10. Fault severity (seed 0).** Conditional silent-sustained rate (%; silence by SPE) at the 3 cm threshold for a persistent single-channel gain fault; gain 0 is the dead probe.

| Gain | 0.0 | 0.1 | 0.3 | 0.5 | 0.7 | 0.9 | 1.1 | 1.5 |
| --- | ---: | ---: | ---: | ---: | ---: | ---: | ---: | ---: |
| Projected ridge | 81.5 | 70.4 | 42.0 | 16.0 | 9.9 | 2.5 | 2.5 | 19.8 |
| MLP | 87.7 | 87.7 | 72.8 | 40.7 | 17.3 | 1.2 | 1.2 | 37.0 |
| CNN | 91.6 | 91.6 | 77.1 | 50.6 | 22.9 | 0.0 | 0.0 | 31.3 |
| DeepONet | 80.5 | 78.0 | 54.9 | 22.0 | 11.0 | 2.4 | 1.2 | 12.2 |
| MLP FA | 45.6 | 46.8 | 30.4 | 17.7 | 11.4 | 2.5 | 6.3 | 30.4 |
| CNN FA | 20.3 | 19.0 | 12.7 | 6.3 | 2.5 | 1.3 | 1.3 | 27.8 |
| DeepONet FA | 8.4 | 8.4 | 7.2 | 8.4 | 2.4 | 2.4 | 1.2 | 13.3 |

Gains 0.5 and 0.0 reproduce the persistent-scan rates of main Table 1. The augmentation drew gains from 0.6–0.9 and 1.1–1.4 and included gain zero; 1.5 lies outside it. FA, fault-aware.

## S8 Reference rank, decision tolerance and matched recovery

At 3 cm, projected-ridge half-gain failures are 8/81, 13/81, 16/80 and 81/81 for ranks 9, 12, 15 and 20. The registered expectation that all tested ranks would remain within 10 percentage points of rank 12 fails. Rank 20 admits directions that the lower-rank projection suppresses. This comparator is an empirical design choice; its robustness is not guaranteed by a governing equation.

The expectation that both original MLP and CNN would exceed rank-12 projected ridge at every 2–5 cm tolerance also fails: at 2 cm, the MLP rate is 53.2% and the reference rate is 57.3%. The main comparison is retained at the prescribed 3 cm endpoint, with this sensitivity exposed rather than removed.

### Common cohorts and paired outcomes

On the common cohort, rates use exactly the same 70 clean-eligible discharges for the 19 initial estimators. Eligibility means not already sustained-wrong, rather than correct at every slice. Seed variation persists, so it is not produced solely by model-specific eligibility denominators. This is a check on the same held-out discharges, not a newly collected validation set.

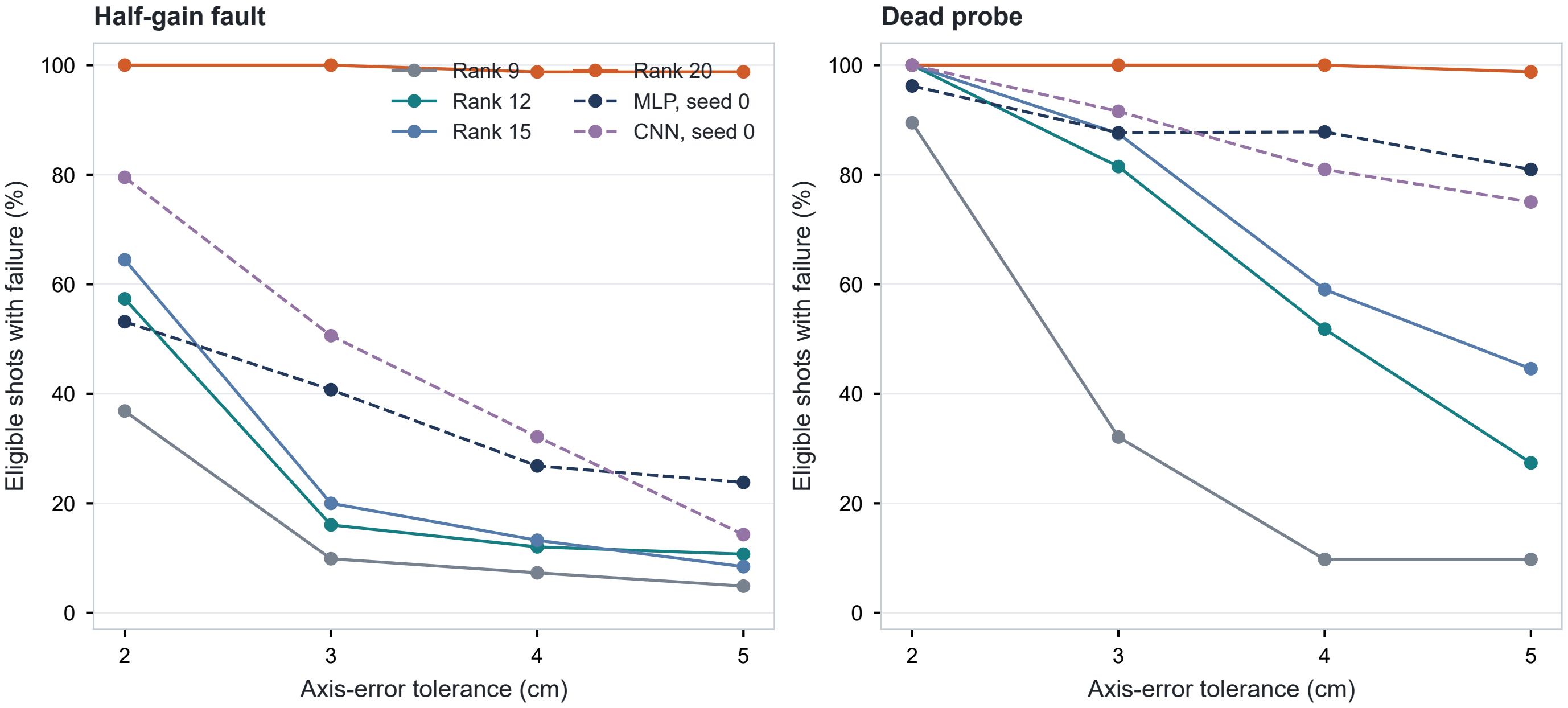


**Figure S5. Sensitivity of the persistent-fault endpoint to axis tolerance and retained sensor-subspace rank.** Points are exact archived hit/eligible ratios for ranks 9, 12, 15 and 20; the detector remains fixed at rank 12. Dashed seed-0 MLP and CNN curves provide context. Eligibility is recomputed at each tolerance, so the denominator can change across points. Lines guide the eye; no interpolation experiment was performed.

**Table S11. Half-gain failure rates on one common 70-discharge cohort.**

| Model | Seed | Original (%) | Fault-aware (%) |
| --- | --- | ---: | ---: |
| MLP | 0 | 37.1 | 12.9 |
| CNN | 0 | 50.0 | 4.3 |
| DeepONet | 0 | 17.1 | 4.3 |
| MLP | 1 | 67.1 | 20.0 |
| CNN | 1 | 10.0 | 1.4 |
| DeepONet | 1 | 10.0 | 2.9 |
| MLP | 2 | 64.3 | 5.7 |
| CNN | 2 | 50.0 | 5.7 |
| DeepONet | 2 | 52.9 | 1.4 |

All 19 initial estimators are clean-eligible (not already sustained-wrong) on this same cohort. Projected ridge: 12.9%. The denominator is therefore identical across architectures, seeds and remedies.

These comparisons hold the discharge, probe and corrupted trajectory fixed. They therefore answer whether another estimator avoids a sustained wrong decision on the very input that defeated the original network. A lower population rate alone cannot answer that question. “Either” is the retrospective union of recoveries, not an implemented online selector or a demonstrated fault-tolerant ensemble. The main paper reports that this union recovers 70–98% of half-gain failures after rounding.

The denominator is the collection of failing probe–discharge pairs, so probes within one discharge are not independent. The confidence intervals on the main discharge-level rates come from whole-discharge resampling; they must not be read as confidence intervals for the pairwise percentages in Table S12.

**Table S12. Recovery from the identical half-gain corrupted readings.**

| Original model | Seed | Failing pairs | Ridge (%) | FA (%) | Either (%) |
| --- | --- | --- | --- | --- | --- |
| MLP | 0 | 112 | 78.6 | 80.4 | 89.3 |
| | 1 | 189 | 92.6 | 96.8 | 97.9 |
| | 2 | 193 | 67.9 | 84.5 | 91.7 |
| CNN | 0 | 130 | 88.5 | 93.8 | 96.2 |
| | 1 | 33 | 54.5 | 66.7 | 69.7 |
| | 2 | 167 | 63.5 | 85.0 | 89.2 |
| DeepONet | 0 | 68 | 72.1 | 92.6 | 95.6 |
| | 1 | 62 | 53.2 | 77.4 | 80.6 |
| | 2 | 107 | 54.2 | 69.2 | 72.0 |

Denominator: probe–discharge pairs with an original-model silent sustained failure. Recovery means that the comparison estimator is not sustained-wrong on that pair; it need not be correct at every slice. Ridge is the projected ridge (rank 12); FA is the matching fault-aware network. These pairs are correlated within discharges.

## S9 Clean-motion tracking and remedy trade-offs

**Table S13. Clean flat-top motion tracking on 65 eligible discharges.**

| Model | Seed | Median slope | | Median Pearson $r$ | | Criterion |
| --- | --- | --- | --- | --- | --- | --- |
| | | Original | FA | Original | FA | |
| MLP | 0 | 0.86 | 0.97 | 0.56 | 0.43 | Not met |
| | 1 | 0.79 | 1.17 | 0.39 | 0.61 | Not met |
| | 2 | 0.94 | 0.64 | 0.47 | 0.58 | Not met |
| CNN | 0 | 0.89 | 0.69 | 0.63 | 0.40 | Not met |
| | 1 | 0.33 | 0.82 | 0.27 | 0.44 | Not met |
| | 2 | 0.97 | 0.67 | 0.69 | 0.50 | Not met |
| DeepONet | 0 | 0.67 | 0.98 | 0.59 | 0.76 | Not met |
| | 1 | 0.92 | 0.91 | 0.75 | 0.69 | Met |
| | 2 | 0.96 | 0.78 | 0.67 | 0.62 | Not met |

Eligibility requires an EFIT flat-top axis range of at least 2 cm. No filtering on prediction error is applied. Criterion: FA median slope at least 0.8 and within 0.1 of its original. Projected ridge: median slope 0.64 and correlation 0.49.

The flat-top motion test uses 65 discharges with at least a 2 cm EFIT axis range. It excludes no slice based on prediction error. The criterion is met by only the seed-1 DeepONet pair. Across all nine pairs, fault-aware training increases median correlation in four and decreases it in five. Preserved fine-motion tracking is therefore not established, even though the fault rates improve.

The initial whole-discharge slope criterion was not evaluable as intended because ramp-phase axis extraction was unreliable. A subsequent exploratory check that removed slices with errors above 10 cm was withdrawn: selecting by error preferentially discards tracking failures. The table reports the replacement, outcome-informed control, whose rules were fixed before it was run. Its unfavourable results remain part of the assessment.

Fault-aware training can thus be described as a measured reduction of the specified offline fault endpoint. It has not established operational control quality, detection latency, performance under multiple simultaneous hardware faults, or preservation of every physically meaningful motion signal.

## S10 Qualification protocol for one trained virtual sensor

The steps of the audit can be combined into a qualification protocol for one trained virtual sensor (Fig. S6). Each step states what it can and cannot establish.

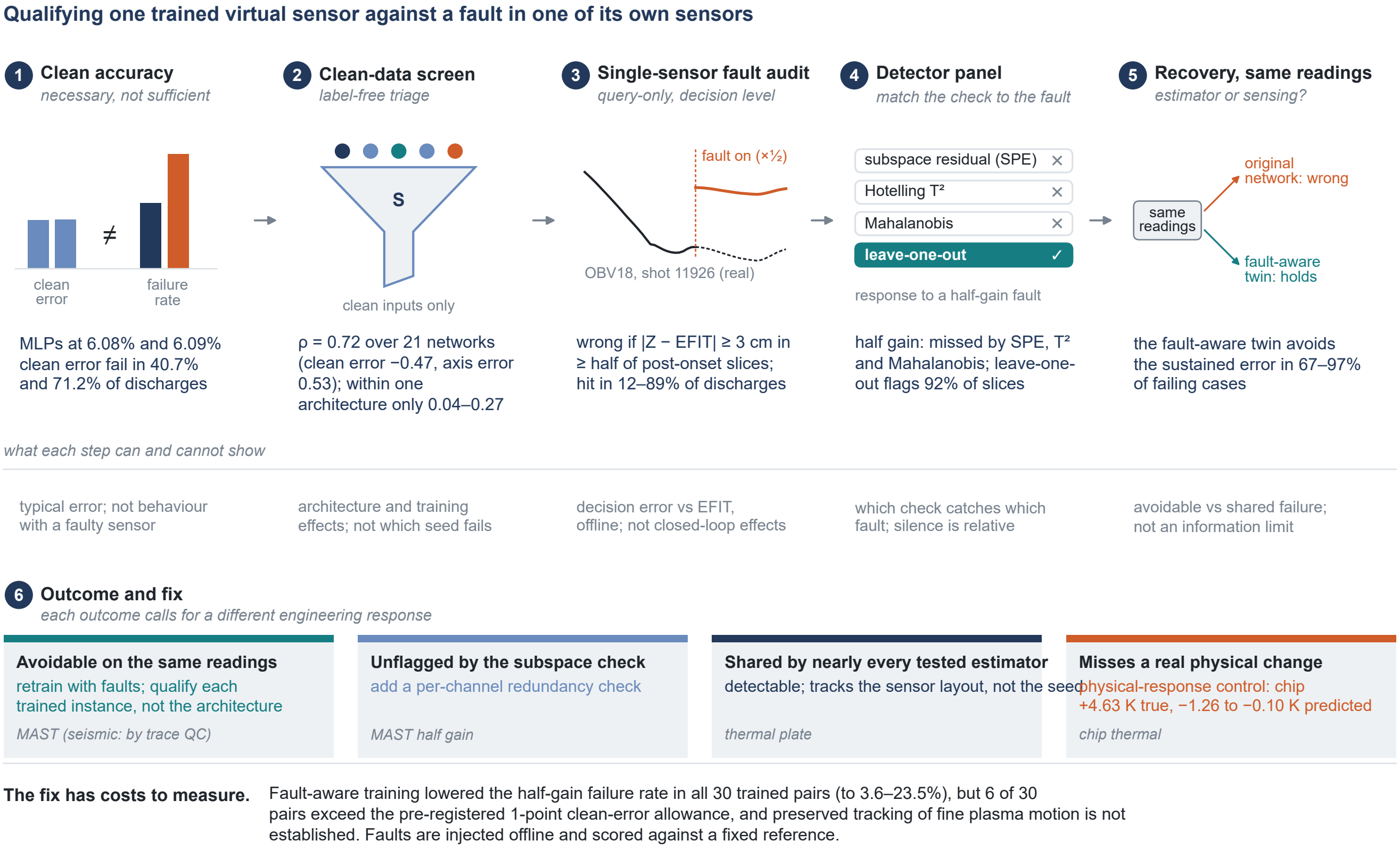



**Figure S6. Qualification protocol for one trained virtual sensor against a fault in one of its own sensors, using only queries to the trained model. 1**, Clean accuracy is necessary but not sufficient: two MAST multilayer perceptrons with 6.08% and 6.09% clean field error have sustained failures, unflagged by the subspace residual, in 40.7% and 71.2% of clean-eligible held-out discharges under one half-gain probe. **2**, A label-free screen computed on clean inputs before any fault audit ranked vulnerability across architectures and between original and fault-aware networks (Spearman $\rho = 0.72$ over 21 prospectively trained originals; clean field error $-0.47$; clean axis-error 95th percentile 0.53), but not across training seeds within one architecture ($\rho = 0.04$–$0.27$, $n = 7$ each); it is a triage step, not a qualification. **3**, The audit injects one persistent single-channel fault and scores the downstream decision against a fixed reference (EFIT for MAST); a decision is wrong if $|Z - Z_{\mathrm{EFIT}}| \geq 3$ cm in at least half of the post-onset flat-top slices. The trace is the real OBV18 signal of shot 11926, with its half-gain fault from 0.167 s. **4**, Whether a fault is silent depends on the check: half-gain faults pass the subspace residual (SPE), Hotelling $T^2$ and Mahalanobis checks but are flagged by leave-one-out analytical redundancy in 92% of post-onset slices (seed 0); polarity flips are flagged by SPE. **5**, Comparing estimators on the identical faulty readings separates failures another estimator avoids (the matching fault-aware network avoids the sustained error in 67–97% of failing probe–discharge pairs) from failures no tested estimator recovers. **6**, Each outcome points to a different engineering response. For the thermal plate, where the failure is detectable and shared by every tested estimator but one fault-aware FNO (retrained FNO seeds agree with each other and with the linear map), identifiability was not tested, so the tile does not prescribe added sensors. The chip case is a physical-response control in which the true hotspot rises by 4.63 K while released models predict $-1.26$ to $-0.10$ K. Fault-aware training lowered the half-gain rate in all 30 trained pairs (to 3.6–23.5%), but six of 30 pairs exceed the preregistered one-point clean-error allowance and preserved tracking of fine plasma motion is not established. All faults are injected offline; numbers are from the dated preregistration (Methods).

## S11 Evidence status and reproducibility limits

The supplementary figures were regenerated from the saved arrays and summary tables. Plotting checks include reference dimensions, target-region means, thermal reconstruction differences, chip peak changes and the motion-criterion count. Figures retain vector typography and geometry; raster layers are embedded at native resolution or exported at 1,200 dpi. Display resolution does not change the underlying numerical grid. The released data and model sources are given in the main Data and Code availability statements.

Table S15 gives the thermal-plate trained case (Amendment 30) discussed in S5.

**Table S14. Interpretive limits that remain part of the study.**

| Evidence | Limit |
| --- | --- |
| MAST reference | Errors are relative to EFIT; the 3 cm threshold is prescribed, not a MAST operational limit. |
| Projected ridge | Empirical sensor subspace, not a Grad–Shafranov fit; rank sensitivity is substantial. |
| Fault-aware training | Rates improve in all 30 pairs. Six of 30 pairs exceed the clean-cost allowance; no consistent benefit at an over-reading gain of 1.5 (DeepONet rises). Fine-motion preservation is not established. |
| Detector panel | Seed 0 only. Silence is detector-specific: a leave-one-out redundancy check flags most half-gain faults; the any-of-four rule has 1.6–2.0% false alarms (0.48% recalibrated). |
| Prospective screen | New trained instances reuse the same held-out discharges. Pair AUC depends on clean eligibility; the screen separates architectures but not seeds within one architecture. |
| Seismic comparator | An inaccurate classical inversion does not establish recovery. For retrained networks (S16), trace QC followed by the same network avoids 95% of failing pairs on the same records but 23% of those it does not flag; the principal-component ridge map is not a competent reference. In earthquake location (S14) the pick-based locator is immune by design to half-gain and offset faults. |
| Seismic trained case | Seed differences come with clean-error differences of up to a third, so they are not separable from accuracy; fault-aware reductions hold as point estimates (interval excludes zero in one of six pairs); the label-free screen does not rank the networks. |
| Later MAST discharges | The minimum-count gate was relaxed after it failed (fallback registered before any fault outcome); one probe is absent from later discharges, so the replication covers shots 13224–13569 only; same machine. |
| TFRD trained case | Seeds agree and match the linear map; the example edit is flagged by the plate detector; fault-aware FNOs cost 3.1–3.4 times the released FNO’s clean error; identifiability not tested. |
| TFRD replay | Decision agreement does not resolve the failed cross-runtime FNO numerical gate; the smaller-fault pilot was not run. |
| TFRD search | Refined greedy removes the earlier advantage of differential evolution (DE) in the O3 suppression search. The O2 ranking search has no outside-field constraint and does not show a hidden warning crossing. |
| Chip control | Power changes are fixed-layout extrapolation; reconstructed reference geometry contributes uncertainty. |
| Ocean (SST) case | Sensors are points of a gridded analysis, not buoy records; detector false alarms rise from 2.3% (validation) to 9.9% (test) under distribution shift; the screen threshold was never reached, so its ranking is untested here. |
| Selection | Field witnesses illustrate existing findings; neither these plots nor later controls constitute a new independently collected test set. |

**Table S15. Thermal-plate trained case (Amendment 30).** Clean hottest-region (D1) accuracy and the share of clean-correct test samples with at least one sensor whose fault gives a silent (unflagged) wrong D1 decision, with 95% bootstrap intervals; 1,000 test samples, 16 sensors, one sensor at a time.

| Estimator | Clean D1 | Bias +5 K | Bias −5 K | Stuck at mean |
| --- | --- | --- | --- | --- |
| FNO original, seed 0 | 0.995 | 0.022 [0.014, 0.031] | 0.030 [0.020, 0.041] | 0.074 [0.057, 0.091] |
| FNO original, seed 1 | 0.996 | 0.022 [0.014, 0.031] | 0.030 [0.020, 0.041] | 0.074 [0.058, 0.091] |
| FNO original, seed 2 | 0.996 | 0.022 [0.014, 0.031] | 0.030 [0.020, 0.041] | 0.073 [0.057, 0.090] |
| FNO fault-aware, seed 0 | 0.979 | 0.018 [0.010, 0.027] | 0.023 [0.014, 0.033] | 0.047 [0.034, 0.060] |
| FNO fault-aware, seed 1 | 0.981 | 0.020 [0.012, 0.030] | 0.020 [0.012, 0.030] | 0.051 [0.037, 0.064] |
| FNO fault-aware, seed 2 | 0.979 | 0.020 [0.012, 0.030] | 0.027 [0.017, 0.037] | 0.044 [0.032, 0.057] |
| Exact linear map | 1.000 | 0.024 [0.015, 0.034] | 0.029 [0.019, 0.040] | 0.078 [0.062, 0.095] |
| Released FNO | 0.996 | 0.022 [0.014, 0.031] | 0.030 [0.020, 0.041] | 0.074 [0.058, 0.091] |

Dead-sensor and half-gain faults give 0.000 for every estimator because the rank-4 subspace detector flags all of them; it flags 99.4% of bias and 84.5% of stuck faults. Wrong D1 regardless of the detector: 0.73–1.00 for the original FNOs and 0.13–0.58 for the fault-aware FNOs across fault types. Where an original FNO is silently wrong, the linear map is right in 0.27–0.28 and the fault-aware twin in 0.38–0.42 of cases. Clean validation relative $L_2$ error: originals 0.0028–0.0034, fault-aware 0.0093–0.0102 (3.1–3.4 times the released FNO’s 0.00302). The “bias” faults were held out of the augmentation.

# S12 Ocean boundary case: no single half-gain fault reaches the screen threshold

We repeated the MAST design on a domain where the decision is a regional average (Amendments 35–36, frozen before any download or training). Ten convolutional networks with Voronoi-tessellation inputs[10], each with a fault-aware twin, reconstructed weekly tropical Pacific sea-surface-temperature anomalies (NOAA OISST v2, $1^\circ$)[11] from 77 grid points at TAO/TRITON-like mooring positions, with a chronological split (test weeks from 2014). The decision was the Niño-3.4 state ($\pm 0.5$ K on the mean anomaly over $5^\circ$S–$5^\circ$N, $170^\circ$W–$120^\circ$W), sustained over eight-week windows. Optimal interpolation on the leading empirical orthogonal functions served as the classical comparator and was as accurate as the networks (root-mean-square error (RMSE) of the Niño-3.4 index 0.085 K against 0.088–0.147 K). The sensors are points of a gridded analysis, not buoy records, so faults are injected into reported inputs as on MAST.

A half-gain fault in any one sensor changed the predicted index by at most 0.258 K across all 20 networks, 77 sensors and 474 test weeks. Silent sustained wrong states stayed at or below 1.7% of windows for every original network under half-gain, dead and stuck faults, and at or below 6.8% under polarity flips and $\pm 1$ K biases (Table S16), and most occurred where the true index lay within a few hundredths of a kelvin of the threshold. None of the registered effects appeared: the seed spread was 1.7 points, fault-aware training lowered the rate in only 2 of 10 pairs, and the label-free screen was zero for every network (Fig. S7).

The contrast with MAST is not a matter of how many sensors carry the decision. In an exploratory count made after the registered analysis, the ocean index depends effectively on about 20 sensors (19–20 per network; 35 of the 77 lie outside the networks’ reach), against 15–64 probes for the MAST axis. The difference is how far one channel can move the decision relative to its tolerance. Averaging the reconstruction over the Niño-3.4 region limits any single half-gain fault to 0.86 of the screen threshold, whereas the most influential MAST probe moved the axis on average by 0.57–10.0 times its 3 cm threshold. This is what the label-free screen measures for half-gain faults; it does not exclude wrong states near a state boundary under other fault types (Table S16).

**Table S16. Ocean boundary case (Amendments 35–36).** Tropical Pacific sea-surface-temperature anomalies (NOAA OISST v2, weekly, $1^\circ$) reconstructed from 77 grid points at TAO/TRITON-like positions; the decision is the Niño-3.4 state ($\pm 0.5$ K). Chronological split, test weeks 2014 onwards, 117 eight-week windows. Each fault is applied to one sensor at a time. Rates are the share of eligible windows with at least one sensor whose fault gives a sustained wrong Niño-3.4 state unflagged by the subspace residual; mean over seeds with the range in brackets.

| Fault | Original CNNs, 10 seeds (%) | Fault-aware CNNs, 10 seeds (%) | Optimal interpolation (%) |
| --- | --- | --- | --- |
| Half gain | 0.60 [0.0, 1.7] | 0.85 | 0.0 |
| Polarity flip[a] | 4.71 [3.4, 6.8] | 0.60 | 2.6 |
| Dead | 0.85 [0.0, 1.7] | 0.68 | 0.0 |
| Bias +1 K | 1.45 [0.9, 4.3] | 2.56 | 1.7 |
| Bias −1 K | 2.57 [0.0, 5.1] | 0.51 | 2.6 |
| Stuck | 0.43 [0.0, 1.7] | 0.60 | 0.0 |
| Clean field RMSE: CNNs 0.406–0.419 K (originals within 1.2%); Niño-3.4 RMSE 0.088–0.147 K (optimal interpolation 0.085 K). | | | |

Across all 20 networks, 77 sensors and 474 test weeks, a half-gain fault changed the predicted Niño-3.4 index by at most 0.258 K (99.9th percentile 0.135 K), so the prospective screen (share of pairs with a shift of at least 0.3 K) was zero for every network and could not rank them. Preregistered outcomes: seed spread 1.7 points (15 required), fault-aware lower in 2 of 10 pairs (8 required); the optimal-interpolation prediction held only at the floor. Most half-gain sustained-wrong windows (20 of 27) already had three clean-wrong weeks, with the true index a median 0.024 K from the threshold. Pair-level shares are at most 0.09%. Under the any-of-two detector rule (subspace residual or leave-one-out redundancy), silent sustained rates are at most 0.6% for every estimator and fault. [a]Held out of the fault-aware augmentation; exploratory, small counts. Fault-aware training did not change clean accuracy (field RMSE 0.412 versus 0.413 K). GPU cost 6.5 A40-hours.

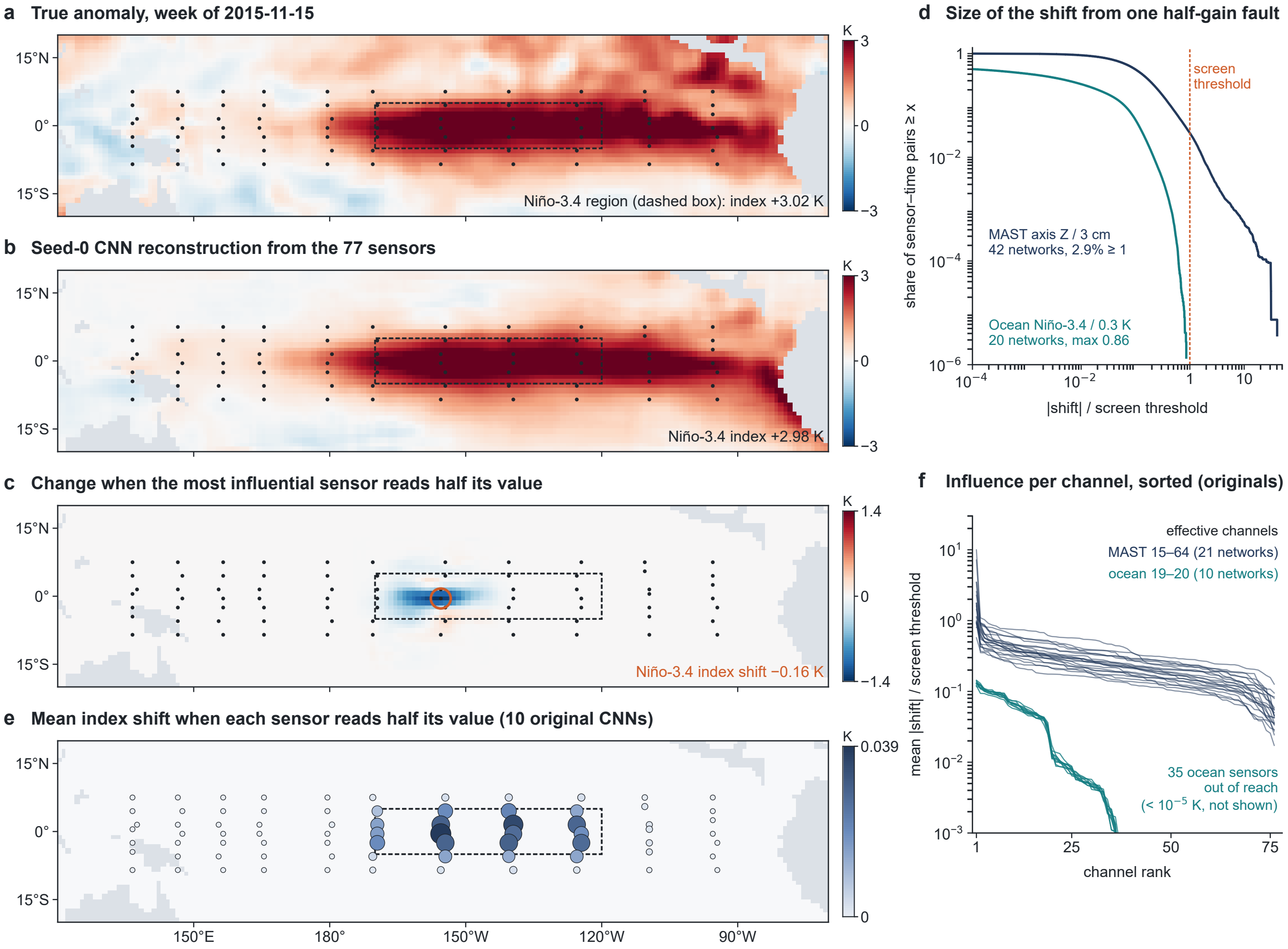


**Figure S7. Ocean boundary case: a single faulty sensor barely moves the Niño-3.4 decision (Amendments 35–36).** **a**, True weekly sea-surface-temperature anomaly (NOAA OISST v2, $1^\circ$) for the week of 15 November 2015, the strongest El Niño week in the test period (index +3.02 K). Dots mark the 77 sensors, grid points of the analysis at TAO/TRITON-like positions; the dashed box is the Niño-3.4 region. Grey cells are land. **b**, Reconstruction of the same week by the seed-0 convolutional network from the 77 sensor values (index +2.98 K), on the colour scale of **a**. **c**, Change in the seed-0 reconstruction when the sensor with the largest effect on that week's index ($0.5^\circ$ S, $155.5^\circ$ W, orange circle) reads half its value. The field changes by up to 1.37 K near the sensor, but the index moves by only $-0.16$ K, the largest half-gain shift for this network over the test period. **d**, Share of sensor–time pairs whose half-gain fault shifts the decision quantity by at least $x$, with $x$ expressed as a multiple of each domain's preregistered screen threshold: the magnetic-axis height $Z$ on MAST (3 cm; 42 networks of seeds 3–9, original and fault-aware, 76 probes at one flat-top slice of each of 85 held-out discharges) and the Niño-3.4 index (0.3 K; 20 networks of seeds 0–9, 77 sensors, 474 test weeks). On MAST 2.9% of pairs reach the threshold; in the ocean none do, and the largest shift is 0.258 K (0.86 of the threshold). **e**, Mean absolute index shift over the test weeks when each sensor reads half its value, averaged over the ten original networks; marker area and colour scale with the shift. Only sensors in and next to the Niño-3.4 box matter. **f**, Mean absolute shift per channel divided by the screen threshold, sorted, one line per original network (MAST, 21; ocean, 10). The effective number of channels, $(\sum_j s_j)^2/\sum_j s_j^2$ for per-channel mean shifts $s_j$, is 15–64 on MAST and 19–20 in the ocean, so the ocean decision is not spread over more channels. The difference is the size of each channel's effect: the most influential ocean sensor moves the index by 0.12–0.14 of the threshold on average, whereas the most influential MAST probe moves $Z$ by 0.57–10.0 times the threshold. The 35 ocean sensors outside the network's receptive field change the index by less than $10^{-5}$ K and are not shown. Panels **e** and **f** are exploratory and were computed after the preregistered analysis.

# S13 Replication on untouched later MAST discharges

The initial MAST audit and its seed extensions use the same 85 held-out discharges, which also served several outcome-informed amendments; later discharges enter only this replication, the masked-excursion analyses (S17) and the exploratory selection analysis (S18). Amendment 39 asked whether the per-network fault rates are a property of each trained network or partly of that set. It was frozen before any new data were downloaded. TokaMark v1 lists 11,573 discharges, of which the original extraction had used only the first 1,000 in sorted order (shots 11766–13223). The next 400 (discharges 13224–13775) were extracted with the identical code; the 88 input columns, the normalisation, the 12-mode subspace, the ridge reference, the detector thresholds, the flat-top and onset rules and all 61 estimators were reused unchanged, and every new discharge was a test discharge. The predictions, the selection rules (computed from the 85-discharge data alone) and two stopping gates were registered beforehand.

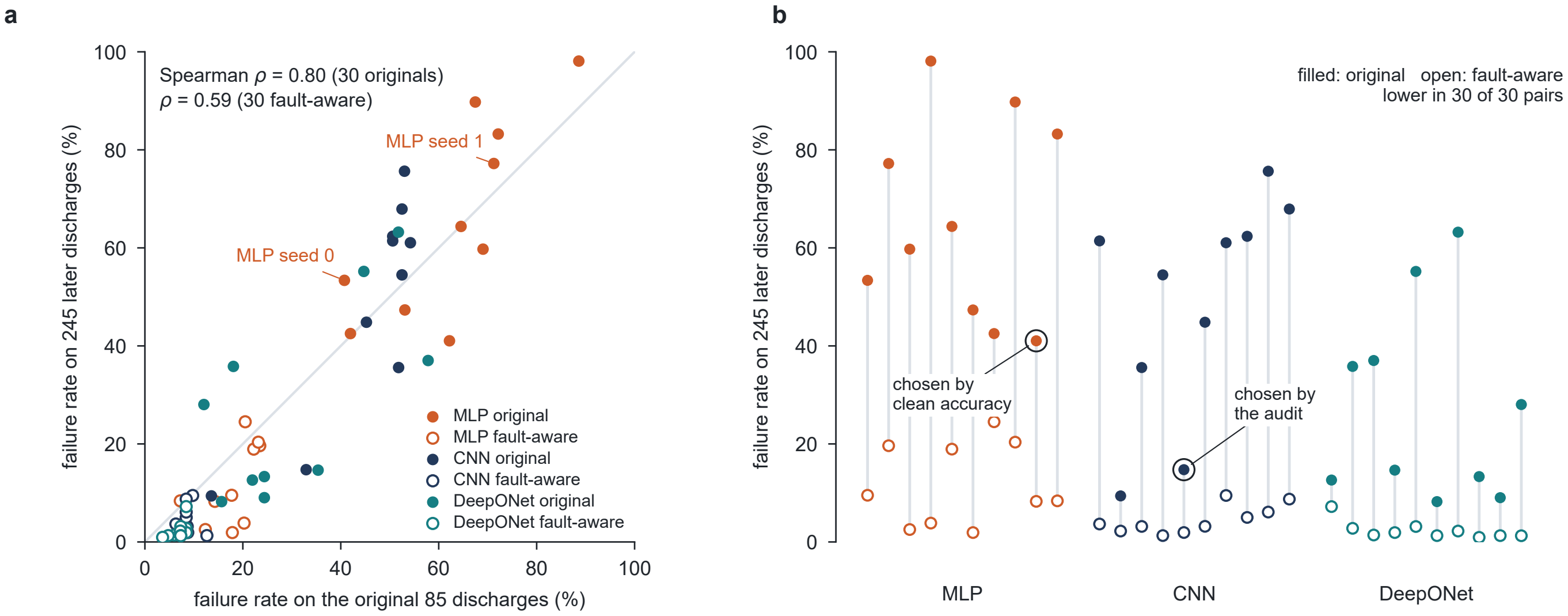



**Figure S8. The instance effect replicates on later, untouched MAST discharges (Amendments 39 and 39a). a**, Conditional half-gain failure rate of each network on the original 85 held-out discharges against its rate on 245 later discharges that no model, threshold or earlier analysis had used (filled, original networks; open, fault-aware networks; colours, architectures). The grey line is equality. Ranks carry over (Spearman $\rho = 0.80$ over the originals). The MLPs of seeds 0 and 1, with near-equal clean error, are labelled. **b**, Later-discharge rates for each architecture and seed (seeds 0–9 from left to right), original (filled) and fault-aware (open); fault-aware training is lower in all 30 pairs. Circled: the original networks chosen on the 85 discharges by clean accuracy alone (MLP seed 8) and by the audit rule (CNN seed 4). Rates here use each network's own clean-eligible discharges; the paired comparison in the text uses discharges eligible for both.

One probe, `AMB_CCBV22` (input 21 of the 76 magnetic channels), is entirely missing from every discharge from 13570 onward, and in the next 100 discharges checked. Because the frozen cache rule required all 88 inputs, 245 discharges remained (13224–13569), of which 185 were clean-eligible for the reference against a registered minimum of 200. The data-shift gate passed (reference median clean axis error 0.61 cm against 0.56 cm on the original set). Under a fallback registered after this gate result and before any fault outcome was examined (Amendment 39a), the audit ran on all 245 discharges with the minimum-count gate relaxed. During this step an upload overwrote a job guard and one job audited seeds 5 and 6 early; those outputs were set aside unread, and every reported number comes from a complete rerun. The later discharges are mildly harder: clean field errors of the 30 original networks are 7.4–9.8% against 5.3–9.1% on the original set.

Table S17, Fig. S8 and main Fig. 2b give the results. The per-network ranking carried over (Spearman $\rho = 0.80$ over the 30 original networks; 0.59–0.79 within each architecture), the seed-0 and seed-1 MLPs again differed (51.0% against 77.1% on the 153 discharges eligible for both; difference −26.1 points, 95% interval −36.6 to −15.7) and fault-aware training lowered the rate in all 30 pairs. Among the original networks, the one chosen on the 85 discharges by the audit rule (the lowest failure rate among networks within one point of the best clean error; CNN seed 4) failed in 14.2% of the 155 later discharges eligible for both, against 55.5% for the one chosen by clean accuracy alone (MLP seed 8; difference −41.3 points, interval −51.0 to −31.6). The network chosen by the label-free screen (DeepONet seed 9) also beat the clean-accuracy choice, 25.2% against 42.6% on the 202 discharges eligible for both. Over all 60 networks both rules chose the same fault-aware MLP, so that comparison carries no information. With the subspace residual combined with the leave-one-out check at about 1% validation false alarms (0.85% on clean later slices), 28 of the 30 original networks stayed at or below 10%, but two did not (DeepONet seed 1, 14.4%; MLP seed 9, 11.2%), so the registered prediction that every original would do so failed. Under the combined

check, retraining changed the rate by less than 5 points in either direction in 27 of 30 pairs (the registered count, original minus fault-aware below 5 points, is 28 of 30); the check achieves this by withholding about 92% of the faulted readings.

Within each architecture there are ten original networks. The tie-averaged rank correlations are 0.79 for MLP, 0.67 for CNN and 0.59 for DeepONet, with unadjusted two-sided Monte Carlo permutation $p$-values of 0.009, 0.038 and 0.078, respectively (1,000,000 permutations; seed 20261020). The positive correlations therefore do not constitute three separately significant confirmations at a 0.05 threshold; the registered primary ranking test pools the 30 originals. These within-architecture comparisons supplement the registered same-architecture MLP-pair replication.

The 153 discharges that genuinely lack `AMB_CCBV22` offer a real, rather than injected, single-probe loss. We analysed them as exploratory only (Amendment 39c), because the available metadata do not show whether EFIT on those discharges used the probe. Filling the missing input with zero or with its training mean, the per-network ranking from the injected-fault audit carried over (Spearman $\rho = 0.61$ between the zero-fill and injected dead-probe rates, and 0.78 between the training-mean-fill and injected stuck-at-mean rates, over the 30 originals), but with the training-mean fill every estimator was worse than its injected-fault rate, by 3.4–36.8 points (projected ridge 58.8% against 26.5%), and with the zero fill 58 of the 61 were (projected ridge 72.5% against 33.5%). That points at least as much to a change in the reference or regime as to the networks, so we draw no conclusion from these discharges beyond the ranking.

**Table S17. Replication on untouched later MAST discharges (Amendments 39 and 39a).** Conditional half-gain failure rates (sustained wrong, $|Z - Z_{\mathrm{EFIT}}| \geq 3$ cm in at least half of the post-onset slices, unflagged by the subspace residual) on the original 85 held-out discharges and on 245 later discharges (shots 13224–13569) that no model, threshold or earlier analysis had used. Nothing was refitted. Later-discharge rates use each network's clean-eligible later discharges (number in parentheses) with a 95% whole-discharge bootstrap interval; clean error is the median flat-top field error. The last column gives the original network's rate when the subspace residual is combined with the leave-one-out redundancy check (OR2, 1% validation false alarms).

| | Clean error (%) | | Original network (%) | | Fault-aware network (%) | | OR2 (%) |
| --- | --- | --- | --- | --- | --- | --- | --- |
| Network, seed | 85 | later | 85 | later [95% CI] (n) | 85 | later (n) | later |
| MLP 0 | 6.08 | 7.48 | 40.7 | 53.4 [45.4, 60.7] (163) | 17.7 | 9.5 (210) | 4.9 |
| MLP 1 | 6.09 | 7.91 | 71.2 | 77.2 [70.3, 83.5] (158) | 23.5 | 19.6 (163) | 3.8 |
| MLP 2 | 5.99 | 8.03 | 69.0 | 59.7 [52.6, 67.5] (154) | 12.3 | 2.5 (158) | 0.6 |
| MLP 3 | 6.40 | 8.20 | 88.6 | 98.1 [95.6, 100.0] (159) | 20.3 | 3.8 (156) | 1.3 |
| MLP 4 | 7.84 | 9.47 | 64.6 | 64.4 [56.9, 71.3] (160) | 22.2 | 18.9 (169) | 2.5 |
| MLP 5 | 6.46 | 7.43 | 53.1 | 47.3 [39.3, 56.0] (150) | 17.9 | 1.9 (209) | 3.3 |
| MLP 6 | 5.50 | 8.64 | 42.0 | 42.5 [35.3, 50.3] (167) | 20.5 | 24.5 (155) | 6.0 |
| MLP 7 | 5.55 | 8.00 | 67.5 | 89.8 [84.9, 94.0] (166) | 23.2 | 20.4 (167) | 0.6 |
| MLP 8 | 5.27 | 8.01 | 62.2 | 41.0 [34.0, 47.6] (212) | 14.3 | 8.3 (157) | 0.5 |
| MLP 9 | 6.80 | 8.63 | 72.2 | 83.2 [77.6, 88.8] (161) | 7.2 | 8.4 (167) | 11.2 |
| CNN 0 | 5.71 | 8.14 | 50.6 | 61.4 [54.8, 67.6] (210) | 6.3 | 3.7 (164) | 2.4 |
| CNN 1 | 6.96 | 7.84 | 13.6 | 9.4 [5.0, 13.8] (181) | 8.5 | 2.2 (180) | 1.1 |
| CNN 2 | 6.22 | 8.83 | 51.8 | 35.6 [28.2, 42.9] (163) | 8.6 | 3.2 (158) | 1.8 |
| CNN 3 | 5.57 | 8.04 | 52.5 | 54.5 [46.7, 61.7] (167) | 12.7 | 1.3 (154) | 2.4 |
| CNN 4 | 6.05 | 7.78 | 32.9 | 14.7 [9.0, 20.5] (156) | 8.8 | 1.9 (156) | 1.9 |
| CNN 5 | 7.30 | 9.83 | 45.2 | 44.8 [37.9, 52.3] (174) | 8.4 | 3.2 (157) | 0.0 |
| CNN 6 | 5.78 | 7.69 | 54.2 | 61.0 [54.1, 68.0] (172) | 9.8 | 9.5 (211) | 4.1 |
| CNN 7 | 5.87 | 7.84 | 50.6 | 62.4 [55.6, 69.1] (178) | 8.4 | 5.0 (180) | 1.7 |
| CNN 8 | 6.20 | 7.83 | 53.0 | 75.6 [69.2, 82.1] (156) | 8.4 | 6.1 (164) | 1.9 |
| CNN 9 | 6.87 | 8.54 | 52.5 | 67.9 [61.0, 74.8] (159) | 8.4 | 8.7 (206) | 2.5 |
| DeepONet 0 | 8.03 | 8.00 | 22.0 | 12.6 [8.1, 17.2] (198) | 8.4 | 7.2 (208) | 2.0 |
| DeepONet 1 | 9.11 | 7.98 | 18.1 | 35.8 [29.8, 42.3] (215) | 8.4 | 2.8 (216) | 14.4 |
| DeepONet 2 | 7.91 | 7.80 | 57.8 | 37.0 [30.9, 44.2] (181) | 6.0 | 1.4 (212) | 1.1 |
| DeepONet 3 | 7.63 | 7.81 | 35.4 | 14.6 [9.6, 20.4] (157) | 8.4 | 1.9 (157) | 1.9 |
| DeepONet 4 | 7.39 | 8.19 | 44.7 | 55.2 [46.8, 63.0] (154) | 7.3 | 3.1 (159) | 0.0 |
| DeepONet 5 | 7.01 | 8.09 | 15.7 | 8.2 [4.4, 12.7] (158) | 4.8 | 1.3 (155) | 1.3 |
| DeepONet 6 | 7.53 | 8.10 | 51.8 | 63.2 [56.6, 69.8] (212) | 7.2 | 2.2 (180) | 0.9 |
| DeepONet 7 | 7.54 | 8.42 | 24.4 | 13.3 [8.5, 18.8] (165) | 3.6 | 0.9 (213) | 1.8 |
| DeepONet 8 | 7.92 | 7.38 | 24.4 | 9.0 [4.5, 13.5] (155) | 7.3 | 1.3 (155) | 0.0 |
| DeepONet 9 | 8.38 | 8.18 | 12.0 | 28.0 [22.0, 33.6] (214) | 7.3 | 1.3 (158) | 0.5 |

Projected ridge (rank 12): 24.3% (185 eligible) on the later discharges. Rank correlation between the 85-discharge and later rates: 0.80 over the 30 originals, 0.59 over the 30 fault-aware networks, 0.90 over all 60. Clean errors are the frozen selection values (85) and the values from the later-discharge cache (later). Paired comparisons in the main text use discharges eligible for both networks, so their rates differ from the per-network rates here (for example, the clean-accuracy choice, MLP seed 8, fails in 55.5% of the 155 discharges eligible for both it and the audit choice, CNN seed 4, and in 41.0% of its own 212).

# S14 Earthquake location from seismometer records

The seismic-imaging case of the main text (main Fig. 4a) uses synthetic records, and there the failures are avoided by repairing the faulty trace (S16) rather than by an independent classical estimate. We therefore audited a decision made from real seismometer records (main Fig. 4b): the epicentre of aftershocks of the 2009 L’Aquila earthquake in the AQ2009 dataset[12], three-component ground-velocity records from 51–53 stations, with double-difference catalogue relocations[13] as the reference. No multi-station location model with released weights was available, so we trained a locator following TEAM-LM, the location and magnitude variant of the transformer earthquake alerting model[14], on nine days of events split by day (6,080 training, 843 validation and 1,781 test events). The classical comparator used PhaseNet picks[15] with weights distributed through SeisBench[16], empirical travel-time curves with station corrections fitted on the training events, a grid search and a fixed outlier-pick rule. A location was wrong if its epicentre lay at least 1.5 km from the catalogue epicentre.

A first feasibility gate (Amendment 37) failed because neither locator was competent at that tolerance (78.5% and 82.8% of test events within 1.5 km, against a registered 85%). Amendment 40, which is outcome-informed, kept the tolerance, test population and bar unchanged and improved both locators using validation data only; both then passed (89.7% and 86.2%), and removing one of the three nearest stations made the learned locator wrong on 16.0% of validation events and the classical one on 3.5%. The fault study (Amendment 40b) audited ten seeds and their fault-aware twins with six faults on each event’s five earliest-picked stations (Table S18).

The instance effect did not appear: the half-gain rate spread across the ten originals was 0.65 points (the registered prediction required 15), against a clean spread of 1.2 points. The failure is instead shared by every seed. A constant offset on one station, a fault held out of training, placed the epicentre at least 1.5 km from the catalogue location, without being flagged, for 16.0–21.9% of clean-correct events in every seed, and the pick-based locator, whose picks the offset does not change, was not wrong in about 81% of these cases on the same faulty readings. Fault-aware training lowered the half-gain rate in 9 of 10 pairs, while changing the clean share within 1.5 km by −0.8 to +1.1 points (lower in 4 of 10 pairs), but reduced the offset failures only to 13.5–16.3%. Dead and stuck stations made 21–26% of the original networks’ locations wrong, and the flat-channel check flagged all of them. Because PhaseNet normalises each trace, half-gain and offset faults leave the classical picks unchanged; the classical recovery and the absence of residual-check alarms for these faults were therefore expected by construction and were stated as such before the run. The frozen residual threshold (21.3 s) was set by gross outlier picks in the validation data, so in practice the station detector was a flat-trace check that caught only flat channels. This case is therefore a pipeline-level failure common to every seed, which the pick-based locator, immune to these faults by design, does not share: a contrast to the MAST instance effect, not a second example of it.

**Table S18. Earthquake location from seismometer records (Amendments 40 and 40b; AQ2009 L'Aquila aftershocks, 1,781 test events).** Clean share of events located within 1.5 km of the double-difference catalogue epicentre, and the share of clean-correct events with at least one of the five earliest-picked stations whose fault places the epicentre at least 1.5 km from the catalogue location while the station passes the detector (pick-residual or flat-channel check). All entries are percentages.

| Network | Clean (%) | Half gain | Flip | Bias + | Bias − | Dead[a] | Stuck[a] |
|---|---|---|---|---|---|---|---|
| Original 0 | 89.7 | 2.3 | 0.8 | 18.3 | 18.6 | 21.5 | 21.9 |
| Fault-aware 0 | 88.9 | 2.4 | 0.2 | 13.6 | 14.4 | 16.1 | 17.1 |
| Original 1 | 88.8 | 2.9 | 0.9 | 21.2 | 21.4 | 24.5 | 23.6 |
| Fault-aware 1 | 88.7 | 1.9 | 0.5 | 14.9 | 16.3 | 15.6 | 18.0 |
| Original 2 | 89.4 | 2.4 | 0.3 | 17.1 | 18.1 | 22.7 | 22.8 |
| Fault-aware 2 | 89.3 | 1.9 | 0.4 | 14.6 | 14.5 | 15.1 | 17.7 |
| Original 3 | 88.7 | 2.5 | 0.3 | 16.0 | 19.6 | 20.8 | 21.5 |
| Fault-aware 3 | 89.8 | 1.5 | 0.3 | 14.6 | 14.3 | 14.6 | 16.8 |
| Original 4 | 89.0 | 2.8 | 0.8 | 19.7 | 21.6 | 24.5 | 24.0 |
| Fault-aware 4 | 89.4 | 1.3 | 0.3 | 14.4 | 13.9 | 13.8 | 15.7 |
| Original 5 | 89.5 | 2.4 | 0.4 | 21.3 | 21.5 | 22.6 | 23.4 |
| Fault-aware 5 | 90.5 | 1.4 | 0.2 | 15.0 | 15.1 | 14.2 | 17.6 |
| Original 6 | 88.9 | 2.5 | 0.6 | 21.9 | 21.9 | 23.4 | 23.0 |
| Fault-aware 6 | 89.3 | 1.8 | 0.6 | 15.3 | 15.5 | 14.9 | 17.1 |
| Original 7 | 88.5 | 2.5 | 0.5 | 20.4 | 20.7 | 25.7 | 23.8 |
| Fault-aware 7 | 88.8 | 1.5 | 0.7 | 14.0 | 13.5 | 14.3 | 15.9 |
| Original 8 | 88.8 | 2.4 | 0.4 | 20.4 | 20.6 | 25.0 | 24.3 |
| Fault-aware 8 | 89.8 | 1.8 | 0.8 | 14.6 | 15.4 | 15.4 | 17.6 |
| Original 9 | 89.6 | 2.5 | 0.3 | 21.0 | 20.9 | 24.2 | 23.6 |
| Fault-aware 9 | 89.5 | 2.0 | 0.4 | 14.9 | 15.1 | 14.7 | 17.5 |

[a] Dead and stuck stations are flagged by the flat-channel check in every case, so their unflagged rate is 0; the columns give the wrong rate regardless of the detector. Matched recovery, pooled over the ten originals, among cases that are wrong and unflagged: the pick-based classical locator is not wrong on the same faulty readings in 71.5% of half-gain, 76.2% of flip, 80.7% of bias + and 80.7% of bias − cases; the fault-aware twin in 56.4, 60.0, 50.7 and 50.5%. Half gain and constant offsets leave the classical picks unchanged, so its recovery of these faults and the absence of detector alarms were expected by construction (stated before the run). Bias and stuck faults were held out of the fault-aware augmentation.

## S15 Fault size and fault-aware training

Fault-aware training was evaluated at the half-gain and dead-probe faults of the main text; how its benefit depends on the size of the fault (Amendment 27, seed 0) is shown here, with the values in Table S10.

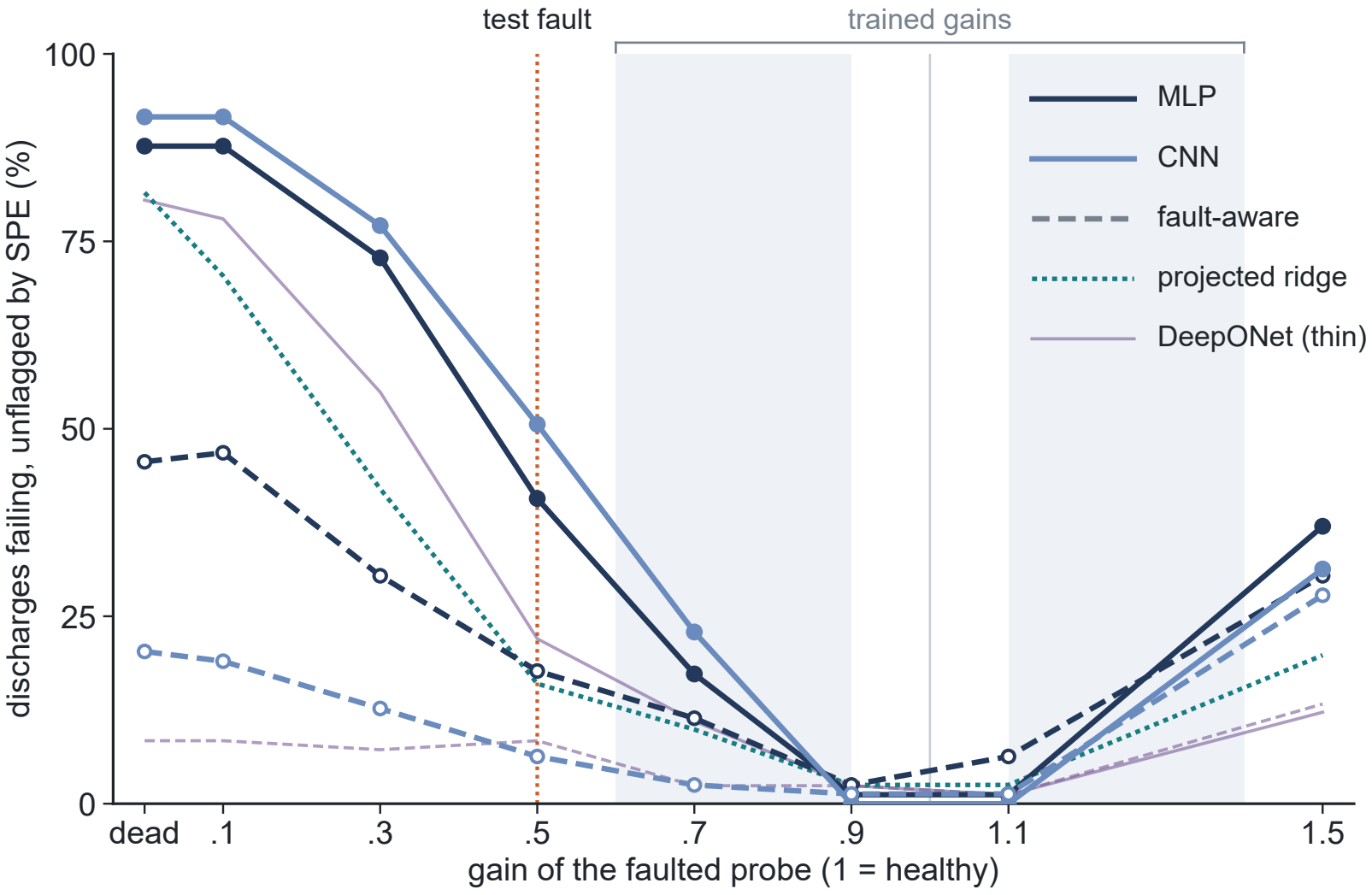


**Figure S9. Fault size and fault-aware training (seed 0).** Share of clean-eligible discharges with at least one probe whose fault causes a sustained failure (3 cm rule) unflagged by the subspace-residual (SPE) check, against the gain of the faulted probe (dead = 0). Solid, original; dashed, fault-aware; dotted teal, projected ridge; thin, DeepONet; dotted orange line, the test fault (gain 0.5). Shaded bands, gains used in fault-aware training (0.5 and 1.5 lie outside). Values in Table S10.

## S16 Seismic imaging with retrained networks

The released-checkpoint audit (S4) left open whether the loss dependence belongs to the two checkpoints and whether the failures can be avoided on the same records. Amendment 29 therefore retrained InversionNet with each loss and three seeds, each with a fault-aware twin, and repeated the single-receiver audit on 150 held-out test cases (design in Methods; Table S19). In every seed the L2 network was more vulnerable to one reversed trace than the L1 network. The seed spread of the unflagged-wrong share was 4.8 points for L1 and 18.4 points for L2, but the L2 clean errors differed by 32.5%, so the registered seed criterion (clean errors within 10%) was not met; on the 119 cases eligible for all three L2 seeds the spread was 17.6 points (95% interval 10.9 to 25.2), and the most accurate L2 seed was not the least vulnerable. Trace QC followed by the same network avoided 95% of failing pairs on the same records but 23% of those it does not flag, where the fault-aware twin did better (Table S19). Dead receivers produced unflagged wrong decisions in every original network and in none of their fault-aware twins, and half-gain faults did so only for L2 seeds 1 and 2 (3.5% and 9.6% of cases). These results keep seismic imaging a model- and loss-dependent case with a working classical safeguard; they do not show an instance effect.

**Table S19. Seismic imaging with retrained networks (Amendment 29).** InversionNet retrained on OpenFWI FlatFault-A with each loss and three seeds, original and fault-aware (polarity reversal held out of the augmentation). Clean error is the mean absolute error in normalised velocity units on the 3,000 held-out test samples. Cases are the clean-eligible test anchors (of 150; $|Q_0 - Q_{\text{true}}| < 75\ \text{m s}^{-1}$). Wrong is the share of these cases with at least one receiver whose polarity reversal makes the target-region velocity wrong (two-part rule, Methods); unflagged wrong additionally requires that trace quality control (QC) does not flag that receiver, with a 95% whole-anchor bootstrap interval.

| | | Original network | | | | Fault-aware network | | | |
|---|---|---|---|---|---|---|---|---|---|
| Loss | Seed | Clean error | Cases | Wrong (%) | Unflagged wrong (%) | Clean error | Cases | Wrong (%) | Unflagged wrong (%) |
| L1 | 0 | 0.0234 | 134 | 67.9 | 9.0 [4.5, 14.2] | 0.0205 | 140 | 22.9 | 7.9 [3.6, 12.9] |
| | 1 | 0.0200 | 141 | 66.0 | 13.5 [7.8, 19.1] | 0.0193 | 144 | 21.5 | 7.6 [3.5, 12.5] |
| | 2 | 0.0242 | 138 | 65.2 | 13.8 [8.0, 20.3] | 0.0223 | 137 | 29.9 | 10.2 [5.1, 15.3] |
| L2 | 0 | 0.0228 | 133 | 78.2 | 11.3 [6.0, 17.3] | 0.0197 | 140 | 12.9 | 10.0 [5.0, 15.0] |
| | 1 | 0.0172 | 143 | 80.4 | 23.1 [16.8, 30.1] | 0.0174 | 144 | 36.8 | 21.5 [15.3, 28.5] |
| | 2 | 0.0214 | 135 | 81.5 | 29.6 [22.2, 37.1] | 0.0212 | 132 | 49.2 | 20.5 [13.6, 28.0] |

On the same faulty records, of the 4,904 failing (case, receiver) pairs of the original networks, trace QC followed by the same network avoids the error on 95.1% and the fault-aware twin on 64.0% (either, 98.0%); of the 188 pairs that trace QC does not flag, on 22.9% and 55.3% (either, 60.6%). The principal-component ridge map avoids 21.0% but is clean-eligible on only 18 of 150 anchors. Fault-aware minus original unflagged-wrong share on the cases eligible for both: −0.8 to −8.9 points; the interval excludes zero only for L2 seed 2 (−8.9; −15.3 to −2.4). Dead-receiver unflagged-wrong shares: originals 0.8–12.6%, fault-aware 0 in every pair. A label-free screen correlates with the unflagged-wrong share at Spearman $\rho = 0.36$ over the 12 networks and 0.03 over the six originals. All 12 fits completed 120 epochs and passed the registered early gate.

# S17 Masked excursions

The audit scores faults that create an apparent vertical displacement while the plasma is steady. Amendment 41 asked about the reverse sign using pairs of time slices and was stopped by its feasibility gate: on clean inputs the median original network reproduced pair movements of at least 3 cm to within 1.5 cm in only 36.4% of cases (Table S20, part a). Supplementary Fig. S10 illustrates the hazard and shows a recorded example and the per-network results. Amendment 41b, designed after that result and frozen before any faulted computation, used a per-slice state: for each discharge the baseline is the median EFIT axis height; an excursion slice lies at least 3 cm from it; a slice is eligible for an estimator when, on clean inputs, the estimator is correct there (within 3 cm of EFIT) and shows the excursion (at least 1.5 cm from the baseline, same sign); it is masked when a single-probe fault present at that slice returns the estimate to within 1 cm of the baseline while the subspace-residual check stays silent. On flat-top slices of the 85 test discharges (only about 24 contributing), originals masked 13.9–41.0% (median 27.9%) and fault-aware networks a median 10.1% (part b). Amendment 41c, also designed after seeing those results, extended the analysis to all slices (baseline: median over all slices) and pooled the 85 test with the 245 later discharges, so that a median of 247 discharges contributed (part c). Pooled masked shares were 4.7–33.0% (median 18.0%) for the originals, a median 6.7% for the fault-aware networks (lower in 27 of 30 pairs) and 3.7% with the leave-one-out check added. For each excursion episode (a run of consecutive slices at least 3 cm from the baseline with one sign), we compared the first slice at which the estimate showed the excursion with and without each single silent half-gain fault (EFIT slices are 5 ms apart). The worst such fault delayed or suppressed the indication in a median 26.0% of clean-indicated episodes for the originals (suppressed in 18.0%; delays, when not suppressions, were about 10 ms) and 16.1% for the fault-aware networks. Registered predictions on the pooled masked share, the fault-aware reduction, the increase in contributing discharges and the delay held. A label-free screen computed on clean inputs did not predict the later-discharge masked share across the originals (Spearman 0.14; 0.61 over all 60 networks, driven by the original/fault-aware split), consistent with the failed A41b replication of the ranking (0.38). The projected ridge masked 10.0% on the test and 79.6% on the later discharges; we have not explained this difference. Including ramp slices means that some excursions are programmed shape changes rather than unintended drifts; the faults are injected and errors are relative to EFIT.

Amendment 43, also outcome-informed and frozen before computation, asked what a position controller would be given in the same 984 excursion episodes. For the median original network, the worst half-gain fault left silent by the subspace-residual check reported the plasma within 1 cm of its baseline for at least a quarter of the episode in 19.5% of episodes indicated on clean inputs (range 7.1–36.7%), against 9.8% with clean inputs; the share was 13.0% after fault-aware training, 11.2% with the leave-one-out check added, and 55.4% for the projected ridge (clean 30.1%). These are observed values: all three registered predictions failed (a share of at least 20%, missed by 0.5 percentage points; a fault-aware reduction in at least 24 of 30 pairs, observed 14; a reduction of at least half by the leave-one-out check, observed 42%). They describe the controller's input, not the plasma's response. A reduced-order closed-loop simulation was also registered (Amendments 42 and 42b) but could not be set up: an equilibrium-based probe model reproduced held-out probe signals well, but representing the excursion as a rigid shift of the plasma current did not reproduce the recorded probe changes, so even the clean loop could not be stabilised. The possible consequence shown in Supplementary Fig. S10a is therefore not simulated.

**Table S20. Masked excursions (Amendments 41, 41b and 41c).** (a) A41 feasibility gate: clean-input pair movements $\geq 3$ cm tracked to within 1.5 cm (%). (b) A41b: masked share of eligible flat-top excursion slices ($\geq 3$ cm), 85 test discharges, a slice counting if any of the 76 single half-gain probe faults returns the estimate to within 1 cm of the baseline with the detector silent. (c) A41c: the same on all slices, pooled over the 85 test and 245 later discharges, and the share of clean-indicated excursion episodes whose indication the worst single silent fault delays or suppresses. Median [range] over seeds.

| | (a) Gate | (b) Flat-top, test | (c) Pooled, SPE silent | (c) Pooled, SPE and LOO silent | (c) Episodes delayed or suppressed |
|---|---|---|---|---|---|
| MLP, original (10) | – | 37.2 [22.3, 39.1] | 18.5 [12.9, 28.4] | 4.6 [2.1, 12.3] | 30.3 [23.0, 38.9] |
| CNN, original (10) | – | 24.7 [15.7, 41.0] | 18.4 [5.2, 33.0] | 4.9 [1.2, 7.3] | 28.2 [16.6, 39.7] |
| DeepONet, original (10) | – | 25.3 [13.9, 38.4] | 15.2 [4.7, 29.6] | 3.4 [1.0, 4.7] | 15.5 [10.9, 35.1] |
| All originals (30) | 36.4 [23.8, 45.8] | 27.9 [13.9, 41.0] | 18.0 [4.7, 33.0] | 3.7 [1.0, 12.3] | 26.0 [10.9, 39.7] |
| All fault-aware (30) | 36.9 [25.4, 49.8] | 10.1 [1.4, 33.5] | 6.7 [2.3, 23.0] | 1.9 [0.5, 16.3] | 16.1 [5.3, 28.0] |
| Projected ridge | 17.4 | 13.6 | 70.6 | 10.9 | 53.5 |

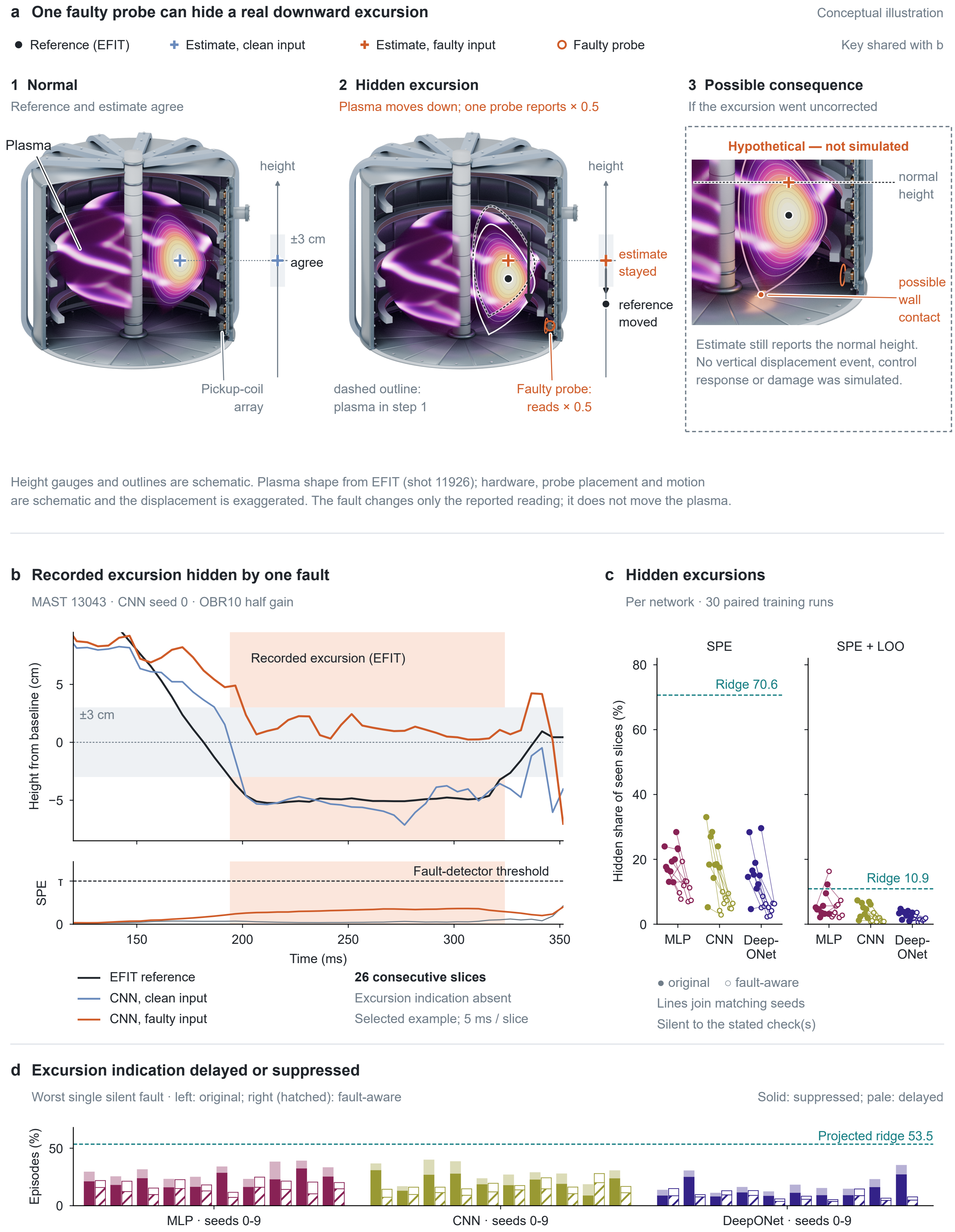


**Figure S10. A single faulty probe can hide a recorded plasma excursion from the network and the alarm.** Legend continued on the next page.

**Figure S10 (continued). A single faulty probe can hide a recorded plasma excursion from the network and the alarm. a,** Conceptual illustration, not a dynamics simulation. Black dots, reference axis height (EFIT); blue crosses, network estimate from clean inputs; orange crosses, estimate when one probe reports half its value (orange ring). (1) Normal: reference and estimate agree. (2) The plasma moves down (arrow; dashed outline, its step-1 section; solid, step 2); the faulty-input estimate stays at the normal height while the subspace-residual check stays silent. Gauges repeat these heights, enlarged (grey, $\pm 3$ cm). (3) Hypothetical: if uncorrected, the plasma could reach the lower wall while the estimate still reports the normal height. No vertical displacement event (VDE), control response, heat load or damage was simulated. The fault changes only the reported reading, not the plasma. Shape from an EFIT contour of shot 11926, not the example in b; hardware, probe positions (including OBR10) and motion are schematic; displacement exaggerated. **b,** Recorded shot 13043, CNN seed 0, OBR10 at half gain. Height relative to the discharge's median EFIT height (a reference reconstruction, not ground truth); grey band, $\pm 3$ cm; shading, a 26-slice excursion episode (5 ms per slice). The clean CNN indicates the excursion; the faulted CNN does not, and the subspace residual (SPE) stays below its threshold. Selected example (longest suppressed clean-warned episode among seed-0 MLP and CNN), not a random sample. **c,** Share of clean-seen excursion slices ($\geq 3$ cm) that at least one of 76 single half-gain faults returns to within 1 cm of baseline without detection, pooled over test and later discharges. Wine, olive, indigo: MLP, CNN, DeepONet; filled/open, original/fault-aware; lines join seeds. Left, SPE silent; right, SPE and leave-one-out (LOO) checks silent. Dashed teal, projected ridge. **d,** Share of indicated episodes suppressed (solid) or delayed (pale) by the worst single silent fault; original (left) and fault-aware (right, hatched) bars per seed. Ramp phases are included; some displacements are programmed shape changes. A41's strict feasibility gate failed; A41b/A41c are outcome-informed; neither the ranking of trained instances nor a label-free screen replicated. Values as Table eftab:a41.

# S18 Exploratory selection against clean decision accuracy

**Status and question.** Supplementary Note S13 reports the registered ranking replication and single model-selection comparison. The following analysis was designed after those later-discharge outcomes had been examined. Its protocol was recorded before computation, but it is an outcome-informed robustness analysis of the existing trained-model library, not another prospective confirmation. We asked whether the fault audit provides selection information beyond clean *decision* accuracy on the same labelled discharges, rather than only beyond clean field error. All calculations reuse saved outputs; no model was retrained and no additional inference was run.

**Matched qualification data and candidate pools.** The primary library comprises the 30 original networks (three architectures, ten seeds each); secondary libraries include all 60 original and fault-aware networks, each architecture separately, and the seeds 3–9 subset with input-response screen scores. We sampled up to 2,000 unique, uniformly drawn, unordered pools of five or ten models per library, enumerating all combinations when fewer existed. The primary comparison restricted *every* rule to candidates within one percentage point of the best clean field error in its pool. A comparison without this allowance was also retained. These overlapping pools are alternative choices from a fixed library, not independent experiments or newly trained models.

All supervised rules use EFIT labels on the same 85 earlier discharges. The audit selects by the conditional half-gain failure rate. Clean rules select by median field error, the 95th percentile or median of absolute axis-height error, the fraction of discharges with sustained clean decision failure, or the mean clean wrong-slice share with equal weight per discharge. The last two rules use the same 3 cm decision threshold as the audit. Field and axis summaries use all flat-top slices; the decision summaries use post-onset flat-top slices. Thus label access is matched, but query cost is not: the audit also evaluates the 76 individually faulted probes. Uniform random selection and the input-response screen are additional comparators; the latter is restricted to the subset with complete scores. No later-discharge information enters any selection score. Saved field and axis summaries are rounded to 0.01; the initial analysis breaks tied minima by lexical model tag, without using audit performance to resolve clean-rule ties. A subsequent sensitivity analysis averages uniformly over tied choices for both rules.

**Endpoint and uncertainty.** For each pool, the selected models are compared on later discharges clean-eligible for *both*: fewer than half of their clean post-onset flat-top slices have axis error at least 3 cm. A hit means that at least one of the 76 individual half-gain faults produces an error of at least 3 cm, unflagged by the subspace-residual check, on at least half of those slices. We average paired rates and differences over pools; the shared denominator may differ between rival rules. Intervals use 2,000 whole-discharge resamples of the 245 later shots, sharing the same resampling weights across every model and pool. They condition on the fixed library, qualification scores and sampled pools; pools are not treated as independent observations. Monte Carlo standard errors from sampling pools are 0.42 and 0.57 percentage points for the original-library axis-p95 comparisons at sizes five and ten; these numerical integration errors are distinct from the reported discharge-sampling intervals.

**Results.** Under the clean-field allowance, audit selection lowered later failure relative to the clean axis-p95 rule by a mean 10.0 percentage points for pools of five originals and 22.1 points for pools of ten (Table S21; Fig. S11). Clean sustained-shot and wrong-slice selection rules also had higher mean later failure. Many pools nevertheless gave the same choice: against axis p95, audit selection won, tied or lost in 35.3, 57.6 and 7.1% of size-five pools, and 58.8, 34.0 and 7.2% of size-ten pools. Uniformly averaging tied minimisers preserved the direction, giving differences of $-9.9$ and $-21.7$ points.

In the subsequent sensitivity analysis, we independently resampled earlier and later whole discharges, recomputed the audit and clean-decision scores on each earlier resample, reselected models with uniform averaging of ties, and evaluated them on the later resample. The advantages over both clean-decision rules remained (Table S22). The clean-field allowance, trained library and sampled pools stayed fixed. These expanded intervals cannot be assigned to the field or axis-percentile comparisons: only their aggregate clean scores were saved, so their qualification-set variation cannot be reconstructed here.

**Table S21. Fault-audit selection against matched-label clean selection rules.**

| Pool | Clean selection rule | Audit (%) | Clean rule (%) | Difference [95% interval], pp |
|---:|---|---:|---:|---|
| 5 | Field error | 44.5 | 57.3 | −12.8 [-14.6, -10.9] |
| 5 | Axis error, 95th percentile | 44.1 | 54.1 | −10.0 [-11.1, -8.9] |
| 5 | Clean sustained-shot failure | 44.5 | 55.1 | −10.6 [-12.4, -8.8] |
| 5 | Clean wrong-slice share | 44.7 | 54.8 | −10.1 [-11.6, -8.5] |
| 10 | Field error | 38.2 | 55.9 | −17.7 [-21.9, -13.3] |
| 10 | Axis error, 95th percentile | 37.2 | 59.3 | −22.1 [-24.5, -19.7] |
| 10 | Clean sustained-shot failure | 37.5 | 55.4 | −18.0 [-21.8, -14.0] |
| 10 | Clean wrong-slice share | 37.7 | 57.9 | −20.2 [-23.6, -16.5] |

Each row averages over 2,000 sampled pools from the 30 original networks. All rules use the same 85 labelled qualification discharges and the same one-percentage-point clean-field allowance. Audit and rival rates are paired on the later discharges eligible for both selections within each pool; their common denominator can differ between rows. Negative differences favour the audit. Intervals use 2,000 whole-discharge resamples of the 245 later shots, conditional on the fixed library, sampled pools and qualification scores. Frozen lexical tie-breaking is used here. These are exploratory comparisons, not independent replications.

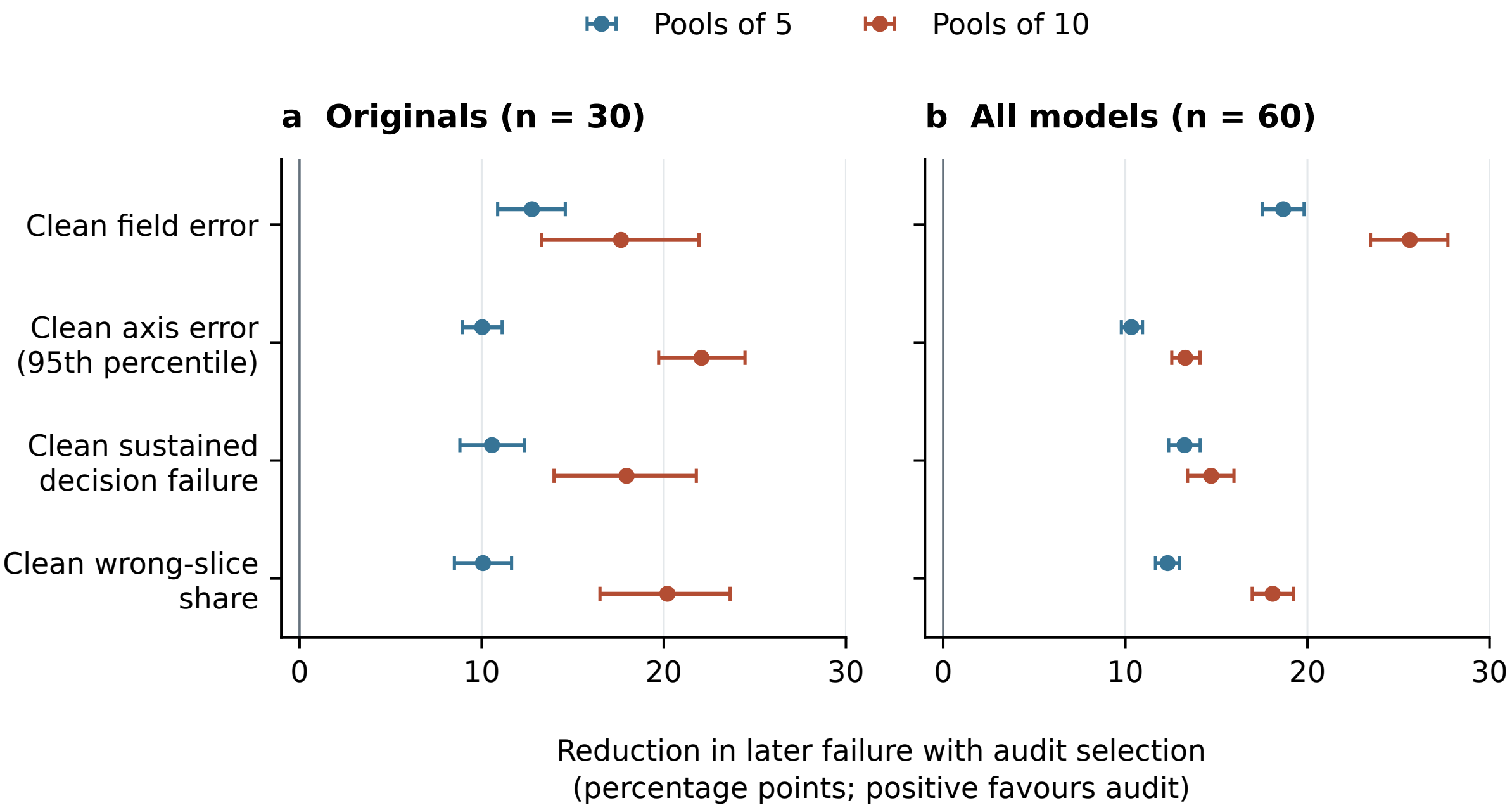


**Figure S11. Fault testing supplies selection information beyond clean decision accuracy in sampled model pools.** **a,** Thirty original networks. **b,** All 60 original and fault-aware networks. Points show the mean paired reduction in later-discharge failure when selection uses the fault audit rather than the named clean metric; positive values favour the audit. Blue and orange indicate pools of five and ten models, respectively, with 2,000 unique pools per condition. All selection rules use the same 85 labelled earlier discharges and are restricted to models within one percentage point of the pool's best clean field error. Evaluation uses the shared clean-eligible later discharges for each selected pair. Bars are 95% whole-discharge bootstrap intervals, conditional on the fixed qualification scores, library and sampled pools. Frozen lexical tie-breaking is shown; the broader uncertainty and uniform-tie sensitivity for decision-based rules appear in Table S22. This exploratory reuse of previously inspected later outcomes is not an independent prospective replication.

**Table S22. Sensitivity to tied choices and qualification-set sampling.**

| Library | Pool | Clean selection rule | Difference (pp) | Earlier + later 95% interval |
| --- | ---: | --- | ---: | --- |
| Originals | 5 | Sustained-shot failure | −13.1 | [-17.8, -5.4] |
| Originals | 5 | Wrong-slice share | −9.9 | [-13.9, -3.2] |
| Originals | 10 | Sustained-shot failure | −23.7 | [-31.7, -4.7] |
| Originals | 10 | Wrong-slice share | −19.8 | [-28.6, -3.6] |
| All 60 | 5 | Sustained-shot failure | −16.5 | [-21.4, -11.8] |
| All 60 | 5 | Wrong-slice share | −12.3 | [-16.5, -8.7] |
| All 60 | 10 | Sustained-shot failure | −21.9 | [-33.0, -12.8] |
| All 60 | 10 | Wrong-slice share | −18.1 | [-26.5, -10.4] |

Additional sensitivity analysis. Point differences uniformly average over tied minimisers for both rules. Each of 2,000 replicates resamples earlier and later whole discharges independently, recomputes the audit and clean-decision scores, reselects models and scores their paired later outcomes. The trained library, sampled pools and clean-field allowance remain fixed. These intervals do not apply to the field or axis-percentile rules, whose saved aggregate scores cannot be resampled by discharge. Negative differences favour the audit.

**Limits and counterexamples.** The benefit depends on the available candidates and constraint (Table S23). Without the clean-field allowance, the original-library axis-p95 differences are −11.6 and −5.7 points at pool sizes five and ten; increasing the pool size does not produce a uniform trend. Within individual original architectures, size-five differences are −21.5 points for MLP, −7.8 for CNN and −2.2 for DeepONet. With all ten original CNNs in one pool, both rules choose the same model; the full-DeepONet comparison has an interval including zero. When the complete 60-model library is treated as one pool, audit, field and axis rules all select the same fault-aware MLP (seed 9), although benefits persist on average in the smaller pools sampled from that library. The clean sustained-shot rule instead selects fault-aware MLP seed 5, which has a numerically lower later rate in that whole-library comparison, with an interval including zero.

The primary original-library comparisons retain their direction when all 245 discharges are included without clean conditioning, but some within-architecture comparisons including fault-aware models reverse (CNN pools of ten and DeepONet pools of five or ten versus axis p95). That all-shot endpoint includes clean-ineligible cases and is not an induced-failure rate. In these saved half-gain results, every clean-ineligible model/shot pair also has a faulted silent hit, so the all-shot hit fraction equals the combined clean-or-fault unacceptable fraction. We additionally report the incidence of faulted silent failures among clean-eligible shots per all 245 discharges; this is also not a pure causal fault-only rate because qualification permits some erroneous clean slices.

These results support incremental selection information in the audit for the tested libraries and endpoint. They do not establish superiority for every candidate set, preserved motion tracking, operational safety, or a new search algorithm. The registered temporal ranking and selection result remain separate from this exploratory analysis. Complete comparisons, including every rival, common-cohort summaries, tie sensitivities and reproducible code, accompany the figure sources in the selection-analysis source directory.

**Table S23. All candidate-library configurations against selection by clean axis-error p95.**

| Library | Pool | Allowance | Paired difference [95% interval], pp | All-shot (pp) | Same (%) |
|---|---:|---:|---|---:|---:|
| Originals (30) | 5 | +1 pp | −10.0 [-11.1, -8.9] | −4.9 | 57.6 |
| Originals (30) | 5 | None | −11.6 [-12.6, -10.5] | −5.6 | 58.1 |
| Originals (30) | 10 | +1 pp | −22.1 [-24.5, -19.7] | −11.5 | 34.0 |
| Originals (30) | 10 | None | −5.7 [-7.0, -4.4] | −4.3 | 59.1 |
| All models (60) | 5 | +1 pp | −10.3 [-10.9, -9.8] | −7.0 | 66.9 |
| All models (60) | 5 | None | −6.4 [-6.9, -5.9] | −3.4 | 51.9 |
| All models (60) | 10 | +1 pp | −13.3 [-14.1, -12.6] | −8.1 | 57.3 |
| All models (60) | 10 | None | −3.0 [-3.5, -2.5] | −0.5 | 43.8 |
| MLP, original | 5 | +1 pp | −21.5 [-25.0, -17.8] | −10.7 | 28.6 |
| MLP, original | 5 | None | −22.5 [-26.4, -18.4] | −9.5 | 22.2 |
| MLP, original | 10 | +1 pp | −39.2 [-48.0, -30.6] | −24.1 | 0.0 |
| MLP, original | 10 | None | −39.2 [-48.0, -30.6] | −24.1 | 0.0 |
| MLP, both | 5 | +1 pp | −19.1 [-20.3, -17.9] | −12.9 | 58.3 |
| MLP, both | 5 | None | −23.5 [-24.9, -22.0] | −16.5 | 53.0 |
| MLP, both | 10 | +1 pp | −14.5 [-15.4, -13.6] | −9.3 | 77.5 |
| MLP, both | 10 | None | −14.8 [-15.7, -13.9] | −10.0 | 77.5 |
| CNN, original | 5 | +1 pp | −7.8 [-10.2, -5.3] | −4.1 | 65.5 |
| CNN, original | 5 | None | −7.3 [-9.3, -5.4] | −7.3 | 57.5 |
| CNN, original | 10 | +1 pp | 0.0 [0.0, 0.0] | 0.0 | 100.0 |
| CNN, original | 10 | None | −3.9 [-10.1, 2.0] | −12.7 | 0.0 |
| CNN, both | 5 | +1 pp | −9.9 [-10.8, -9.0] | −5.0 | 59.6 |
| CNN, both | 5 | None | −9.7 [-10.7, -8.6] | −3.8 | 39.6 |
| CNN, both | 10 | +1 pp | −5.6 [-6.6, -4.7] | 0.9 | 42.4 |
| CNN, both | 10 | None | −2.7 [-3.9, -1.6] | 4.4 | 21.9 |
| DeepONet, original | 5 | +1 pp | −2.2 [-3.6, -0.9] | −1.7 | 67.5 |
| DeepONet, original | 5 | None | −1.2 [-2.1, -0.4] | −1.0 | 73.8 |
| DeepONet, original | 10 | +1 pp | −1.3 [-6.1, 3.2] | −0.8 | 0.0 |
| DeepONet, original | 10 | None | 0.0 [0.0, 0.0] | 0.0 | 100.0 |
| DeepONet, both | 5 | +1 pp | −1.1 [-1.4, -0.8] | 1.1 | 61.0 |
| DeepONet, both | 5 | None | −1.8 [-2.3, -1.3] | −0.6 | 46.8 |
| DeepONet, both | 10 | +1 pp | −0.4 [-0.9, 0.0] | 2.1 | 56.1 |
| DeepONet, both | 10 | None | −1.4 [-2.1, -0.9] | −5.5 | 40.4 |
| Screen subset, orig. | 5 | +1 pp | −12.1 [-13.5, -10.7] | −6.1 | 56.8 |
| Screen subset, orig. | 5 | None | −17.1 [-18.3, -15.8] | −7.5 | 61.4 |
| Screen subset, orig. | 10 | +1 pp | −30.3 [-33.3, -27.3] | −17.7 | 33.0 |
| Screen subset, orig. | 10 | None | −9.1 [-10.0, -8.1] | −3.8 | 75.1 |
| Screen subset, both | 5 | +1 pp | −12.7 [-13.5, -12.0] | −7.7 | 66.3 |
| Screen subset, both | 5 | None | −9.0 [-9.6, -8.5] | −6.1 | 58.3 |
| Screen subset, both | 10 | +1 pp | −15.8 [-16.8, -15.0] | −9.0 | 63.2 |
| Screen subset, both | 10 | None | −2.7 [-3.3, -2.2] | −3.7 | 58.9 |

Original networks were trained without fault augmentation; “both” includes original and fault-aware models. The screen subset contains seeds 3–9, for which input-response screen scores exist; no missing scores are imputed. Up to 2,000 unique pools per configuration are sampled uniformly; all combinations are used when fewer exist (252 for five of ten original models, and one for ten of ten). “Allowance” constrains every selection rule relative to the best clean field error in that pool. “Same” is the fraction choosing the identical trained model. “All-shot” is audit minus rival silent-hit fraction over all 245 later discharges, without clean eligibility; it includes clean-ineligible cases and is not a fault-induced rate. Here it equals the combined clean-or-fault unacceptable fraction because all clean-ineligible model/shot pairs also have a faulted silent hit. Paired intervals have the same conditional scope as Table S21. Frozen lexical ties are used. The accompanying numerical source tables include every rival rule, all-rule shared-cohort summaries, uniform-tie sensitivities and additional outcomes.


\end{document}